\newif\ifsubmission
\submissionfalse

\documentclass{article}
\usepackage{microtype}
\usepackage{graphicx}
\graphicspath{{figures/}}
\usepackage{booktabs,array}
\usepackage{xcolor}
\usepackage{hyperref}
\ifsubmission
  \usepackage{icml2027}            
\else
  \usepackage[preprint]{icml2027}  
\fi
\usepackage{amsmath,amssymb,amsthm,mathtools,bm}
\usepackage{enumitem}
\setlist{itemsep=1pt,topsep=2pt,parsep=0pt,leftmargin=*}
\hypersetup{colorlinks=true,linkcolor=blue!50!black,citecolor=blue!50!black,urlcolor=blue!50!black}

\theoremstyle{plain}
\newtheorem{theorem}{Theorem}[section]
\newtheorem{proposition}[theorem]{Proposition}
\newtheorem{lemma}[theorem]{Lemma}
\newtheorem{corollary}[theorem]{Corollary}
\theoremstyle{definition}
\newtheorem{assumption}{Assumption}
\newtheorem{remark}[theorem]{Remark}

\newcommand{\R}{\mathbb{R}}
\newcommand{\C}{\mathbb{C}}
\newcommand{\E}{\mathbb{E}}
\newcommand{\tr}{\operatorname{tr}}
\newcommand{\bmu}{\bm{\mu}}
\newcommand{\ba}{\bm{a}}
\newcommand{\bb}{\bm{b}}
\newcommand{\bw}{\bm{w}}
\newcommand{\bx}{\bm{x}}
\newcommand{\by}{\bm{y}}
\newcommand{\bg}{\bm{g}}
\newcommand{\bz}{\bm{z}}
\newcommand{\bu}{\bm{u}}
\newcommand{\bv}{\bm{v}}
\newcommand{\Rb}{\bar{R}}

\icmltitlerunning{Small Steps or Many Trees? An Exact Theory of Boosting in High Dimensions}

\begin{document}

\twocolumn[
\icmltitle{Small Steps or Many Trees?\\ An Exact Theory of Boosting in High Dimensions}

\begin{icmlauthorlist}
\icmlauthor{Malik Tiomoko}{Huawei Noah Ark Lab}
\end{icmlauthorlist}
\icmlaffiliation{Huawei Noah Ark Lab}{Huawei Noah Ark Paris, Paris, France}
\icmlcorrespondingauthor{Malik Tiomoko}{malik.tiomoko@huawei.com}
\icmlkeywords{boosting, random matrix theory, learning rate, subsampling, high-dimensional statistics}
\vskip 0.3in
]

\printAffiliationsAndNotice{}

\begin{abstract}
Gradient boosting is tuned with rules of thumb found by trial and error: use a small learning rate, fit each tree on a random subsample of the data, and stop early. We explain these rules when the number of features grows in proportion to the number of samples. With linear base learners, boosting acts on the data only through the eigenvalues and eigenvectors of the sample covariance matrix, and we derive its exact test accuracy with random matrix theory. The formula shows that the learning rate is not a regularizer: it only scales the noise added by a randomized base learner. Hence subsampling helps at small learning rates and hurts at large ones, and averaging $M$ randomized trees per round is equivalent to dividing the learning rate by $M$. We confirm this equivalence for XGBoost, LightGBM and CatBoost on 13 datasets. Averaging $M$ trees per round needs $M$ times fewer rounds, which speeds up distributed training, where every round requires synchronizing the machines: in a simulation with 10 machines and 100\,ms of latency, training is up to 7.7 times faster. We extend the theory to logistic boosting, AdaBoost, greedy feature selection and trees on real data.
\end{abstract}

\section{Introduction}
\begin{figure*}[t]\centering
\includegraphics[width=\textwidth]{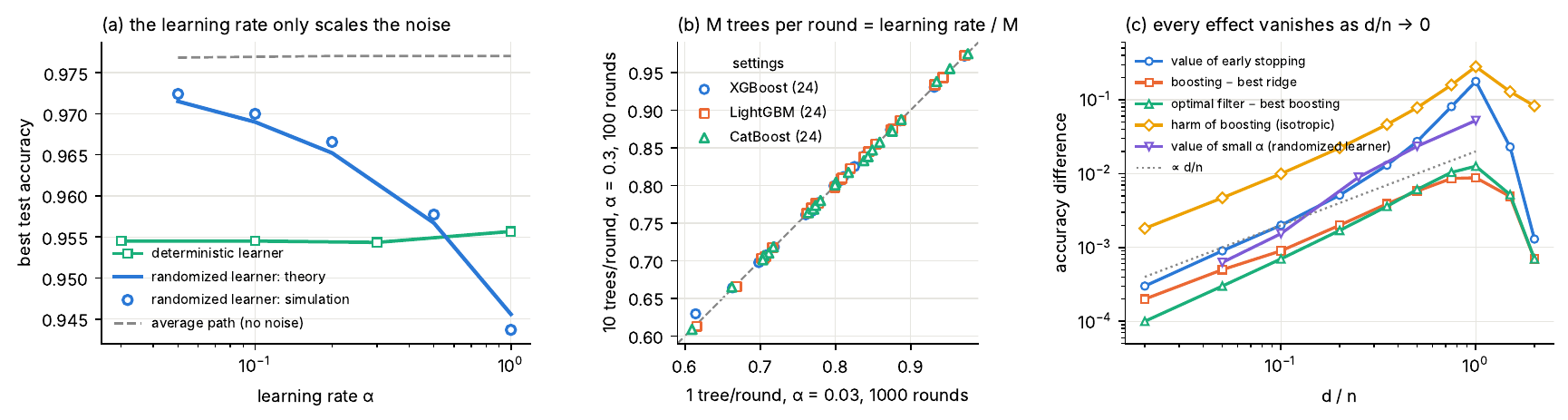}
\vskip -0.08in
\caption{Three predictions of the theory. (a)~Ridge learners on an anisotropic mixture ($d=300$, $n=600$). For a deterministic learner, the best accuracy does not depend on the learning rate~$\alpha$. A learner fitted on a random $30\%$ of the columns has a better average path (dashed line), but it pays a noise term proportional to $\alpha$. Theorem~\ref{thm:shrink} (line) predicts the simulations (circles). (b)~Ten trees per round with $\alpha=0.3$ against one tree per round with $\alpha=0.03$, for XGBoost, LightGBM and CatBoost in the 24 settings of Section~\ref{sec:algo}, averaged over 5 splits (Corollary~\ref{cor:width}). (c)~Five effects as functions of $d/n$ (Section~\ref{sec:classical}). Each one vanishes linearly as $d/n\to0$, where classical theory applies, and is largest near $d=n$.}
\label{fig:teaser}
\end{figure*}

Gradient boosting trains a sequence of small models, usually shallow decision trees \citep{friedman2001}. Each new tree is fitted to the errors that the current model still makes on the training data. Its output is multiplied by a number $\alpha\in(0,1]$, called the learning rate, and added to the model. Through XGBoost, LightGBM and CatBoost \citep{chen2016,ke2017,prokhorenkova2018}, gradient boosting is a standard method for tabular data \citep{grinsztajn2022}, even though tabular foundation models such as TabPFN now outperform it on datasets with up to 10{,}000 samples \citep{hollmann2025}.

Boosting is tuned with three rules of thumb. Use a small learning rate and many rounds. Fit each tree on a random subsample of the rows and columns of the data. Stop the training early, at the round with the lowest validation error. These rules were found by trial and error \citep{friedman2001,friedman2002}, and they work well in practice. The usual explanation is that they ``regularize'' the model, but this word does not say how. Does a small learning rate shrink the solution, as ridge regression does? Why should a method improve when each tree sees only half of the data? And why does the learning rate matter more when the trees are fitted on subsamples?

Classical statistics cannot answer these questions. It studies the regime where the number of features $d$ stays fixed while the number of samples $n$ grows. In that regime, boosting with linear base learners, run for many rounds, ends at Fisher's linear discriminant, which is the best linear classifier for two Gaussian classes with a common covariance (Section~\ref{sec:classical}). This holds for every learning rate and every subsampling scheme, and stopping early can only hurt. The rules of thumb must therefore concern effects that vanish when $d/n\to0$. These effects appear when $d$ is comparable to $n$.

This paper studies boosting in the proportional regime, where $d/n\to c\in(0,\infty)$, for two Gaussian classes. The analysis is based on the following observation. With a linear base learner, the weight vector after $t$ rounds can be written as $\bw_t=h_t(\hat S)\,\ba$. Here $\hat S$ is the sample covariance matrix, $\ba$ is half the difference between the two class means, and $h_t$ is a scalar function. Applying $h_t$ to $\hat S$ means the following: decompose $\ba$ along the eigenvectors of $\hat S$, and multiply the component along each eigenvector by $h_t(s)$, where $s$ is its eigenvalue. The learning rate, the number of rounds and the base learner only change the function $h_t$, which we call the \emph{filter} of the algorithm. We derive the exact limit of the test accuracy of every filter with random matrix theory (Theorem~\ref{thm:main}).

The formula leads to four findings.
\begin{itemize}
\item \emph{Boosting needs anisotropic noise.} If the noise has the same variance in every direction, no method that treats all directions alike beats the mean-difference classifier, which classifies a point $\bx$ by the sign of $\bx^\top\ba$ (Theorem~\ref{thm:bayes}). Boosting helps only when the noise variance differs across directions. Even then, standard boosting stays below the best filter, and boosting with momentum closes the gap.
\item \emph{The learning rate is not a regularizer.} With a base learner that has no randomness, the learning rate changes the number of rounds needed, not the best accuracy. With a randomized base learner, such as a tree fitted on a random subsample, the learning rate multiplies the variance that this randomness adds to the model (Theorem~\ref{thm:shrink}). Subsampling has a benefit and this cost. As a consequence, it helps at small learning rates and hurts at large ones.
\item \emph{Many trees per round can replace a small learning rate.} Averaging $M$ randomized trees in each round divides their variance by $M$. So $M$ trees per round with learning rate $\alpha$ behave like one tree per round with learning rate $\alpha/M$, and they need $M$ times fewer rounds (Corollary~\ref{cor:width}). For XGBoost, LightGBM and CatBoost, the two configurations differ in accuracy by 0.15 percentage point on average over 24 settings (Figure~\ref{fig:teaser}b). When the data are split across machines, fewer rounds mean fewer synchronizations, and training becomes several times faster (Figure~\ref{fig:fed}).
\item \emph{These effects are of order $d/n$} (Figure~\ref{fig:teaser}c), which is why classical theory does not see them. For trees on real data, $d/n$ predicts their size poorly, while the noise-to-signal ratio of a single randomized tree predicts it well (Section~\ref{sec:effdim}).
\end{itemize}
Section~\ref{sec:beyond} gives the exact training path of logistic boosting (Theorem~\ref{thm:dmft}). It also shows why greedy feature selection, the mechanism by which trees choose their splits, needs small learning rates (Theorem~\ref{thm:greedy}).

\section{Boosting as a Spectral Filter}\label{sec:filter}
We observe $n$ training pairs $(\bx_i,y_i)$ with $\bx_i\in\R^d$ and labels $y_i\in\{-1,+1\}$. We stack them in $X=[\bx_1,\dots,\bx_n]\in\R^{d\times n}$ and $\by\in\R^n$, and we use
\[
\hat S=\tfrac1nXX^\top,\qquad \ba=\tfrac1nX\by .
\]
The matrix $\hat S$ is the sample covariance matrix (without centering). When the two classes have the same size, $\ba$ is half the difference between the two class means. A point $\bx$ is classified by the sign of $\bx^\top\bw$, for a weight vector $\bw$.

The base learner is ridge regression. Fitted to a residual vector $\bm r\in\R^n$, it returns $\hat\bw(\bm r)=(\hat S+\lambda I)^{-1}X\bm r/n$, where $\lambda>0$ is the ridge penalty. Boosting with the squared loss ($L_2$-boosting) starts from $\bw_0=0$ and repeats, for $k=0,1,2,\dots$,
\begin{equation}\label{eq:boost}
\bw_{k+1}=\bw_k+\alpha\,\hat\bw(\by-X^\top\bw_k).
\end{equation}
The residual $\by-X^\top\bw_k$ contains the errors of the current model on the training set. Each round fits these errors and adds a fraction $\alpha$ of the fit to the model.

\begin{proposition}[Boosting is a spectral filter]\label{prop:filter}
For every $t\ge1$, $\bw_t=h_t(\hat S)\,\ba$ with
\[
h_t(s)=\frac1s\Big[1-\Big(1-\frac{\alpha s}{s+\lambda}\Big)^t\Big].
\]
\end{proposition}
The proof is in Appendix~\ref{app:filterproof}. If $\hat S=\sum_js_j\bv_j\bv_j^\top$ is the eigendecomposition of $\hat S$, then $\bw_t=\sum_jh_t(s_j)\,(\bv_j^\top\ba)\,\bv_j$. The filter decides how much of each direction of $\ba$ is kept. Directions with small eigenvalues are poorly estimated from the data. Ridge regression keeps only part of them, since its filter is proportional to $1/(s+\lambda)$. Each boosting round keeps a little more of them, and as $t\to\infty$ boosting reaches the unregularized filter $1/s$ of least squares. Gradient descent, iterated Tikhonov regularization, continuous-time boosting and boosting with a different learning rate at each round are also spectral filters (Table~\ref{tab:filters} in Appendix~\ref{app:results}). Only the function $h$ changes.

\section{Exact Test Accuracy}\label{sec:theory}
\begin{figure}[t]\centering
\includegraphics[width=\columnwidth]{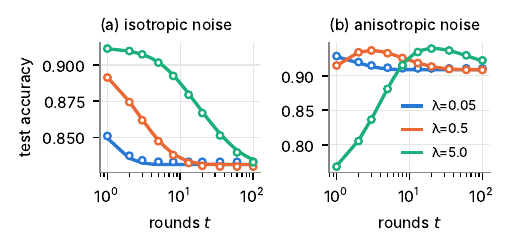}
\vskip -0.1in
\caption{Theorem~\ref{thm:main} against simulations ($d=400$, $n=800$). Test accuracy of ridge-learner boosting ($\alpha=1$) after $t$ rounds, for three ridge penalties $\lambda$. Lines: theory. Circles: simulations (24 draws). (a)~$C=I$ and $\bmu=1.5\,\bm e_1$. (b)~$C=\operatorname{diag}(4I_{d/2},\tfrac14I_{d/2})$, with $\bmu$ spread over the low-variance block and $\|\bmu\|=1$. Figure~\ref{fig:validfull} in Appendix~\ref{app:results} adds $d/n=2$.}
\label{fig:valid}
\end{figure}

\begin{assumption}[Gaussian mixture]\label{ass:gmm}
$\bx_i=y_i\bmu+C^{1/2}\bz_i$ with $\bz_i\sim\mathcal N(0,I_d)$ independent, and the labels are deterministic and balanced. As $n\to\infty$, $d/n\to c\in(0,\infty)$, $\|\bmu\|$ stays bounded and the eigenvalues of $C$ stay in a fixed interval $[c_-,c_+]\subset(0,\infty)$.
\end{assumption}

The two classes have means $\pm\bmu$ and the same noise covariance $C$. A test point $\bx=\epsilon\bmu+C^{1/2}\bz$ of class $\epsilon$ gets the score $\bx^\top\bw\sim\mathcal N(\epsilon m,v)$, with $m=\bmu^\top\bw$ and $v=\bw^\top C\bw$. The test accuracy is therefore $\Phi(m/\sqrt v)$, where $\Phi$ is the standard normal distribution function. We call $m/\sqrt v$ the signal-to-noise ratio (SNR) of the classifier. It remains to find the limits of $m$ and $v$ when $\bw=h(\hat S)\ba$. Our analysis rests on the following identity.

\begin{lemma}[Rank-one reduction]\label{lem:rank1}
In distribution, $\hat S=\ba\ba^\top+W$, where $W=\frac1nC^{1/2}Z_\perp Z_\perp^\top C^{1/2}$ with $Z_\perp\in\R^{d\times(n-1)}$ standard Gaussian, and $W$ is independent of $\ba=\bmu+C^{1/2}\bg/\sqrt n$, $\bg\sim\mathcal N(0,I_d)$.
\end{lemma}

All the label information is in the vector $\ba$; the matrix $W$ does not depend on the labels. Using the Sherman--Morrison formula, we write $m$ and $v$ as quadratic forms in $\ba$ around the resolvent of $W$, and we compute their limits with standard tools of random matrix theory (Appendix~\ref{app:main}). The limits involve the following functions. Let $\Rb(z)=(C/(1+\delta(z))-zI)^{-1}$, where $\delta(z)=\tr(C\Rb(z))/n$ solves this fixed-point equation \citep{couillet2022rmt}. Write $\Rb_k=\Rb(z_k)$, $\delta_k=\delta(z_k)$, $q(z)=\bmu^\top\Rb(z)\bmu$ and $q_k=q(z_k)$, and define
\begin{align*}
\psi(z)&=\frac{q(z)}{1+q(z)+\delta(z)},\\
T_{12}&=\frac{\frac1n\tr(C\Rb_1C\Rb_2)}{(1+\delta_1)(1+\delta_2)},\\
V(z_1,z_2)&=\frac{\bmu^\top\Rb_1C\Rb_2\bmu+\frac1n\tr(C\Rb_1C\Rb_2)}{(1-T_{12})(1+q_1+\delta_1)(1+q_2+\delta_2)}.
\end{align*}

\begin{theorem}[Test accuracy of every boosting filter]\label{thm:main}
Under Assumption~\ref{ass:gmm}, let $h$ be analytic near $[0,K]$, where $K$ bounds $\|\hat S\|$ almost surely for large $n$, and let $\Gamma$ be a contour around $[0,K]$. Then $m-\bar m\to0$ and $v-\bar v\to0$ almost surely, where
\begin{equation}\label{eq:main}
\begin{aligned}
\bar m&=-\frac{1}{2\pi i}\oint_\Gamma h(z)\,\psi(z)\,dz,\\
\bar v&=\frac{1}{(2\pi i)^2}\oint_\Gamma\oint_\Gamma h(z_1)h(z_2)\,V(z_1,z_2)\,dz_1dz_2 .
\end{aligned}
\end{equation}
If $\bar v$ stays away from zero, the accuracy converges to $\Phi(\bar m/\sqrt{\bar v})$.
\end{theorem}

The theorem separates the data from the algorithm. The data ($\bmu$, $C$ and $d/n$) enter only through the functions $\psi$ and $V$, and the algorithm enters only through its filter $h$. The integrals are evaluated numerically (Appendix~\ref{app:exp}), and Figure~\ref{fig:valid} shows that the formula matches simulations within Monte Carlo error already at $d=400$.

\section{When Does Boosting Improve Accuracy?}\label{sec:when}
\subsection{Isotropic Noise}
Suppose first that $C=I$, so that the noise has the same variance in every direction. We call a learning algorithm \emph{rotation-equivariant} if rotating all training inputs rotates the learned weights in the same way (in distribution, for a randomized algorithm). Such an algorithm treats all directions of the input space alike. Ridge regression, gradient descent and boosting with linear base learners are rotation-equivariant. Decision trees are not, because they split on individual features.

\begin{theorem}[No equivariant method beats the mean-difference classifier]\label{thm:bayes}
Let $C=I$. For every $n$, $d$ and $\bmu$, no rotation-equivariant algorithm has a higher expected test accuracy than the mean-difference classifier $\bx\mapsto\operatorname{sign}(\bx^\top\ba)$.
\end{theorem}

In the proof (Appendix~\ref{app:bayes}), equivariance makes the accuracy depend on $\bmu$ only through $\|\bmu\|$. Averaging over a uniformly random direction of $\bmu$ then gives a Bayesian problem, whose optimal classifier is $\operatorname{sign}(\bx^\top\ba)$. The theorem holds for any loss, any number of rounds and any equivariant base learner, including random projections and random features. For ridge boosting, the accuracy decreases with every round (Figure~\ref{fig:valid}a), and Theorem~\ref{thm:main} gives the loss of each filter (Corollary~\ref{cor:iso}). Trees, which are not equivariant, can beat it when the signal lies along a single feature, but not after a rotation (Appendix~\ref{app:coord}).

\subsection{Anisotropic Noise and Momentum}\label{sec:momentum}
\begin{figure}[t]\centering
\includegraphics[width=\columnwidth]{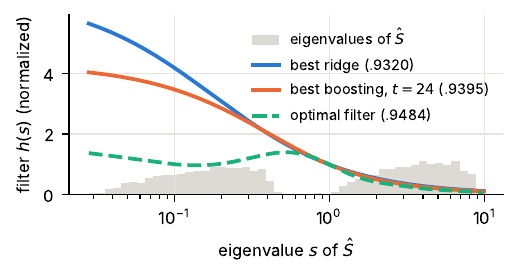}
\vskip -0.1in
\caption{Tuned filters in the example of Section~\ref{sec:momentum} ($d=600$, $n=1200$), with their test accuracy, over the histogram of the eigenvalues of $\hat S$. The filters of ridge regression and boosting decrease with the eigenvalue (Proposition~\ref{prop:cm}). The optimal filter does not.}
\label{fig:filtmain}
\end{figure}

When $C\neq I$, a filter can partly correct for the correlations of the noise, and boosting beats ridge regression. In an example with $d=600$, $n=1200$ and a mean $\bmu$ in the low-variance directions of $C$, the best ridge regression reaches an accuracy of $0.9320$ and the best boosting $0.9395$. The best filter in a rich family reaches $0.9484$ (Appendix~\ref{app:aniso}). Figure~\ref{fig:filtmain} shows the three filters and explains the gap.

\begin{proposition}[Monotonicity barrier]\label{prop:cm}
If every round uses a step $\alpha_k\in(0,1]$ and a penalty $\lambda_k>0$, the boosting filter is a non-increasing function of the eigenvalue. The same holds for gradient descent with step at most $1/\|\hat S\|$.
\end{proposition}

\paragraph{Why the barrier holds.} After $t$ rounds with steps $\alpha_k$, the part of the training residual along an eigenvector with eigenvalue $s$ has been multiplied by $\rho(s)=\prod_k\big(1-\alpha_ks/(s+\lambda_k)\big)$, and the filter is $h(s)=(1-\rho(s))/s$. When every $\alpha_k$ lies in $(0,1]$, each factor lies in $[0,1)$ and decreases with $s$: directions with large eigenvalues are fitted first. This forces $h$ to be non-increasing (Appendix~\ref{app:sched}).

\paragraph{Why it matters.} The optimal filter in Figure~\ref{fig:filtmain} is not monotone. It is roughly flat on the small eigenvalues, which carry the signal in this example, and it has a bump between the two groups of eigenvalues. Standard boosting cannot produce this shape, whatever $\lambda$, $\alpha$ and $t$.

\paragraph{How to break it.} The barrier disappears if the steps $\alpha_k$ may leave $(0,1]$. With $t$ rounds, boosting can then produce any filter of the form $h(s)=\sum_{j=1}^t\beta_j\,(s+\lambda)^{-j}$ (Proposition~\ref{prop:sched}). The best choice uses negative or complex steps. Complex steps come in conjugate pairs $\alpha,\bar\alpha$, so that the model stays real. Such a pair is equivalent to two real rounds, the second of which also adds a multiple of the previous update to the model, as in momentum methods (Appendix~\ref{app:sched}). With four rounds of this momentum boosting, the accuracy reaches $0.9474$, close to the optimal $0.9484$.

\section{What the Learning Rate Does}\label{sec:shrink}
We now turn to the learning rate. We call a base learner \emph{deterministic} if it returns the same fit every time it is applied to the same residuals, like ridge regression on all features. We call it \emph{randomized} if every round uses fresh random choices, like a tree or a ridge regression fitted on a random subsample of the rows or columns.

\paragraph{Deterministic learners.} For ridge boosting, the learning rate changes the number of rounds needed, but hardly the best accuracy. As $\alpha\to0$, the filter $h_t$ converges to the filter of a continuous path that depends only on the product $\tau=\alpha t$, which we call the boosting time (Table~\ref{tab:filters}). In our examples, the best accuracy over $\lambda$ and $t$ changes by less than $10^{-4}$ between $\alpha=1$ and $\alpha=0.02$. For a deterministic learner, a small learning rate only makes training longer.

\paragraph{Randomized learners.} We model a randomized linear learner as
\begin{equation}\label{eq:sa}
\bw_{k+1}=\bw_k+\alpha\,G_k\,(\ba-\hat S\bw_k),
\end{equation}
where $G_1,G_2,\dots$ are i.i.d.\ random $d\times d$ matrices, independent of the past rounds. Here $\ba-\hat S\bw_k=X(\by-X^\top\bw_k)/n$ is the correlation between the features and the current residual. Ridge regression on a random subset of the columns or rows, or on a random projection of the features, has this form, and deterministic ridge boosting is the case $G_k=(\hat S+\lambda I)^{-1}$. Let $\bar G=\E[G_k]$ be the averaged learner, and let $\bar\bw_k$ be the weights obtained by boosting with $\bar G$, a deterministic learner, and the same learning rate.

Each round adds $\alpha G_k(\ba-\hat S\bw_k)$ to the weights. We can write this as the averaged step $\alpha\bar G(\ba-\hat S\bw_k)$ plus a random error $\alpha(G_k-\bar G)(\ba-\hat S\bw_k)$, which has mean zero and a size proportional to $\alpha$. To reach a fixed boosting time $\tau=\alpha k$, the algorithm takes $k=\tau/\alpha$ rounds. The errors of different rounds are independent, so their variances add up, to a total of order $(\tau/\alpha)\cdot\alpha^2=\alpha\tau$. The averaged steps, on the other hand, follow a path that depends on $\tau$ but hardly on $\alpha$. Halving the learning rate therefore halves the variance at a given boosting time, as averaging two independent runs would. The next theorem makes this precise.

\begin{theorem}[Shrinkage law]\label{thm:shrink}
For the randomized learner \eqref{eq:sa}:
\begin{enumerate}[label=(\alph*)]
\item The average weights are those of the averaged learner: $\E[\bw_k]=\bar\bw_k$.
\item As $\alpha\to0$ with $\tau=\alpha k$ fixed, $\operatorname{Cov}(\bw_k)=\alpha\,\Pi(\tau)+O(\alpha^2)$, where the matrix $\Pi(\tau)$ does not depend on $\alpha$ and solves the linear equation \eqref{eq:lyap} of Appendix~\ref{app:shrinkres}.
\item If $m$ and $v$ concentrate around their means as $d\to\infty$, then, with $\Xi(\tau)=\tr\big(C\,\Pi(\tau)\big)$,
\[
\text{accuracy}=\Phi\Bigg(\frac{\bmu^\top\bar\bw_k}{\sqrt{\bar\bw_k^\top C\,\bar\bw_k+\alpha\,\Xi(\tau)}}\Bigg)+O(\alpha^2).
\]
\end{enumerate}
\end{theorem}

In this formula, the numerator and the first term under the square root are those of the averaged learner $\bar G$, and at a fixed boosting time they hardly depend on $\alpha$. The learning rate enters through the last term, $\alpha\,\Xi(\tau)$, which is the variance added by the randomness of the learner. Two consequences follow.

First, a smaller learning rate always reduces this variance. In terms of $1/\mathrm{SNR}^2$, the accuracy is an affine function of $\alpha$, with slope $\Xi/(\bmu^\top\bar\bw)^2$.

Second, randomization has a benefit and a cost. The benefit is that the averaged learner $\bar G$ can be better than the deterministic learner: for example, ridge regression on a random subset of columns acts on average like ridge regression with a larger penalty (Proposition~\ref{prop:sketch}). The cost is the variance $\alpha\,\Xi$. The benefit does not depend on $\alpha$, while the cost grows linearly with $\alpha$. This gives a threshold.

\begin{corollary}[Subsampling helps only at small learning rates]\label{cor:shrink}
Let $(\bar m_r,\bar v_r)$ and $(\bar m_d,\bar v_d)$ be the values of $\bmu^\top\bw$ and $\bw^\top C\bw$ along the averaged paths of a randomized and a deterministic learner, at a common boosting time, and suppose that $\bar m_r^2/\bar v_r>\bar m_d^2/\bar v_d$. To first order in $\alpha$, the randomized learner is more accurate if and only if $\alpha<\alpha_c=(\bar m_r^2\bar v_d/\bar m_d^2-\bar v_r)/\Xi$.
\end{corollary}

Figure~\ref{fig:teaser}a illustrates Theorem~\ref{thm:shrink} for ridge regression fitted on a random $30\%$ of the columns. The predicted best accuracy matches simulations within $0.003$ at every learning rate, while the average path (dashed line) does not depend on $\alpha$. XGBoost shows the same threshold (Appendix~\ref{app:crossover}), and for ridge regression on random projections of the features the law and $\alpha_c$ have closed forms (Theorem~\ref{thm:closed}). The same conclusions hold for every smooth loss, including the logistic loss. The randomness of the learner then also shifts the average weights, again by an amount proportional to $\alpha$ (Theorem~\ref{thm:smooth}).

\section{Many Trees per Round Instead of Small Steps}\label{sec:algo}
Section~\ref{sec:shrink} shows that, for a randomized learner, a small learning rate helps for one reason: it averages the learner's noise over many rounds. This suggests a more direct way to average. In \emph{wide boosting}, each round fits $M$ randomized learners to the same residuals, each with its own random subsample, and adds $\alpha$ times their average to the model. Standard boosting is the case $M=1$. Averaging $M$ independent copies of $G_k$ does not change the averaged learner $\bar G$, and it divides the variance of the random error of each round by $M$. In Theorem~\ref{thm:shrink}, this replaces $\alpha\,\Xi$ by $(\alpha/M)\,\Xi$.

\begin{corollary}[Width--learning rate equivalence]\label{cor:width}
To first order in $\alpha$, wide boosting with $M$ learners per round and learning rate $\alpha$ has the same test accuracy at boosting time $\tau$ as standard boosting with learning rate $\alpha/M$, and it needs $M$ times fewer rounds. With a deterministic learner, $M$ has no effect.
\end{corollary}

The two schemes differ only in the step size of their average paths, a deterministic effect that disappears when the number of rounds is tuned. The corollary also holds when $m$ fluctuates (Appendix~\ref{app:shrink}) and for every smooth loss (Theorem~\ref{thm:smooth}).

\paragraph{Experiments.} We test Corollary~\ref{cor:width} on gradient-boosted trees with three libraries. XGBoost already supports wide boosting: its parameter \texttt{num\_parallel\_tree} sets the number of trees averaged in each round. For LightGBM and CatBoost, we fit the $M$ trees of a round to the current gradients, each on its own subsample, and add their average to the model (Appendix~\ref{app:exp}). All trees have depth 3, and the loss is the logistic loss. Unless stated otherwise, each tree is fitted on a random half of the rows and a random half of the columns. We use 13 public datasets: \textsc{madelon}, \textsc{isolet} and 11 datasets from the benchmark of \citet{grinsztajn2022}. The five with 50 to 617 features get $n=5d$ or $n=d$ training points, so that $d/n\in\{0.2,1\}$, when the dataset is large enough; the eight with 7 to 26 features get $n=500$ and $n=2000$. This gives 24 settings, each repeated on 5 random splits. The number of rounds is chosen on a validation set.

\begin{table}[t]\centering\small
\caption{Accuracy difference between two configurations, in percentage points: mean over 24 settings and 95\% confidence interval. $(M,\alpha)$: $M$ trees per round, learning rate $\alpha$. Trees use half the rows and columns, except in the last row.}
\label{tab:libs}
\setlength{\tabcolsep}{1.5pt}\footnotesize
\begin{tabular}{@{}lcccc@{}}
\toprule
comparison & theory & XGBoost & LightGBM & CatBoost\\
\midrule
$(10,0.3)$ vs.\ $(1,0.03)$ & $\approx0$ & +0.05\,{\scriptsize$\pm$.14} & 0.00\,{\scriptsize$\pm$.07} & $-$0.05\,{\scriptsize$\pm$.10} \\
$(10,0.3)$ vs.\ $(1,0.3)$ & $>0$ & +1.11\,{\scriptsize$\pm$.49} & +1.27\,{\scriptsize$\pm$.49} & +0.79\,{\scriptsize$\pm$.29} \\
$(1,0.03)$ vs.\ $(1,0.3)$ & $>0$ & +1.06\,{\scriptsize$\pm$.39} & +1.27\,{\scriptsize$\pm$.52} & +0.84\,{\scriptsize$\pm$.28} \\
subsampling vs.\ none, $(1,1)$ & $<0$ & $-$2.13\,{\scriptsize$\pm$.66} & $-$2.12\,{\scriptsize$\pm$.66} & $-$0.46\,{\scriptsize$\pm$.30} \\
\midrule
row 2, no subsampling & $0$ & 0.00\,{\scriptsize$\pm$.00} & 0.00\,{\scriptsize$\pm$.00} & +0.63\,{\scriptsize$\pm$.34} \\
\bottomrule
\end{tabular}
\end{table}

\paragraph{Results.} Table~\ref{tab:libs} gives the differences in percentage points. Ten trees per round with learning rate $0.3$ and one tree per round with learning rate $0.03$ reach the same accuracy: for each library, the mean difference is at most $0.05$ point and its confidence interval contains zero (Figure~\ref{fig:teaser}b). The next three rows have the predicted signs, with confidence intervals that exclude zero: averaging trees helps at a fixed learning rate, a smaller learning rate helps, and subsampling hurts at learning rate~1. These signs hold in 22 to 24 of the 24 settings of each library, except the last one for CatBoost (17 settings). Without subsampling, averaging has no effect in XGBoost and LightGBM, as predicted for a deterministic learner. CatBoost differs because it adds random noise to the score of each candidate split (Appendix~\ref{app:exp}): its trees are random even without subsampling, which also explains its smaller loss from subsampling.

\begin{figure}[t]\centering
\includegraphics[width=\columnwidth]{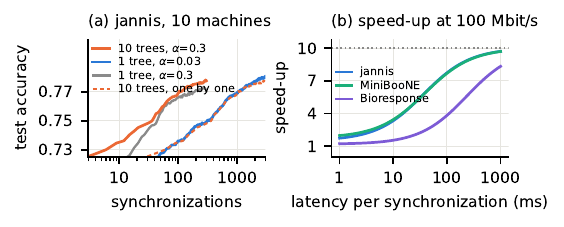}
\vskip -0.1in
\caption{Wide boosting with the data split across 10 machines (Appendix~\ref{app:compute}). (a)~Mean test accuracy over 5 splits against the number of synchronizations (\textsc{jannis}, $n=20{,}000$). Grown one by one (dashed), the ten trees of a round need ten times more synchronizations. (b)~Training time of $(1,0.03)$ divided by that of $(10,0.3)$.}
\label{fig:fed}
\end{figure}

\paragraph{Wall-clock time.} Wide boosting needs $M$ times fewer rounds than standard boosting with learning rate $\alpha/M$, for the same number of trees. Current libraries build the trees of a round one after the other, so on one machine this saves little (Appendix~\ref{app:compute} gives GPU timings). Rounds are expensive when the data are split across machines, as in distributed or federated training. A histogram-based tree learner then synchronizes once per tree level: every machine sends the gradient histograms of its rows, and a server adds them up and chooses the splits. The $M$ trees of a wide round can be grown together, with their histograms in the same messages, so that a round of depth-3 trees costs 3 synchronizations whatever $M$ is. In a simulation with 10 machines (Figure~\ref{fig:fed}), ten trees per round with $\alpha=0.3$ match one tree per round with $\alpha=0.03$ to within $0.005$ in accuracy, with 300 synchronizations instead of 3000 and the same number of bytes. With a latency of 100\,ms per synchronization and a bandwidth of 100\,Mbit/s, training is $7.7$ times faster on \textsc{jannis} and \textsc{MiniBooNE}, and $3.8$ times faster on \textsc{Bioresponse}, whose 419 features make the histograms larger. One tree per round with $\alpha=0.3$ is as cheap as wide boosting, but it loses $0.004$ to $0.034$ in accuracy.

\section{Why Classical Theory Misses These Effects}\label{sec:classical}
When $d$ is fixed and $n\to\infty$, $\hat S\to C+\bmu\bmu^\top$ and $\ba\to\bmu$, so every filter converges to $h(C+\bmu\bmu^\top)\bmu$. The least-squares filter $h(s)=1/s$, which boosting reaches after many rounds, gives $(C+\bmu\bmu^\top)^{-1}\bmu\propto C^{-1}\bmu$. This is Fisher's discriminant, the optimal classifier in this model. Classical theory therefore makes four predictions: boosting should run until convergence; ridge regression, gradient descent and boosting are equivalent once tuned; the learning rate and subsampling do not matter; and boosting does not change the accuracy under isotropic noise. In the proportional regime each prediction fails, by an amount proportional to $d/n$ when $d/n$ is small (Figure~\ref{fig:teaser}c). Classical asymptotics neglect terms of this order, and so they cannot explain the rules of thumb.

\subsection{Predicting the Size of the Effects for Trees}\label{sec:effdim}
\begin{figure}[t]\centering
\includegraphics[width=\columnwidth]{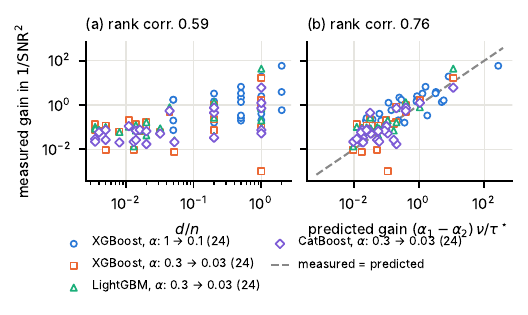}
\vskip -0.1in
\caption{Gain in $1/\mathrm{SNR}^2$ from a smaller learning rate, with subsampling, in 96 settings: XGBoost on 24 benchmark settings ($\alpha$ from $1$ to $0.1$, Appendix~\ref{app:bench}) and the settings of Table~\ref{tab:libs} ($\alpha$ from $0.3$ to $0.03$); 5 splits; one negative gain is shown at $10^{-3}$. (a)~Against $d/n$. (b)~Against the prediction $(\alpha_1-\alpha_2)\,\nu/\tau^\star$ of Section~\ref{sec:effdim}, which has no fitted constant.}
\label{fig:effdim}
\end{figure}

For linear learners, the effects of Section~\ref{sec:shrink} grow with $d/n$. For trees on real data, $d/n$ is only a rough guide. In our 96 settings, the gain from a smaller learning rate is small when $d/n$ is small, but at a given $d/n$ it varies by two to three orders of magnitude. Among the 44 settings with $d/n\ge0.2$, its rank correlation with $d/n$ is only $0.23$ (Figure~\ref{fig:effdim}a). The shrinkage law suggests a better predictor.

Let $\mathrm{SNR}=\Phi^{-1}(\text{accuracy})$. Theorem~\ref{thm:shrink} gives $1/\mathrm{SNR}^2=(\bar v+\alpha\,\Xi)/\bar m^2$, so lowering the learning rate from $\alpha_1$ to $\alpha_2$ reduces $1/\mathrm{SNR}^2$ by $(\alpha_1-\alpha_2)\,\Xi/\bar m^2$. The ratio $\Xi/\bar m^2$ compares the noise and the signal accumulated by the model, and both can be estimated from single trees. We fit the same tree on 16 random subsamples. The \emph{noise} of a tree is the variance of the 16 predictions at a test point, averaged over the test points. Its \emph{signal} is half the difference between the mean outputs of their average on the two classes. Let $\nu$ be the noise divided by the squared signal. During the first rounds, $\Xi$ and $\bar m$ both grow linearly with the boosting time $\tau$, as the sums of the noise and of the signal of the trees added so far. Hence $\Xi/\bar m^2\approx\nu/\tau$. At the best stopping time $\tau^\star$, measured with one run without subsampling, this gives the predicted gain $(\alpha_1-\alpha_2)\,\nu/\tau^\star$, with no fitted constant.

Figure~\ref{fig:effdim}b compares prediction and measurement. The rank correlation is $0.76$ over the 96 settings and $0.86$ among those with $d/n\ge0.2$. The prediction is too small by a factor of about $1.9$ (median), because the linear growth of the signal holds only for the first rounds and overestimates $\bar m$ at $\tau^\star$. For trees, the size of the effects is therefore set by the noise-to-signal ratio of a single tree per unit of boosting time, and not by $d/n$. For linear learners this ratio vanishes as $d/n\to0$, because the best stopping time grows without bound.

\section{Beyond the Squared Loss and Linear Learners}\label{sec:beyond}
\subsection{Logistic Boosting and AdaBoost}\label{sec:losses}
XGBoost and LightGBM use the logistic loss for classification, and AdaBoost is boosting with the exponential loss \citep{friedmanhastie2000}. With these losses, the model is no longer a filter applied to $\ba$. Theorem~\ref{thm:bayes} and the shrinkage law still hold (Theorem~\ref{thm:smooth}). Moreover, the whole training path can be computed exactly for a base learner that takes a plain gradient step, $\bw_{k+1}=\bw_k-\eta\nabla L(\bw_k)$, with $L(\bw)=\frac1n\sum_i\ell(y_i\bx_i^\top\bw)$ for a margin loss $\ell$. This is the limit of the ridge learner with a large penalty $\lambda$, with $\eta=\alpha/\lambda$.

\begin{theorem}[Exact path of logistic boosting]\label{thm:dmft}
Let Assumption~\ref{ass:gmm} hold with $C=\operatorname{diag}(c_bI_{d_b})$ made of finitely many blocks, $d_b/n\to\gamma_b$, and $\bmu$ inside one block, of variance $c_\mu$. Let $\ell$ be differentiable with a Lipschitz derivative, as the logistic and squared losses are. For every fixed number of rounds $k$, the test accuracy converges in probability to
\[
\Phi\Bigg(\frac{\|\bmu\|\,w_1(k)}{\sqrt{c_\mu\,w_1(k)^2+C_\theta(k,k)}}\Bigg),
\]
where the sequences $w_1$ and $C_\theta$ are defined by the recursion \eqref{eq:dmft} in Appendix~\ref{app:dmft}, provided that the denominator is positive.
\end{theorem}

\begin{figure}[t]\centering
\includegraphics[width=\columnwidth]{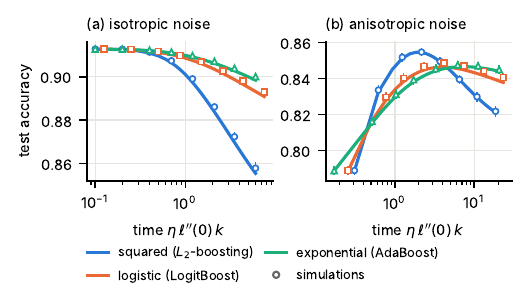}
\vskip -0.1in
\caption{Training paths of $L_2$-boosting, logistic boosting and AdaBoost with a gradient learner. Lines: the recursion of Theorem~\ref{thm:dmft}. Markers: simulations ($d=1000$, $n=2000$). Time is $\eta\,\ell''(0)\,k$, so that the three losses start at the same speed. (a)~$C=I$, $\|\bmu\|=1.5$. (b)~$C=\operatorname{diag}(2I,\frac12I)$, $\bmu$ in the low-variance block, $\|\bmu\|=1$.}
\label{fig:losses}
\end{figure}

The recursion follows one typical training point. Its margin $y_i\bx_i^\top\bw_k$ is the sum of a signal term, proportional to the weight $w_1$ along $\bmu$, of a Gaussian process, and of a memory term that accounts for the influence of the point itself on the weights. Our proof reduces the mixture to centered Gaussian data, for which such dynamical mean-field equations are proved \citep{celentano2021,gerbelot2024}: after the labels are flipped, the class mean contributes a single deterministic coordinate, $w_1$, which we control by induction over the rounds (Appendix~\ref{app:dmft}). The exponential loss of AdaBoost has a derivative that is not Lipschitz, so the theorem does not cover it, but the recursion matches simulations to $0.003$ for all three losses (Figure~\ref{fig:losses}).

Figure~\ref{fig:losses} shows two facts. Under isotropic noise, every loss starts at the mean-difference classifier and then loses accuracy, as Theorem~\ref{thm:bayes} requires. Under anisotropic noise, every loss first gains and then loses accuracy, and the squared loss reaches the highest accuracy: $0.855$, against $0.846$ for the logistic loss and $0.847$ for the exponential loss. This agrees with a classical result of \citet{efron1975}: for Gaussian classes, logistic regression is less efficient than linear discriminant analysis. On such data the loss matters much less than the base learner: XGBoost, too, reaches the same accuracy with the squared and the logistic loss, within $0.005$ (Appendix~\ref{app:coord}).

\subsection{Greedy Feature Selection}\label{sec:greedymain}
Trees choose each split by looking at the residuals of the current model. This greedy choice gives a second reason to use a small learning rate. We study it on the simplest greedy learner.

\paragraph{Componentwise boosting.} At each round, componentwise $L_2$-boosting selects the single feature that is most correlated with the current residual, fits it by least squares, and adds $\alpha$ times the fit to the model \citep{buhlmannyu2003}. With a small learning rate, it follows forward stagewise regression, a close relative of the lasso \citep{efron2004,hastie2007}. We study the opposite case, $\alpha=1$, in a sparse model: $C=I$ and $\bmu$ has only $k$ nonzero coordinates. The corresponding $k$ features carry the signal, and the other $d-k$ features are pure noise.

\begin{figure}[t]\centering
\includegraphics[width=\columnwidth]{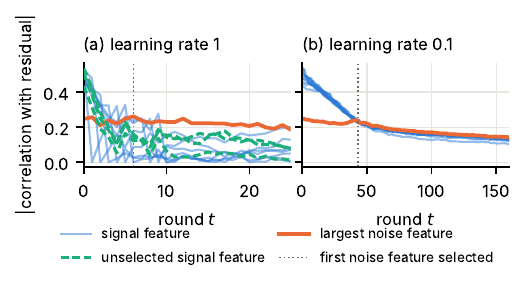}
\vskip -0.1in
\caption{Componentwise boosting in a sparse model ($d=300$, $n=150$, $k=10$ signal features with $\mu_j=0.55$). Each line shows the absolute correlation of one feature with the residual. (a)~With learning rate $1$, three signal features fall below the largest noise correlation before they are selected, and they stay unselected while noise features are fitted. (b)~With learning rate $0.1$, all signal correlations decrease together, and every signal feature is selected before the first noise feature.}
\label{fig:wall}
\end{figure}

\paragraph{The noise threshold.} At every round, some noise feature is correlated with the residual by chance. Among $d$ noise features, the largest correlation is about $\sqrt{2\log d/n}$, and we call this level the \emph{noise threshold}. A signal feature can be selected only while its correlation with the residual is above the threshold. Figure~\ref{fig:wall}a shows what happens with $\alpha=1$. Fitting one signal feature removes a large part of the residual. This also lowers the correlations of the signal features not yet fitted, because part of their signal is already explained. After a few rounds, the remaining signal features fall below the threshold, and a noise feature is selected. Fitting a noise feature lowers the signal correlations a little more, while the threshold stays about the same, so the remaining signal features stay below it and noise features are fitted instead. With $\alpha=0.1$ (Figure~\ref{fig:wall}b), each round removes only a small part of the residual. All signal correlations then decrease together, and every signal feature is selected before the threshold is reached.

\begin{theorem}[Greedy selection at learning rate 1]\label{thm:greedy}
Let $C=I$, let $\bmu$ have $k$ nonzero coordinates, with $k$ and these coordinates fixed, and let $n,d\to\infty$ with $(2\log d)/n\to\vartheta^2$. For componentwise boosting with $\alpha=1$ and every fixed number of rounds, the signal weights and the norm of the noise weights converge in probability to the output of an explicit recursion on the $k$ signal features (Theorem~\ref{thm:greedyfull} in Appendix~\ref{app:greedyres}). In this limit, once a noise feature has been selected, no signal feature is ever selected again.
\end{theorem}

The selection error therefore depends on $\vartheta^2=(2\log d)/n$, the squared noise threshold, and not on $d/n$. Greedy selection also explains why, without subsampling, a ten times smaller learning rate still improves XGBoost and LightGBM by about $0.002$ (Appendix~\ref{app:widthpractice}).

\section{Related Work}
\paragraph{Boosting and spectral regularization.} Early stopping and ridge regression are both spectral regularization methods \citep{yao2007,bauer2007}, and the risks of gradient flow and ridge regression stay within a constant factor along their paths \citep{ali2019}. \citet{buhlmannyu2003} analyzed $L_2$-boosting in the classical regime. In high dimensions, \citet{liangsur2022} characterized the max-margin limit of AdaBoost, and recent work studies $\ell_2$-boosting over fixed dictionaries \citep{su2026l2boost} and early-stopped gradient descent for mixtures \citep{buna2026}.

\paragraph{Random matrix theory.} Random matrix theory gives the exact performance of many linear classifiers on Gaussian mixtures, including ridge-type classifiers \citep{dobribanwager2018,couillet2022rmt}, least-squares support vector machines and multi-task learners \citep{tiomoko2021,ilbert2024}, PCA-based classifiers \citep{tiomoko2023}, preconditioned gradient descent \citep{amari2021} and ensembles trained on random subsets of the data \citep{cherkaoui2025}. Each analysis covers one estimator, while Theorem~\ref{thm:main} covers all spectral filters.

\paragraph{Dynamics and randomized learners.} Dynamical mean-field theory for gradient descent on Gaussian mixtures goes back to \citet{mignacco2020}, and it is rigorous for centered Gaussian data \citep{celentano2021,gerbelot2024}. Our learner models use results on sketched ridge regression \citep{lejeune2024,bach2024} and random features \citep{louart2018,mei2022,hulu2023,dandi2023,jacot2020}. Bagging and boosting have been combined before \citep{pavlov2010,coulombe2021}; Corollary~\ref{cor:width} gives their exact exchange rate. Distributed and federated tree learners exchange gradient histograms at every tree level \citep{chen2016,meng2016,li2020fedgbdt}. \citet{meng2016} reduce the size of these messages; wide rounds reduce their number.

\section{Conclusion}
We gave an exact theory of boosting with linear base learners in the proportional regime. For a deterministic learner, the learning rate mostly sets the number of rounds. For a randomized learner, it scales the variance added by the randomness, as averaging does. This explains the rules of thumb and gives a new one: $M$ trees per round can replace a learning rate $M$ times smaller, which saves time when rounds are expensive. Trees are covered by an exact reduction given their splits (Proposition~\ref{prop:xgb}), by a measurable noise-to-signal ratio and by experiments, but not by a theorem. Theorem~\ref{thm:dmft} does not cover the exponential loss, and $K$ classes need a rank-$K$ version of Lemma~\ref{lem:rank1}.

\ifsubmission\else
\fi

\section*{Impact Statement}
This paper explains when and why common heuristics for gradient boosting work, and gives a rule for trading the learning rate against the number of trees per round. Its main effect should be cheaper and better-understood tuning of tabular models. We do not see societal consequences specific to this work beyond those of tabular machine learning in general.


\bibliography{refs}

@inproceedings{ali2019,
  author = {Ali, Alnur and Kolter, J. Zico and Tibshirani, Ryan J.},
  title = {A continuous-time view of early stopping for least squares regression},
  booktitle = {International Conference on Artificial Intelligence and Statistics (AISTATS)},
  year = {2019}}

@inproceedings{amari2021,
  author = {Amari, Shun-ichi and Ba, Jimmy and Grosse, Roger and Li, Xuechen and Nitanda, Atsushi and Suzuki, Taiji and Wu, Denny and Xu, Ji},
  title = {When does preconditioning help or hurt generalization?},
  booktitle = {International Conference on Learning Representations (ICLR)},
  year = {2021}}

@article{bach2024,
  author = {Bach, Francis},
  title = {High-dimensional analysis of double descent for linear regression with random projections},
  journal = {SIAM Journal on Mathematics of Data Science},
  year = {2024}}

@book{baisilverstein2010,
  author = {Bai, Zhidong and Silverstein, Jack W.},
  title = {Spectral Analysis of Large Dimensional Random Matrices},
  publisher = {Springer},
  year = {2010}}

@article{bauer2007,
  author = {Bauer, Frank and Pereverzev, Sergei and Rosasco, Lorenzo},
  title = {On regularization algorithms in learning theory},
  journal = {Journal of Complexity},
  year = {2007}}

@article{bayati2012,
  author = {Bayati, Mohsen and Montanari, Andrea},
  title = {The {LASSO} risk for {G}aussian matrices},
  journal = {IEEE Transactions on Information Theory},
  year = {2012}}

@book{blm2013,
  author = {Boucheron, St{\'e}phane and Lugosi, G{\'a}bor and Massart, Pascal},
  title = {Concentration Inequalities: A Nonasymptotic Theory of Independence},
  publisher = {Oxford University Press},
  year = {2013}}

@article{buhlmannyu2003,
  author = {B{\"u}hlmann, Peter and Yu, Bin},
  title = {Boosting with the ${L}_2$ loss: regression and classification},
  journal = {Journal of the American Statistical Association},
  year = {2003}}

@misc{buna2026,
  author = {Buna, A. and Liu, S. X. and Rebeschini, P.},
  title = {Minimax optimal early-stopped gradient descent for {G}aussian mixture classification},
  howpublished = {arXiv:2608.06250},
  year = {2026}}

@misc{celentano2021,
  author = {Celentano, Michael and Cheng, Chen and Montanari, Andrea},
  title = {The high-dimensional asymptotics of first order methods with random data},
  howpublished = {arXiv:2112.07572},
  year = {2021}}

@article{chatterjee2006,
  author = {Chatterjee, Sourav},
  title = {A generalization of the {L}indeberg principle},
  journal = {Annals of Probability},
  year = {2006}}

@article{chatterjee2009,
  author = {Chatterjee, Sourav},
  title = {Fluctuations of eigenvalues and second order {P}oincar{\'e} inequalities},
  journal = {Probability Theory and Related Fields},
  year = {2009}}

@inproceedings{chen2016,
  author = {Chen, Tianqi and Guestrin, Carlos},
  title = {{XGBoost}: A scalable tree boosting system},
  booktitle = {ACM SIGKDD International Conference on Knowledge Discovery and Data Mining},
  year = {2016}}

@misc{coulombe2021,
  author = {{Goulet Coulombe}, Philippe},
  title = {Slow-growing trees},
  howpublished = {arXiv:2103.01926},
  year = {2021}}

@book{couillet2022rmt,
  author = {Couillet, Romain and Liao, Zhenyu},
  title = {Random Matrix Methods for Machine Learning},
  publisher = {Cambridge University Press},
  year = {2022}}

@inproceedings{dandi2023,
  author = {Dandi, Yatin and Stephan, Ludovic and Krzakala, Florent and Loureiro, Bruno and Zdeborov{\'a}, Lenka},
  title = {Universality laws for {G}aussian mixtures in generalized linear models},
  booktitle = {Advances in Neural Information Processing Systems (NeurIPS)},
  year = {2023}}

@article{dobribanwager2018,
  author = {Dobriban, Edgar and Wager, Stefan},
  title = {High-dimensional asymptotics of prediction: ridge regression and classification},
  journal = {Annals of Statistics},
  year = {2018}}

@article{efron1975,
  author = {Efron, Bradley},
  title = {The efficiency of logistic regression compared to normal discriminant analysis},
  journal = {Journal of the American Statistical Association},
  year = {1975}}

@article{efron2004,
  author = {Efron, Bradley and Hastie, Trevor and Johnstone, Iain and Tibshirani, Robert},
  title = {Least angle regression},
  journal = {Annals of Statistics},
  year = {2004}}

@article{elkaroui2010,
  author = {{El Karoui}, Noureddine},
  title = {The spectrum of kernel random matrices},
  journal = {Annals of Statistics},
  year = {2010}}

@article{friedman2001,
  author = {Friedman, Jerome H.},
  title = {Greedy function approximation: a gradient boosting machine},
  journal = {Annals of Statistics},
  year = {2001}}

@article{friedman2002,
  author = {Friedman, Jerome H.},
  title = {Stochastic gradient boosting},
  journal = {Computational Statistics \& Data Analysis},
  year = {2002}}

@article{friedmanhastie2000,
  author = {Friedman, Jerome and Hastie, Trevor and Tibshirani, Robert},
  title = {Additive logistic regression: a statistical view of boosting},
  journal = {Annals of Statistics},
  year = {2000}}

@article{gerbelot2024,
  author = {Gerbelot, C{\'e}dric and Troiani, Emanuele and Mignacco, Francesca and Krzakala, Florent and Zdeborov{\'a}, Lenka},
  title = {Rigorous dynamical mean-field theory for stochastic gradient descent methods},
  journal = {SIAM Journal on Mathematics of Data Science},
  year = {2024}}

@article{golubvarga1961,
  author = {Golub, Gene H. and Varga, Richard S.},
  title = {Chebyshev semi-iterative methods, successive overrelaxation iterative methods, and second order {R}ichardson iterative methods},
  journal = {Numerische Mathematik},
  year = {1961}}

@inproceedings{grinsztajn2022,
  author = {Grinsztajn, L{\'e}o and Oyallon, Edouard and Varoquaux, Ga{\"e}l},
  title = {Why do tree-based models still outperform deep learning on typical tabular data?},
  booktitle = {NeurIPS Datasets and Benchmarks Track},
  year = {2022}}

@inproceedings{guyon2004,
  author = {Guyon, Isabelle and Gunn, Steve and Ben-Hur, Asa and Dror, Gideon},
  title = {Result analysis of the {NIPS} 2003 feature selection challenge},
  booktitle = {Advances in Neural Information Processing Systems (NeurIPS)},
  year = {2004}}

@article{hastie2007,
  author = {Hastie, Trevor and Taylor, Jonathan and Tibshirani, Robert and Walther, Guenther},
  title = {Forward stagewise regression and the monotone lasso},
  journal = {Electronic Journal of Statistics},
  year = {2007}}

@article{hulu2023,
  author = {Hu, Hong and Lu, Yue M.},
  title = {Universality laws for high-dimensional learning with random features},
  journal = {IEEE Transactions on Information Theory},
  year = {2023}}

@inproceedings{jacot2020,
  author = {Jacot, Arthur and {\c{S}}im{\c{s}}ek, Berfin and Spadaro, Francesco and Hongler, Cl{\'e}ment and Gabriel, Franck},
  title = {Implicit regularization of random feature models},
  booktitle = {International Conference on Machine Learning (ICML)},
  year = {2020}}

@book{leadbetter1983,
  author = {Leadbetter, M. R. and Lindgren, Georg and Rootz{\'e}n, Holger},
  title = {Extremes and Related Properties of Random Sequences and Processes},
  publisher = {Springer},
  year = {1983}}

@article{lejeune2024,
  author = {LeJeune, Daniel and Patil, Pratik and Javadi, Hamid and Baraniuk, Richard G. and Tibshirani, Ryan J.},
  title = {Asymptotics of the sketched pseudoinverse},
  journal = {SIAM Journal on Mathematics of Data Science},
  year = {2024}}

@article{liangsur2022,
  author = {Liang, Tengyuan and Sur, Pragya},
  title = {A precise high-dimensional asymptotic theory for boosting and minimum-$\ell_1$-norm interpolated classifiers},
  journal = {Annals of Statistics},
  year = {2022}}

@article{louart2018,
  author = {Louart, Cosme and Liao, Zhenyu and Couillet, Romain},
  title = {A random matrix approach to neural networks},
  journal = {Annals of Applied Probability},
  year = {2018}}

@article{mei2022,
  author = {Mei, Song and Montanari, Andrea},
  title = {The generalization error of random features regression: precise asymptotics and the double descent curve},
  journal = {Communications on Pure and Applied Mathematics},
  year = {2022}}

@inproceedings{mignacco2020,
  author = {Mignacco, Francesca and Krzakala, Florent and Urbani, Pierfrancesco and Zdeborov{\'a}, Lenka},
  title = {Dynamical mean-field theory for stochastic gradient descent in {G}aussian mixture classification},
  booktitle = {Advances in Neural Information Processing Systems (NeurIPS)},
  year = {2020}}

@article{miolane2021,
  author = {Miolane, L{\'e}o and Montanari, Andrea},
  title = {The distribution of the {L}asso: uniform control over sparse balls and adaptive parameter tuning},
  journal = {Annals of Statistics},
  year = {2021}}

@inproceedings{montanarisaeed2022,
  author = {Montanari, Andrea and Saeed, Basil N.},
  title = {Universality of empirical risk minimization},
  booktitle = {Conference on Learning Theory (COLT)},
  year = {2022}}

@inproceedings{pavlov2010,
  author = {Pavlov, D. and Gorodilov, A. and Brunk, C.},
  title = {{BagBoo}: a scalable hybrid bagging-the-boosting model},
  booktitle = {ACM International Conference on Information and Knowledge Management (CIKM)},
  year = {2010}}

@article{rubio2011,
  author = {Rubio, Francisco and Mestre, Xavier},
  title = {Spectral convergence for a general class of random matrices},
  journal = {Statistics \& Probability Letters},
  year = {2011}}

@misc{su2026l2boost,
  author = {Su, Y. and Li, J. and Liu, Y.},
  title = {When does $\ell_2$-boosting overfit benignly? {H}igh-dimensional risk asymptotics and the $\ell_1$ implicit bias},
  howpublished = {arXiv:2605.06314},
  year = {2026}}

@article{thrampoulidis2018,
  author = {Thrampoulidis, Christos and Abbasi, Ehsan and Hassibi, Babak},
  title = {Precise error analysis of regularized ${M}$-estimators in high dimensions},
  journal = {IEEE Transactions on Information Theory},
  year = {2018}}

@article{yao2007,
  author = {Yao, Yuan and Rosasco, Lorenzo and Caponnetto, Andrea},
  title = {On early stopping in gradient descent learning},
  journal = {Constructive Approximation},
  year = {2007}}

@inproceedings{ke2017,
  author = {Ke, Guolin and Meng, Qi and Finley, Thomas and Wang, Taifeng and Chen, Wei and Ma, Weidong and Ye, Qiwei and Liu, Tie-Yan},
  title = {{LightGBM}: A highly efficient gradient boosting decision tree},
  booktitle = {Advances in Neural Information Processing Systems (NeurIPS)},
  year = {2017}}

@inproceedings{prokhorenkova2018,
  author = {Prokhorenkova, Liudmila and Gusev, Gleb and Vorobev, Aleksandr and Dorogush, Anna Veronika and Gulin, Andrey},
  title = {{CatBoost}: unbiased boosting with categorical features},
  booktitle = {Advances in Neural Information Processing Systems (NeurIPS)},
  year = {2018}}

@article{hollmann2025,
  author = {Hollmann, Noah and M{\"u}ller, Samuel and Purucker, Lennart and Krishnakumar, Arjun and K{\"o}rfer, Max and Hoo, Shi Bin and Schirrmeister, Robin Tibor and Hutter, Frank},
  title = {Accurate predictions on small data with a tabular foundation model},
  journal = {Nature},
  volume = {637},
  pages = {319--326},
  year = {2025}}

@inproceedings{tiomoko2021,
  author = {Tiomoko, Malik and Tiomoko Ali, Hafiz and Couillet, Romain},
  title = {Deciphering and optimizing multi-task learning: a random matrix approach},
  booktitle = {International Conference on Learning Representations (ICLR)},
  year = {2021}}

@inproceedings{tiomoko2023,
  author = {Tiomoko, Malik and Couillet, Romain and Pascal, Fr{\'e}d{\'e}ric},
  title = {{PCA}-based multi-task learning: a random matrix approach},
  booktitle = {International Conference on Machine Learning (ICML)},
  year = {2023}}

@inproceedings{ilbert2024,
  author = {Ilbert, Romain and Tiomoko, Malik and Louart, Cosme and Odonnat, Ambroise and Feofanov, Vasilii and Palpanas, Themis and Redko, Ievgen},
  title = {Analysing multi-task regression via random matrix theory with application to time series forecasting},
  booktitle = {Advances in Neural Information Processing Systems (NeurIPS)},
  year = {2024}}

@misc{cherkaoui2025,
  author = {Cherkaoui, Hamza and Tiomoko, Malik and Seddik, Mohamed El Amine and Louart, Cosme and Schnoor, Ekkehard and K{\'e}gl, Bal{\'a}zs},
  title = {High-dimensional analysis of bootstrap ensemble classifiers},
  howpublished = {arXiv:2505.14587},
  year = {2025}}

@inproceedings{celentano2020,
  author = {Celentano, Michael and Montanari, Andrea and Wu, Yuchen},
  title = {The estimation error of general first order methods},
  booktitle = {Conference on Learning Theory (COLT)},
  year = {2020}}

@article{javanmard2013,
  author = {Javanmard, Adel and Montanari, Andrea},
  title = {State evolution for general approximate message passing algorithms, with applications to spatial coupling},
  journal = {Information and Inference: A Journal of the IMA},
  year = {2013}}

@inproceedings{meng2016,
  title     = {A Communication-Efficient Parallel Algorithm for Decision Tree},
  author    = {Meng, Qi and Ke, Guolin and Wang, Taifeng and Chen, Wei and Ye, Qiwei and Ma, Zhi-Ming and Liu, Tie-Yan},
  booktitle = {Advances in Neural Information Processing Systems (NeurIPS)},
  pages     = {1279--1287},
  year      = {2016}
}

@inproceedings{li2020fedgbdt,
  title     = {Practical Federated Gradient Boosting Decision Trees},
  author    = {Li, Qinbin and Wen, Zeyi and He, Bingsheng},
  booktitle = {Proceedings of the AAAI Conference on Artificial Intelligence},
  pages     = {4642--4649},
  year      = {2020}
}
\bibliographystyle{icml2027}   

\newpage
\appendix
\onecolumn
\section{Additional Results}\label{app:results}
This appendix collects the results that the main text only states or mentions, in the order of the main text. All proofs are in Appendix~\ref{app:proofs}.

\subsection{Boosting Variants as Spectral Filters}
Table~\ref{tab:filters} lists the boosting-type algorithms that are spectral filters $\bw=h(\hat S)\ba$. Since the classifier depends on $\bw$ only through its direction, $h$ matters only up to a constant factor.

\begin{table}[h]\centering\small
\caption{Boosting-type algorithms as spectral filters $\bw=h(\hat S)\ba$.}
\label{tab:filters}
\begin{tabular}{@{}lll@{}}
\toprule
algorithm & filter $h(s)$ & residual multiplier $1-s\,h(s)$\\
\midrule
ridge ($=$ boosting with $t=1$) & $\alpha/(s+\lambda)$ & $1-\alpha s/(s+\lambda)$\\
$L_2$-boosting, ridge learner & $\big[1-(1-\frac{\alpha s}{s+\lambda})^t\big]/s$ & $(1-\frac{\alpha s}{s+\lambda})^t$\\
iterated Tikhonov ($\alpha=1$) & $\sum_{k=1}^t\lambda^{k-1}(s+\lambda)^{-k}$ & $\big(\frac{\lambda}{s+\lambda}\big)^t$\\
gradient descent ($\lambda\to\infty$, $\alpha=\eta\lambda$) & $[1-(1-\eta s)^t]/s$ & $(1-\eta s)^t$\\
boosting flow ($\alpha\to0$, $\alpha t=\tau$) & $[1-e^{-\tau s/(s+\lambda)}]/s$ & $e^{-\tau s/(s+\lambda)}$\\
ridgeless ($t\to\infty$) & $1/s$ & $0$\\
scheduled steps $\alpha_1,\dots,\alpha_t$ & $\big[1-\prod_k(1-\frac{\alpha_k s}{s+\lambda})\big]/s$ & $\prod_k(1-\frac{\alpha_k s}{s+\lambda})$\\
\bottomrule
\end{tabular}
\end{table}

There is a second way to read Proposition~\ref{prop:filter}. Let $Q(z)=(\hat S-zI)^{-1}$ be the resolvent of $\hat S$. For $\alpha=1$, $h_t(\hat S)=\sum_{j<t}\lambda^jQ(-\lambda)^{j+1}$, and $Q(z)^{j+1}=\partial_z^jQ(z)/j!$. So $t$ rounds compute the first $t$ terms of the Taylor series of $z\mapsto Q(z)\ba$ around $z=-\lambda$, evaluated at the ridgeless point $z=0$. Boosting walks from ridge ($t=1$) to the ridgeless solution ($t\to\infty$), one derivative of the resolvent per round. This is also why an analysis that keeps only the diagonal of $Q$ cannot capture the dependence on $t$.

\subsection{Evaluating Theorem~\ref{thm:main}}
\begin{figure}[h]\centering
\includegraphics[width=\textwidth]{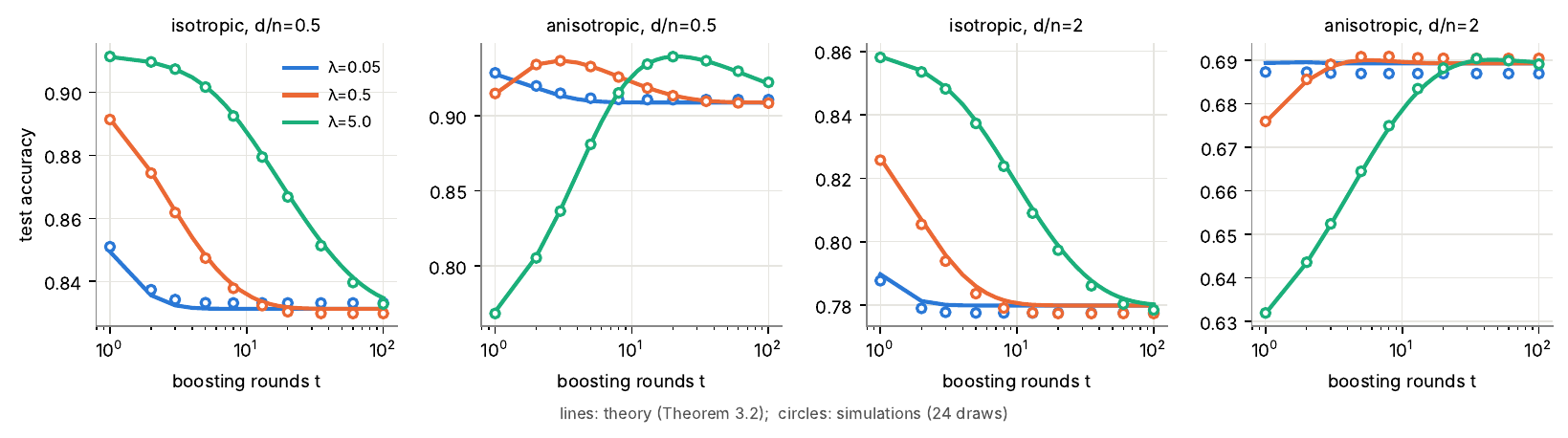}
\caption{Theorem~\ref{thm:main} against simulations. Test accuracy of ridge-learner boosting ($\alpha=1$) as a function of the number of rounds $t$, for three ridge penalties $\lambda$. Lines: theory. Circles: simulations (24 draws). Isotropic model: $\bmu=1.5\,\bm e_1$ and $C=I$. Anisotropic model: $C=\operatorname{diag}(4I_{d/2},\tfrac14I_{d/2})$ with $\bmu$ spread over the low-variance block and $\|\bmu\|=1$. Left pair: $d=400$, $n=800$. Right pair: $d=800$, $n=400$. The remaining deviations are within Monte Carlo error (the standard deviation of $m$ across draws is about $0.016$).}
\label{fig:validfull}
\end{figure}

For the rational filters of boosting, $h(z)=O(1/z)$ at infinity, so the contour $\Gamma$ of Theorem~\ref{thm:main} can be shrunk to a small circle around the pole $-\lambda$ (with the sign reversed). The integrand is then smooth, and the formula takes a fraction of a second to evaluate. Appendix~\ref{app:exp} gives the numerical details. Figure~\ref{fig:validfull} compares the formula with simulations in four settings.

\subsection{Isotropic Noise: What Each Filter Loses}
Under isotropic noise, Theorem~\ref{thm:bayes} says that no filter beats the mean-difference classifier. Theorem~\ref{thm:main} says exactly how much each filter loses. The two spectral measures that define $\bar m$ and $\bar v$ become proportional, and the formula collapses.

\begin{corollary}[What each filter loses under isotropic noise]\label{cor:iso}
Let $C=I_d$ and let $F$ be the limiting spectral measure of $\hat S$ seen from $\ba$, that is, the measure whose Stieltjes transform is $\lim\ba^\top Q(z)\ba$. Its total mass is $\|\bmu\|^2+c$. For every filter $h$,
\[
\bar m=\frac{\|\bmu\|^2}{\|\bmu\|^2+c}\int h\,dF,\qquad \bar v=\int h^2\,dF,\qquad
\text{accuracy}\to\Phi\Bigg(\frac{\|\bmu\|^2}{\sqrt{\|\bmu\|^2+c}}\cdot\frac{\int h\,dF}{\sqrt{F(\R)\int h^2dF}}\Bigg).
\]
The last factor is at most $1$, with equality if and only if $h$ is constant on the support of $F$.
\end{corollary}

The constant filter gives the mean-difference classifier. In Figure~\ref{fig:validfull} (first and third panels), accuracy falls with every round. The classical intuition that early-stopped boosting behaves like a well-tuned ridge is exactly right here, but for a deflating reason: the best ridge regression, the best gradient descent and the best boosting all reduce to the mean-difference classifier (Table~\ref{tab:main}, first row).

\subsection{Anisotropic Noise: The Optimal Filter and Momentum}\label{app:aniso}
\begin{figure}[h]\centering
\includegraphics[width=0.92\textwidth]{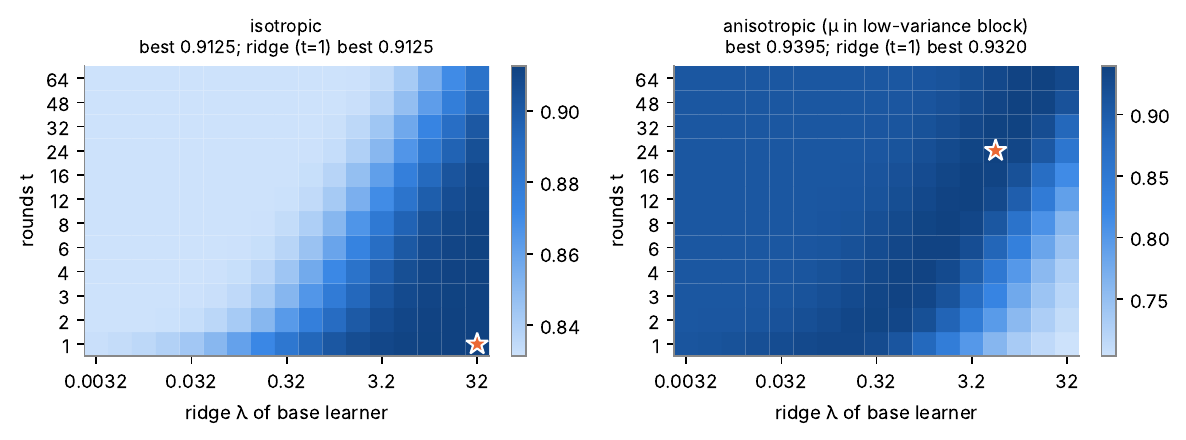}
\caption{Asymptotic accuracy over $(\lambda,t)$ for $d=600$, $n=1200$, $\alpha=1$. The star marks the optimum: one round of the most regularized learner in the isotropic model, many rounds of a strongly regularized learner in the anisotropic one.}
\label{fig:heat}
\end{figure}

When $C\neq I$, the measures in $\bar m$ and $\bar v$ differ, and a filter can act as a data-driven approximation of whitening. Boosting then has something to gain. Figure~\ref{fig:heat} maps the accuracy over $(\lambda,t)$. In the isotropic model the optimum sits at $t=1$ and the largest $\lambda$. In the anisotropic model it moves to an interior point with many rounds of a heavily regularized learner. This is Friedman's ``weak learner, many rounds'' regime, here derived rather than assumed, and it beats the best ridge (Table~\ref{tab:main}).

\begin{figure}[h]\centering
\includegraphics[width=0.95\textwidth]{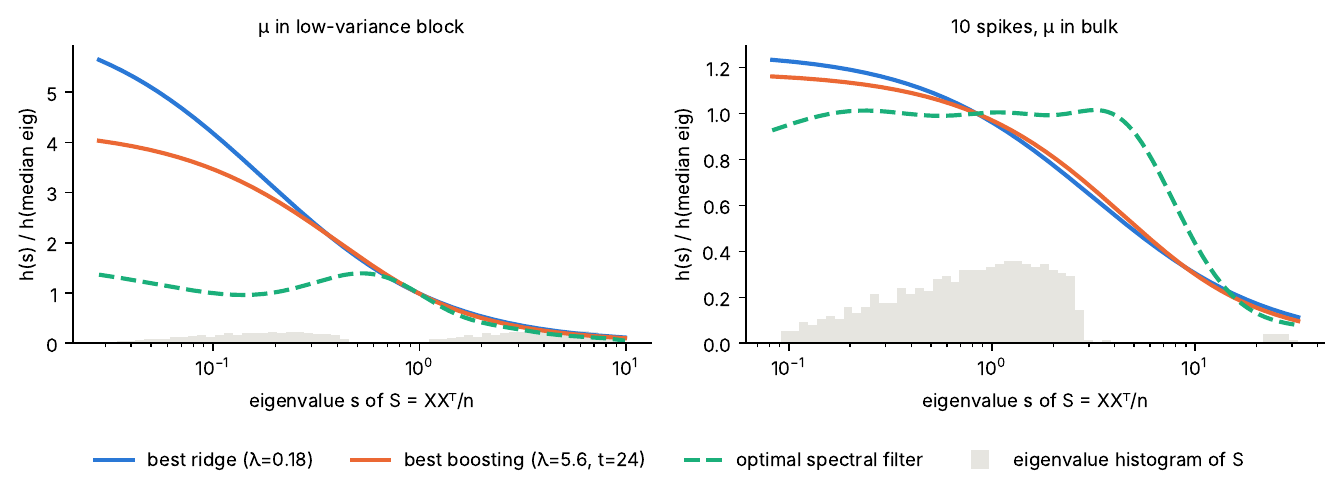}
\caption{Tuned filters, normalized at the median eigenvalue, over the eigenvalue histogram of $\hat S$ ($d=600$, $n=1200$). Ridge and constant-step boosting are monotone (Proposition~\ref{prop:cm}). The optimal filter is not.}
\label{fig:filt}
\end{figure}

How good can a filter be? For a linear family $h=\sum_k\beta_kb_k$, Theorem~\ref{thm:main} makes $\bar m$ linear and $\bar v$ quadratic in $\bm\beta$, so
\begin{equation}\label{eq:oracle}
\sup_h\frac{\bar m}{\sqrt{\bar v}}=\sqrt{\bm m^\top\mathbf V^{-1}\bm m},\qquad \bm\beta^\star\propto\mathbf V^{-1}\bm m,
\end{equation}
with $\bm m$ and $\mathbf V$ computed from \eqref{eq:main}. We call the result for the rich class $b_k(s)=(\lambda_0/(s+\lambda_0))^k$, $k=0,\dots,11$, tuned over $\lambda_0$, the \emph{optimal filter}. Figure~\ref{fig:filt} shows it. It is flat at the bottom of the spectrum and has a bump in the middle, so it is not monotone. By Proposition~\ref{prop:cm}, no standard boosting scheme can produce that shape. Letting the steps leave $(0,1]$ removes the barrier.

\begin{proposition}[Scheduled boosting reaches every rational filter]\label{prop:sched}
For a fixed $\lambda$, the filters of boosting with steps $\alpha_1,\dots,\alpha_t\in\C$, taken in complex-conjugate pairs, are exactly the real elements of $\operatorname{span}\{(s+\lambda)^{-k}\}_{k=1}^t$.
\end{proposition}

The best schedule for a given $t$ is therefore \eqref{eq:oracle} on this span. Its steps include negative and complex values. A conjugate pair can be run in real arithmetic as a two-step recurrence, which is boosting with momentum, in the spirit of Chebyshev semi-iterative methods~\citep{golubvarga1961}. Four scheduled rounds essentially reach the optimal filter (Table~\ref{tab:main}).

\begin{table}[h]\centering\small
\caption{Asymptotic accuracies (Theorem~\ref{thm:main}), each method tuned over its own hyperparameters: $\lambda\in[10^{-3},31.6]$ and $t\le64$ for boosting ($\alpha=1$), and $t\le2048$ steps of size $1/s_{\max}$ for gradient descent. ``Scheduled'' uses four free steps. ``Optimal'' is \eqref{eq:oracle} over a 12-dimensional class.}
\label{tab:main}
\begin{tabular}{@{}lcccccc@{}}
\toprule
scenario ($d=600$) & $n$ & ridge$^\star$ & boosting$^\star$ & GD$^\star$ & scheduled, $t{=}4$ & optimal\\
\midrule
isotropic, $\bmu=1.5e_1$ & 1200 & .9125 & .9125 & .9126 & -- & .9126\\
$\bmu$ in low-variance block & 1200 & .9320 & .9395 & .9390 & .9474 & .9484\\
$\bmu$ in high-variance block & 1200 & .8140 & .8140 & .8144 & -- & .8144\\
power-law $C$, $\bmu\propto C^{-1/2}$ & 1200 & .8833 & .8872 & .8895 & .8900 & .8902\\
10 spikes (variance 25), $\bmu$ in bulk & 1200 & .9044 & .9073 & .9069 & .9117 & .9118\\
\midrule
isotropic & 300 & .8623 & .8623 & .8625 & -- & .8625\\
$\bmu$ in low-variance block & 300 & .6895 & .6901 & .6901 & -- & .6909\\
power-law $C$ & 300 & .7445 & .7488 & .7459 & -- & .7573\\
10 spikes, $\bmu$ in bulk & 300 & .8334 & .8401 & .8396 & -- & .8568\\
\bottomrule
\end{tabular}
\end{table}

\subsection{Full Statement of the Shrinkage Law}\label{app:shrinkres}
Theorem~\ref{thm:shrink} follows from the exact statement below. Let $P_k$ be the covariance of $\bw_k$ over the randomness of the learner, and let $\bar\bg_k=\ba-\hat S\bar\bw_k$.

\begin{theorem}[Shrinkage law, full version]\label{thm:shrinkfull}
For the randomized learner \eqref{eq:sa}:
\begin{enumerate}[label=(\alph*)]
\item $\bar\bw_{k+1}=\bar\bw_k+\alpha\bar G\bar\bg_k$, and exactly
\[
P_{k+1}=A_kP_kA_k^\top+\alpha^2\E\big[(G-\bar G)N_k(G-\bar G)^\top\big],
\]
with $A_k=I-\alpha\bar G\hat S$ and $N_k=\bar\bg_k\bar\bg_k^\top+\hat SP_k\hat S$.
\item As $\alpha\to0$ with $\tau=\alpha k$ fixed, $P_k=\alpha\,\Pi(\tau)+O(\alpha^2)$, where $\Pi(0)=0$ and
\begin{equation}\label{eq:lyap}
\dot\Pi=-\bar G\hat S\Pi-\Pi\hat S\bar G^\top+\operatorname{Cov}\big(G\,\bar\bg(\tau)\big),
\end{equation}
and $\bar\bg(\tau)$ is the limit of $\bar\bg_k$ along the averaged path.
\item If $m$ and $v$ concentrate, the accuracy is $\Phi\big(\bmu^\top\bar\bw_k/\sqrt{\bar\bw_k^\top C\bar\bw_k+\alpha\,\Xi(\tau)}\big)+O(\alpha^2)$, with $\Xi(\tau)=\tr(C\Pi(\tau))$.
\end{enumerate}
\end{theorem}

Equation~\eqref{eq:lyap} is a Lyapunov equation. Its first two terms describe how the averaged training dynamics damps the noise of earlier rounds, and the last term is the noise added per unit of boosting time. Corollary~\ref{cor:shrink} follows from part (c) by comparing two signal-to-noise ratios (Appendix~\ref{app:shrink}).

\subsection{The Crossover in XGBoost}\label{app:crossover}
\begin{figure}[h]\centering
\includegraphics[width=\textwidth]{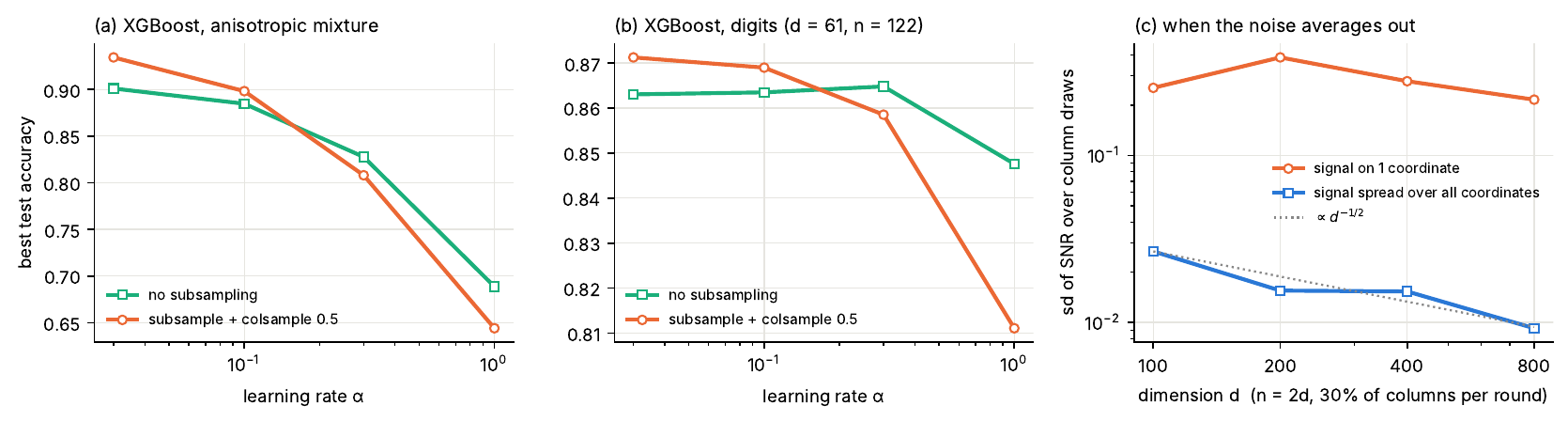}
\caption{(a,\,b)~The crossover predicted by Corollary~\ref{cor:shrink}. XGBoost (depth 3, $\lambda=1$) with subsampling loses at large learning rates and wins at small ones, on the anisotropic mixture and on scikit-learn's digits (digits 0--4 against 5--9, $n=2d$, 20 splits). (c)~When the shrinkage law is exact. Ridge on a random $30\%$ of the columns ($\alpha=0.2$, $\tau=2$, 32 column draws). The standard deviation of the signal-to-noise ratio over column draws falls like $d^{-1/2}$ when the signal is spread over all coordinates, and does not fall when it sits on one coordinate (Appendix~\ref{app:conc}).}
\label{fig:law}
\end{figure}

We test Corollary~\ref{cor:shrink} on XGBoost (Figure~\ref{fig:law}). With \texttt{subsample}$\,=\,$\texttt{colsample\_bytree}$\,=0.5$, XGBoost is less accurate than without subsampling at learning rate $\alpha=1$: $0.644$ against $0.689$ on the anisotropic mixture, and $0.811$ against $0.848$ on digits. At $\alpha=0.03$ it is more accurate: $0.934$ against $0.901$, and $0.871$ against $0.863$. The same crossover appears on rotated digits and on breast cancer (Table~\ref{tab:real}). On the benchmarks of Appendix~\ref{app:bench}, subsampling hurts at $\alpha=1$ in 21 of 24 settings. Without subsampling, lowering $\alpha$ below about $0.3$ changes little on real data, as expected for a learner with little randomness.

\begin{table}[h]\centering\small
\caption{XGBoost on two small real datasets in the proportional regime (digits, $d=61$; breast cancer, $d=30$; standardized; 20 splits; logistic loss, depth 3; best accuracy over rounds). ``Rotated'' applies a random orthogonal matrix to the features. Ridge is rotation-invariant; XGBoost is not.}
\label{tab:real}
\begin{tabular}{@{}lccccccc@{}}
\toprule
& & \multicolumn{3}{c}{no subsampling} & \multicolumn{3}{c}{subsample $+$ colsample $0.5$}\\
\cmidrule(lr){3-5}\cmidrule(lr){6-8}
dataset ($n=2d$) & ridge$^\star$ & $\alpha{=}1$ & $0.1$ & $0.03$ & $\alpha{=}1$ & $0.1$ & $0.03$\\
\midrule
digits & 0.848 & 0.848 & 0.863 & 0.863 & 0.811 & 0.869 & 0.871\\
digits (rotated) & 0.848 & 0.807 & 0.837 & 0.836 & 0.777 & 0.855 & 0.857\\
breast cancer & 0.954 & 0.928 & 0.930 & 0.928 & 0.927 & 0.938 & 0.937\\
breast cancer (rotated) & 0.954 & 0.920 & 0.926 & 0.927 & 0.928 & 0.945 & 0.942\\
\bottomrule
\end{tabular}
\end{table}

\subsection{A Closed Form for Random Projections}\label{app:sketch}
Theorem~\ref{thm:shrink} needs the moments of the random learner. For a rotation-invariant version of column subsampling, both are explicit. Each round fits ridge on $k$ Gaussian projections of the features:
\begin{equation}\label{eq:sketch}
G=P\big(P^\top\hat SP+\lambda I_k\big)^{-1}P^\top,\qquad P\in\R^{d\times k}\ \text{with i.i.d.\ }\mathcal N(0,1/k)\ \text{entries},\qquad k/d\to\kappa\in(0,\infty).
\end{equation}

\begin{proposition}[Moments of a sketched learner]\label{prop:sketch}
Let $\mu>\lambda$ solve $\mu\big(1-\frac1k\tr[\hat S(\hat S+\mu)^{-1}]\big)=\lambda$ and let $T_\mu=\frac1k\tr[\hat S^2(\hat S+\mu)^{-2}]<1$. In the sense of deterministic equivalents, for every bounded vector $\bg$,
\[
\E[G]\leftrightarrow(\hat S+\mu)^{-1},\qquad
\operatorname{Cov}(G\bg)\leftrightarrow\frac{\mu^2\,\bg^\top(\hat S+\mu)^{-2}\bg}{k\,(1-T_\mu)}\,(\hat S+\mu)^{-2}.
\]
\end{proposition}

Two facts stand out. On average, sketching is ridge with a larger penalty $\mu$. And the noise always points along $(\hat S+\mu)^{-2}$, whatever the residual: only its size depends on $\bg$. This structure makes the Lyapunov equation solvable.

\begin{theorem}[Closed-form shrinkage law for sketched boosting]\label{thm:closed}
With the learner \eqref{eq:sketch}, the mean path is ridge boosting with penalty $\mu$, $\bar\bw_t=h^{(\mu)}_t(\hat S)\ba$, and the covariance is a spectral function $P_t=p_t(\hat S)$ with $p_0=0$ and
\begin{gather*}
p_{t+1}(s)=\Big(1-\frac{\alpha s}{s+\mu}\Big)^2p_t(s)+\frac{\alpha^2\mu^2\beta_t}{k(1-T_\mu)}\cdot\frac{1}{(s+\mu)^2},\\
\beta_t=\bar\bg_t^\top(\hat S+\mu)^{-2}\bar\bg_t+\tr\big[\hat S^2p_t(\hat S)(\hat S+\mu)^{-2}\big].
\end{gather*}
Every term is a functional of the form $\ba^\top f(\hat S)\ba$, $\bmu^\top f(\hat S)\ba$ or $\tr(Cf(\hat S))$, so Theorem~\ref{thm:main} gives its limit. In particular, the threshold $\alpha_c$ of Corollary~\ref{cor:shrink} is explicit (Appendix~\ref{app:closed}).
\end{theorem}

The formula has a blunt reading. In a rotation-invariant model, all the benefit of sketching is an implicit ridge, which one could have had deterministically by using the penalty $\mu$, and all its cost is noise. If $\lambda$ is already tuned, $\alpha_c=0$ and subsampling never pays. Table~\ref{tab:sketch} checks the recursion against simulations on the same data draws. They agree within $0.001$ at every learning rate, including $\alpha=1$. The implicit penalty is large: $\mu=3.08$ for a nominal $\lambda=0.05$.

\begin{table}[h]\centering\small
\caption{Closed-form shrinkage law for Gaussian-sketch boosting (anisotropic model, $d=300$, $n=600$; best accuracy over rounds; mean of 5 data draws). Sketching loses to the deterministic learner at $\alpha=1$ and wins below $\alpha\approx0.5$--$1$.}
\label{tab:sketch}
\begin{tabular}{@{}lccccc@{}}
\toprule
learning rate $\alpha$ & 1 & 0.5 & 0.2 & 0.1 & 0.05\\
\midrule
$k=90$, $\lambda=0.05$ ($\mu=3.08$): Theorem~\ref{thm:closed} & .9372 & .9513 & .9561 & .9574 & .9581\\
\hphantom{$k=90$, $\lambda=0.05$ ($\mu=3.08$):} simulation & .9377 & .9517 & .9563 & .9577 & .9585\\
\hphantom{$k=90$, $\lambda=0.05$ ($\mu=3.08$):} deterministic learner & \multicolumn{5}{c}{.9488 (every $\alpha$)}\\
\midrule
$k=150$, $\lambda=0.01$ ($\mu=0.78$): Theorem~\ref{thm:closed} & .9374 & .9465 & .9523 & .9543 & .9553\\
\hphantom{$k=150$, $\lambda=0.01$ ($\mu=0.78$):} simulation & .9369 & .9464 & .9519 & .9541 & .9554\\
\hphantom{$k=150$, $\lambda=0.01$ ($\mu=0.78$):} deterministic learner & \multicolumn{5}{c}{.9379 (every $\alpha$)}\\
\bottomrule
\end{tabular}
\end{table}

\subsection{When Is the Shrinkage Law Exact?}\label{app:conc}
Part (c) of Theorem~\ref{thm:shrink} assumes that $m$ and $v$ concentrate over the learner's randomness. This is a real condition, and it can fail. Since $P_t$ is the covariance of $\bw_t$, the fluctuation of the signal term is exactly
\[
\operatorname{Var}(\bmu^\top\bw_t)=\bmu^\top P_t\bmu=\alpha\,\bmu^\top\Pi(\tau)\bmu+O(\alpha^2).
\]
The law is therefore exact when the learner's noise is small \emph{in the direction of the signal}. For Gaussian sketches this always holds.

\begin{theorem}[Concentration for sketched boosting]\label{thm:conc}
Assume $\|\hat S\|\le K$, $\lambda>0$, $\alpha\le1$, $\alpha t\le\tau_0$ and $d/k$ bounded. For the learner \eqref{eq:sketch} and $f\in\{\bmu^\top\bw_t,\ \bw_t^\top C\bw_t\}$, $\operatorname{Var}(f)\le C_0\,\alpha\tau/k$, where $C_0$ depends only on $K$, $\lambda$, $\tau_0$, $\|\bmu\|$, $\|C\|$ and $\sup d/k$.
\end{theorem}

For coordinate subsampling, the answer depends on where the signal sits. Figure~\ref{fig:law}c shows ridge on a random $30\%$ of the columns. When the signal is spread over all coordinates, the standard deviation of the signal-to-noise ratio over column draws falls like $d^{-1/2}$, from $0.027$ at $d=100$ to $0.009$ at $d=800$, and the law is exact. When the signal sits on one coordinate, it stays between $0.22$ and $0.39$: whether that coordinate is drawn in a given round is a coin flip that no dimension averages away. Then $m$ itself fluctuates at order $\sqrt\alpha$, and the first-order law gains a term. That term is still linear in $\alpha$, and averaging learners still divides it by their number (Corollary~\ref{cor:width}).

\subsection{Smooth Losses}\label{app:smoothres}
The shrinkage law extends to every smooth loss.

\begin{theorem}[Shrinkage law for smooth losses]\label{thm:smooth}
Let $L(\bw)=\frac1n\sum_i\ell(y_i\bx_i^\top\bw)$ with $\ell$ three times differentiable, and run $\bw_{k+1}=\bw_k-\alpha G_k\nabla L(\bw_k)$, where $G_k$ is the average of $M$ i.i.d.\ randomized linear learners with mean $\bar G$. Let $\bar\bw_k$ be the path of the deterministic learner $\bar G$ with step $\alpha$. At boosting time $\tau=\alpha k$,
\[
\E\bw_k=\bar\bw_k+\tfrac{\alpha}{M}\bm\beta(\tau)+O(\alpha^{3/2}),\qquad \operatorname{Cov}(\bw_k)=\tfrac{\alpha}{M}\Pi(\tau)+O(\alpha^2),
\]
where $\Pi$ solves \eqref{eq:lyap} with $\hat S$ replaced by the Hessian $H(\tau)=\nabla^2L(\bar\bw(\tau))$, and $\dot{\bm\beta}=-\bar GH\bm\beta-\frac12\bar G\,\nabla^3L(\bar\bw)[\Pi]$ with $\bm\beta(0)=0$. Hence the expected accuracy is $A_\alpha(\tau)+\frac{\alpha}{M}B(\tau)+O(\alpha^{3/2})$: the learning rate and the width enter only through $\alpha/M$.
\end{theorem}

For the squared loss, $\nabla^3L=0$ and $\bm\beta=0$, which is Theorem~\ref{thm:shrink}. For other losses, the learner's noise also shifts the mean, through the curvature of the gradient, by an amount proportional to the same $\alpha/M$. The width--rate equivalence therefore holds for every smooth loss. We checked it with a gradient learner restricted to a random $30\%$ of the columns ($d=300$, $n=600$, anisotropic model, 6 draws). With the logistic loss, ten averaged learners at a large step reach $0.841$, one learner at a ten times smaller step $0.844$, and one learner at the large step only $0.799$. With the exponential loss the numbers are $0.842$, $0.843$ and $0.670$.

\subsection{More on Theorem~\ref{thm:dmft}}\label{app:dmftres}
The recursion of Theorem~\ref{thm:dmft} consists of the discrete-time dynamical mean-field equations of \citet{mignacco2020} and \citet{gerbelot2024}, written for the label-flipped mixture. Two kernels, a covariance and a response, are fixed by self-consistency, and one scalar, the weight along $\bmu$, carries the signal. Appendix~\ref{app:dmft} states the recursion and proves the theorem. For the squared loss the recursion is linear and reproduces Theorem~\ref{thm:main} to $10^{-3}$. For the logistic and exponential losses it matches simulations to $0.003$ (Figure~\ref{fig:losses}).

Three further observations. Halving the logistic step moves its peak by $0.002$, so for this deterministic learner the learning rate mainly sets the number of rounds. The logistic and exponential paths are slower than the squared path, because their curvature decreases as the margins grow. And under isotropic noise, the exponential loss loses accuracy most slowly.

\subsection{Greedy Selection at Learning Rate 1}\label{app:greedyres}
The simplest greedy learner is componentwise $L_2$-boosting~\citep{buhlmannyu2003}. With $\alpha=1$ it is matching pursuit. As $\alpha\to0$ its path becomes forward stagewise regression, which is the lasso path under a monotonicity condition and the monotone lasso in general~\citep{efron2004,hastie2007}, and lasso asymptotics describe it~\citep{bayati2012,thrampoulidis2018,miolane2021}. Section~\ref{sec:greedymain} describes what happens at $\alpha=1$. Here we state the exact limit, discuss it, and give a finite-size version of it.

\begin{theorem}[Greedy selection at learning rate 1, full version]\label{thm:greedyfull}
Let $C=I$, let $\bmu$ be supported on $k$ coordinates with $k$ and $\bmu_S$ fixed, and let $n,d\to\infty$ with $(2\log d)/n\to\vartheta^2$. Run componentwise boosting with $\alpha=1$. For every fixed number of rounds, its signal weights $\bw$ and the squared norm $N$ of its noise weights converge in probability to those of the following recursion, started from $\bw=0$, $\bm c=\bmu_S$, $R=1$, $N=0$. Let $s=\arg\max_jc_j^2/(1+\mu_j^2)$.
\begin{itemize}
\item If $c_s^2/(1+\mu_s^2)\ge\vartheta^2R$, signal $s$ is fitted: with $\delta=c_s/(1+\mu_s^2)$, set $w_s\leftarrow w_s+\delta$, $\bm c\leftarrow\bm c-\delta(\mu_s\bmu_S+\bm e_s)$ and $R\leftarrow R-\delta c_s$.
\item Otherwise a noise feature enters: $N\leftarrow N+\vartheta^2R$, $\bm c\leftarrow(1-\vartheta^2)\bm c$ and $R\leftarrow(1-\vartheta^2)R$.
\end{itemize}
The accuracy after each round is $\Phi\big(\bmu_S^\top\bw/\sqrt{\|\bw\|^2+N}\big)$. After the first noise round, no signal is fitted again.
\end{theorem}

Here $\bm c$ holds the correlations of the signal features with the residual, and $R$ is the mean square of the residual. A signal round is the least-squares fit of one signal feature. A noise round is the fit of the noise feature with the largest correlation, whose squared normalized correlation is $\vartheta^2$ in the limit.

After the first noise round, no signal is fitted again, so the best accuracy $A_1(\bmu_S,\vartheta)$ is that of plain matching pursuit on the $k$ signal features, stopped at the first round at which all of them fall below the noise threshold. For signals of equal strength, small steps keep all signal correlations equal and reach the oracle accuracy $\Phi(\|\bmu\|)$ as long as the signals initially clear the noise threshold. The selection noise is therefore $\Phi(\|\bmu\|)-A_1(\bmu_S,\vartheta)$, an explicit, non-decreasing step function of $\vartheta$. Its scale is $(2\log d)/n$, the squared level of the largest spurious correlation, and not $d/n$. In the experiments of this section $d$ is fixed, so $\vartheta^2$ is proportional to $d/n$ and the two orders coincide.

The limit is approached slowly, at the rate $1/\sqrt{2\log d}$ of Gaussian extremes. At practical sizes the sampling fluctuations of the signal correlations, of order $n^{-1/2}$, blur the noise threshold. A finite-size version of the same model captures them (Appendix~\ref{app:greedy}). It keeps the $k\times k$ sample statistics of the signal features and lets the normalized correlations of the $d-k$ noise features evolve as Gaussian autoregressive processes, refreshed at each round by the exact factor $\sqrt{R_{t+1}/R_t}$. This model never forms the $n\times d$ design. Table~\ref{tab:greedy} compares both with simulations ($k=10$ and $\mu_j=0.55$, so that $\|\bmu\|^2=3$). The finite-size model is within Monte-Carlo error everywhere, including at $d=3000$.

\begin{table}[h]\centering\small
\caption{Greedy componentwise boosting on a sparse isotropic mixture: best test accuracy over rounds. Here $\vartheta^2=q^2/n$, where $q$ is the expected largest of $d-k$ absolute standard Gaussians. ``Small steps'' is $\alpha=0.03$ (5 draws). Simulations at $\alpha=1$: mean $\pm$ standard error over 12 to 40 draws. The limit is a step function of $\vartheta$.}
\label{tab:greedy}
\begin{tabular}{@{}rrcccccc@{}}
\toprule
$d$ & $n$ & $\vartheta^2$ & small steps & simulation, $\alpha=1$ & finite-size model & limit (Thm.~\ref{thm:greedyfull})\\
\midrule
300 & 3000 & .003 & .9587 & .9576 $\pm$ .0001 & .9577 & .9585\\
300 & 1500 & .006 & .9584 & .9558 $\pm$ .0001 & .9557 & .9569\\
300 & 600 & .016 & .9569 & .9526 $\pm$ .0002 & .9526 & .9561\\
300 & 300 & .032 & .9549 & .9413 $\pm$ .0011 & .9400 & .9556\\
300 & 150 & .065 & .9462 & .8862 $\pm$ .0035 & .8918 & .9040\\
3000 & 434 & .032 & -- & .9439 $\pm$ .0026 & .9424 & .9556\\
3000 & 217 & .064 & -- & .8972 $\pm$ .0049 & .8895 & .9230\\
\bottomrule
\end{tabular}
\end{table}

An exact identity shows where the accuracy goes. For a sparse mean with equal-magnitude support $\mathcal S$ and isotropic noise,
\begin{equation}\label{eq:decomp}
\frac{\bmu^\top\bw}{\|\bw\|}=\|\bmu\|\cdot\frac{1}{\sqrt{1+\mathrm{CV}^2}}\cdot\sqrt{1-\frac{\|\bw_{\mathcal S^c}\|^2}{\|\bw\|^2}},
\end{equation}
where CV is the coefficient of variation of the signed signal weights (missed signals count as zero). At $d/n=2$ and $\alpha=1$, the best stopping time has 6.7 of the 10 signals in the model, $18\%$ of $\|\bw\|^2$ on noise features and $\mathrm{CV}=0.84$. The identity gives $\Phi(1.198)=0.885$, against $0.884$ measured. As the noise threshold predicts, the missed signals (imbalance factor $0.77$) cost more than the noise (factor $0.90$).

So shrinkage works for two reasons. It averages the learner's randomness, which is the only mechanism for linear learners. And it lets all signals clear the noise threshold together, which matters for greedy learners such as trees. Both effects vanish in the classical limit.

\subsection{Trees, Random Features and Fresh Features}\label{app:rf}
Practical boosting differs from the linear setting in three ways. Its learners are nonlinear, every round draws fresh randomness, and trees work in a fixed coordinate system. We take these in turn.

\paragraph{Trees are ridge learners on leaf indicators.}
\begin{proposition}\label{prop:xgb}
For squared loss and penalty $\lambda$, the XGBoost value of leaf $\ell_j$ is $\sum_{i\in\ell_j}r_i/(|\ell_j|+\lambda)$. This is the ridge solution on the one-hot features $\mathbb 1\{\bx\in\ell_j\}$. Given its tree structures, XGBoost is therefore $L_2$-boosting with a ridge learner on a sequence of data-dependent binary feature maps.
\end{proposition}
The proof is one line. The one-hot design is orthogonal, so its ridge solution decouples leaf by leaf into XGBoost's formula $-G_j/(H_j+\lambda)$ with $g_i=-r_i$ and $h_i=1$~\citep{chen2016}. The only part of a gradient-boosted tree that is not a ridge learner on random features is thus the greedy choice of splits. Random or oblivious trees, as in CatBoost or extremely randomized trees, are random-feature learners with step activations, drawn afresh each round. This motivates the two random-feature settings below.

\paragraph{Random-feature learners: Gaussian equivalence.}
Let $\phi(\bx)=\sigma(W\bx/\sqrt d)\in\R^p$, where $W\in\R^{p\times d}$ has i.i.d.\ standard Gaussian entries and is frozen across rounds: a two-layer network with a fixed first layer. Boosting on these features is again a spectral filter, now of $\hat S_\phi=\Phi\Phi^\top/n$, applied to $\ba_\phi=\Phi\by/n$. The features are not Gaussian, but they behave as if they were. Let $\tau^2=\tr C/d$, let $\xi\sim\mathcal N(0,1)$, and let $\mu_1=\E\,\sigma'(\tau\xi)$ and $\mu_\star^2=\operatorname{Var}\sigma(\tau\xi)-\mu_1^2\tau^2$. Define the linearized moments
\begin{equation}\label{eq:ge}
\bmu_\phi=\mu_1W\bmu/\sqrt d,\qquad C_\phi=\mu_1^2\,WCW^\top/d+\mu_\star^2I_p .
\end{equation}

\begin{theorem}[Gaussian equivalence for random-feature boosting]\label{thm:ge}
Let $\sigma$ be odd and twice differentiable, with $\sigma'$ and $\sigma''$ bounded, and not linear. Let Assumption~\ref{ass:gmm} hold and $p/d\to\gamma\in(0,\infty)$. Let $h$ be analytic on a neighbourhood of $[0,K]$, where $K$ bounds $\|\hat S_\phi\|$ with probability tending to one. Let $\bar m_\phi$ and $\bar v_\phi$ be the quantities \eqref{eq:main} for the Gaussian mixture with mean $\pm\bmu_\phi$ and covariance $C_\phi$ in $\R^p$. If $\bar v_\phi$ stays bounded away from $0$, the test accuracy of $\bw=h(\hat S_\phi)\ba_\phi$ satisfies $\text{accuracy}-\Phi(\bar m_\phi/\sqrt{\bar v_\phi})\to0$ in probability.
\end{theorem}

The proof (Appendix~\ref{app:ge}) uses four ideas. Because $\sigma$ is odd, the label-flipped features $y_i\phi(\bx_i)$ are i.i.d., so the two-class problem becomes a one-sample problem. A Lindeberg swap then replaces the samples by Gaussian ones, one at a time~\citep{chatterjee2006}. By Sherman--Morrison, each sample enters the relevant statistics only through concentrated quadratic forms and through polynomials of degree at most two in its linear forms, so only its mean and covariance matter, and the total error is $O(n^{-1/2})$. Next, the exact feature moments are linearized into \eqref{eq:ge}. Finally, the boosted weights are delocalized, $\|\bw\|_\infty\to0$, which makes the test score Gaussian by a second-order Poincar\'e inequality~\citep{chatterjee2009}. Everything is first proved at positive ridge penalties, where all quantities are real and well conditioned, and analytic continuation then carries it to every filter. This route is direct and avoids the general universality theorems for empirical risk minimization~\citep{montanarisaeed2022,dandi2023}.

The prediction is accurate in practice. Averaged over 5 draws ($d=300$, $n=600$, $p=900$; ReLU and tanh; isotropic and anisotropic inputs; $\lambda\in\{0.1,1\}$; $t\in\{1,5,30\}$), it matches simulations within $0.010$ in all 24 settings and within $0.005$ in 19 of them. For tanh features ($p=3d$, $n=2d$), the relative errors of the two functionals that fix the accuracy fall from $0.018$ to $0.005$ (mean) and from $0.074$ to $0.010$ (two-point) as $d$ grows from $150$ to $600$, and $\|\bw\|_\infty/\|\bw\|$ falls like $\sqrt{\log p/d}$. The theorem does not cover ReLU, which is neither odd nor smooth. For an activation that is not odd, the same proof applies class by class, but the surrogate acquires a common mean and a rank-one covariance term. In our settings these change the predictions by less than $0.002$.

Formula \eqref{eq:ge} has a visible consequence. The nonlinearity adds the isotropic term $\mu_\star^2I_p$, which flattens the anisotropy that boosting exploits. Frozen ReLU features lose most of the gain of linear boosting in the anisotropic model (Table~\ref{tab:modern}).

\paragraph{Fresh features every round.}
Now draw a fresh $W_k$ at every round, as random trees do. Given the data, the rounds are independent. On the training points the update is $\bm f_{k+1}=\bm f_k+\alpha H_k\bm r_k$, with $\bm r_k=\by-\bm f_k$, $H_k=K_k(K_k+\lambda)^{-1}$ and $K_k=\Phi_k^\top\Phi_k/n$. A test point receives the score $s_t(\bx)=\alpha\sum_{k<t}\bg_k(\bx)^\top\bm r_k$, where $\bg_k(\bx)=(K_k+\lambda)^{-1}\Phi_k^\top\phi_k(\bx)/n$.

\begin{theorem}[Small steps turn fresh randomness into averaging]\label{thm:fresh}
Let $\sigma$ be Lipschitz. Let $\bar H=\E[H_k]$ and $\bar\bg(\bx)=\E[\bg_k(\bx)]$, given the data and $\bx$, and let $\tau=\alpha t$.
\begin{enumerate}[label=(\alph*)]
\item Exactly, $\E[s_t(\bx)]=\alpha\sum_{k<t}\bar\bg(\bx)^\top(I-\alpha\bar H)^k\by$.
\item The variance over the feature draws satisfies $\operatorname{Var}\big(s_t(\bx)\big)\le C_0\,\alpha\,\tau(1+\tau^2)$, where $C_0$ depends only on $\lambda$, $p/n$, $d/n$, $\sigma$ and bounds on $\|X\|/\sqrt n$ and $\|\bx\|/\sqrt d$. In particular, $C_0$ does not depend on $n$.
\item Hence, for each $n$, as $\alpha\to0$ with $\alpha t=\tau$, the test accuracy converges to that of the mean-field predictor $\bar s_\tau(\bx)=\int_0^\tau\bar\bg(\bx)^\top e^{-u\bar H}\by\,du$, provided $\bar s_\tau(\bx)$ has no atom at $0$.
\end{enumerate}
\end{theorem}

The one-round averages $\bar H$ and $\bar\bg$ have deterministic equivalents from random-feature theory~\citep{louart2018,jacot2020,bach2024}. Averaging over $W_k$ turns the learner into kernel ridge regression with kernel $\bar K=B\,X^\top X/n+G_0I_n$, where $B=p\mu_1^2/d$ and $G_0=p\mu_\star^2/n$, and with an implicit penalty $\tilde\lambda$. At a fresh test point only the linear part of the kernel survives. Inserting these equivalents turns $\bar s_\tau$ into a spectral filter.

\begin{proposition}[Mean-field filter]\label{prop:fresh}
With these deterministic equivalents, $\bar s_\tau(\bx)=\bx^\top h^{\rm mf}_\tau(\hat S)\ba$, where
\[
h^{\rm mf}_\tau(s)=\frac{B\,\big[1-e^{-\tau(Bs+G_0)/(Bs+G_0+\tilde\lambda)}\big]}{Bs+G_0},\qquad
h^{\rm mf}_\infty(s)=\frac{1}{s+\lambda_\infty},\qquad \lambda_\infty=\frac{\mu_\star^2}{\mu_1^2}\cdot\frac dn .
\]
\end{proposition}

\begin{figure}[h]\centering
\includegraphics[width=\textwidth]{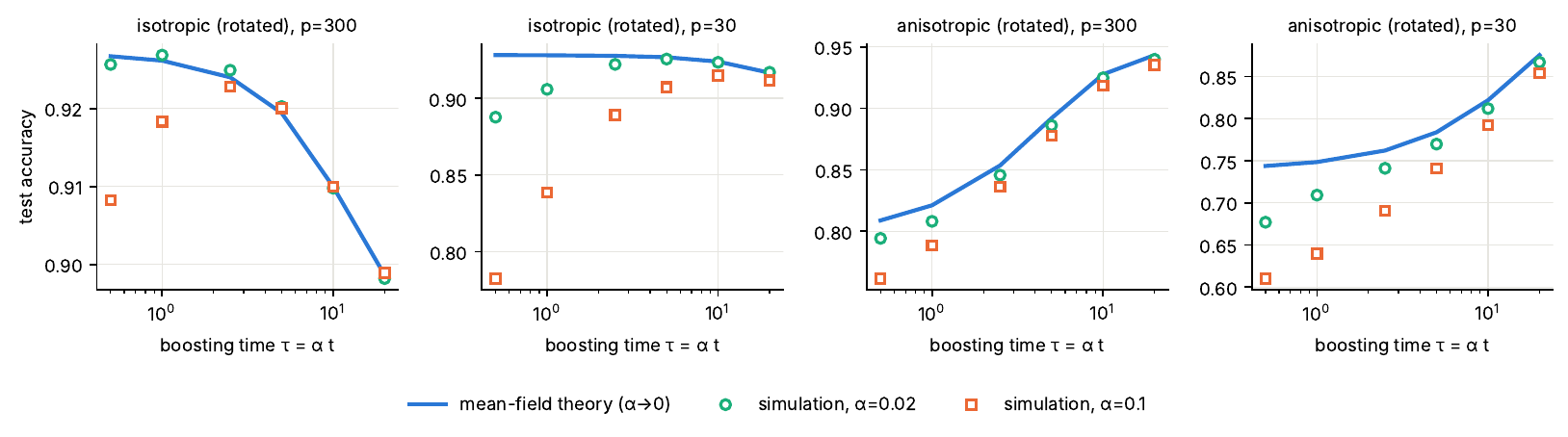}
\caption{Boosting with fresh ReLU random features at every round ($d=300$, $n=600$, rotated anisotropic covariance; $\lambda=1$ for $p=300$, $\lambda=0.1$ for $p=30$). Lines: the mean-field flow filter (Proposition~\ref{prop:fresh}) inserted into Theorem~\ref{thm:main}. Markers: simulations at the same boosting time $\tau=\alpha t$. Theory and simulations are averaged over 5 data draws.}
\label{fig:fresh}
\end{figure}

Boosting with fresh nonlinear learners thus does not drift to the ridgeless interpolator. Its endpoint is ridge regression with a penalty set entirely by the nonlinearity, through $\mu_\star^2/\mu_1^2$, and independent of $p$, $\lambda$ and $\alpha$. This is a mean-field version of the old observation that boosting is slow to overfit. Figure~\ref{fig:fresh} shows simulations approaching the mean-field curve as $\alpha$ decreases from $0.1$ to $0.02$, most visibly for weak learners ($p=30$) and at early times, as Theorem~\ref{thm:fresh}(b) predicts.

\subsection{Trees Are Coordinate Detectors}\label{app:coord}
Table~\ref{tab:modern} compares boosting variants on four Gaussian mixtures ($d=300$, $n=600$; best accuracy over at most 200 rounds and a small grid of $\lambda$; 5 seeds). The axis-aligned scenarios put the signal on coordinates: a 1-sparse mean, or a diagonal covariance. Their rotated twins apply a fixed random rotation, which leaves every rotation-equivariant method unchanged.

\begin{table}[h]\centering\small
\caption{Boosting variants on Gaussian mixtures, raw and rotated (learning rate $0.1$; XGBoost with depth 3 and $\lambda=1$). Bayes accuracy: $0.945$ (isotropic) and $0.986$ (anisotropic).}
\label{tab:modern}
\begin{tabular}{@{}lcccc@{}}
\toprule
& \multicolumn{2}{c}{isotropic $C$} & \multicolumn{2}{c}{anisotropic $C$}\\
\cmidrule(lr){2-3}\cmidrule(lr){4-5}
method & 1-sparse $\bmu$ & rotated & axis-aligned & rotated\\
\midrule
mean-difference classifier & 0.928 & 0.928 & 0.720 & 0.720\\
\midrule
linear ridge learner & 0.928 & 0.928 & 0.951 & 0.951\\
\quad $+$ column subsampling 0.3 & 0.898 & 0.918 & 0.969 & 0.952\\
\quad $+$ row subsampling 0.5 & 0.915 & 0.915 & 0.952 & 0.952\\
\midrule
random features, ReLU, frozen ($p=600$) & 0.872 & 0.879 & 0.778 & 0.778\\
random features, ReLU, fresh each round ($p=300$) & 0.923 & 0.922 & 0.932 & 0.931\\
random features, ReLU, fresh each round ($p=30$) & 0.912 & 0.913 & 0.864 & 0.863\\
\midrule
random oblique oblivious trees & 0.834 & 0.834 & 0.629 & 0.642\\
random axis-aligned oblivious trees & 0.794 & 0.806 & 0.901 & 0.615\\
\midrule
XGBoost, squared loss & 0.940 & 0.814 & 0.883 & 0.659\\
XGBoost, column subsampling 0.3 & 0.942 & 0.822 & 0.895 & 0.665\\
XGBoost, logistic loss & 0.940 & 0.819 & 0.884 & 0.660\\
\bottomrule
\end{tabular}
\end{table}

Four conclusions follow.
\begin{enumerate}
\item \emph{Subsampling is an implicit ridge, unless it can exploit coordinates.} In the rotated anisotropic case, column subsampling ($0.952$) and row subsampling ($0.952$) match plain linear boosting ($0.951$), as Proposition~\ref{prop:sketch} predicts. In the axis-aligned case, column subsampling reaches $0.969$, above the best spectral filter at this $(d,n)$, which is $0.964$. The gain comes entirely from the basis.
\item \emph{Trees are coordinate detectors.} XGBoost is the best method when the signal sits on one coordinate ($0.940$ to $0.942$, close to the Bayes accuracy $0.945$). It loses $0.13$ to $0.22$ once the same problem is rotated, and ends below the mean-difference classifier in the anisotropic case. This makes one explanation of why trees beat neural networks on tabular data precise~\citep{grinsztajn2022}: tabular features are meaningful coordinates, and trees exploit them.
\item \emph{Fresh randomness beats frozen randomness.} Fresh random features each round ($0.93$) beat a frozen map of comparable total size ($0.78$) in the anisotropic case. Proposition~\ref{prop:fresh} explains why: averaging over rounds removes the $\mu_\star^2$ noise and leaves only an implicit ridge.
\item \emph{The loss matters less than the learner.} For XGBoost, squared and logistic losses agree within $0.005$ in every scenario.
\end{enumerate}

\subsection{Real Benchmarks}\label{app:bench}
We tested the predictions on eight standard datasets, all from public Hugging Face mirrors: the NIPS~2003 feature-selection dataset \textsc{madelon} ($d=500$)~\citep{guyon2004}; UCI \textsc{isolet} ($d=617$, vowels against consonants); and the six numerical classification datasets with $d\ge20$ in the tabular benchmark of \citet{grinsztajn2022}. For each dataset we subsample $n=d/r$ training points for $r\in\{0.05,0.2,0.5,1,2\}$ whenever enough data remain for testing, and repeat over 5 splits. XGBoost uses logistic loss, depth 3, $\lambda=1$ and the best test accuracy over rounds, at learning rates $\alpha\in\{1,0.1\}$, with and without \texttt{subsample}$\,=\,$\texttt{colsample\_bytree}$\,=0.5$, and on randomly rotated features.

\begin{table}[h]\centering\small
\caption{XGBoost on standard benchmarks (accuracy averaged over the listed ratios $d/n$ and 5 splits). Ridge$^\star$ is a tuned, rotation-invariant baseline.}
\label{tab:bench}
\begin{tabular}{@{}lrlcccccc@{}}
\toprule
& & & & \multicolumn{2}{c}{no subsampling} & \multicolumn{2}{c}{subsampling 0.5} & rotated\\
\cmidrule(lr){5-6}\cmidrule(lr){7-8}
dataset & $d$ & $d/n$ & ridge$^\star$ & $\alpha{=}1$ & $\alpha{=}0.1$ & $\alpha{=}1$ & $\alpha{=}0.1$ & $\alpha{=}0.1$\\
\midrule
madelon & 500 & 0.5, 1, 2 & 0.575 & 0.628 & 0.645 & 0.581 & 0.615 & 0.536\\
isolet & 617 & 0.5, 1, 2 & 0.932 & 0.904 & 0.935 & 0.865 & 0.935 & 0.928\\
Bioresponse & 419 & 0.2, 0.5, 1, 2 & 0.712 & 0.702 & 0.728 & 0.674 & 0.728 & 0.711\\
jannis & 54 & 0.05, 0.2, 0.5, 1 & 0.690 & 0.669 & 0.686 & 0.645 & 0.689 & 0.653\\
MiniBooNE & 50 & 0.05, 0.2, 0.5, 1 & 0.830 & 0.860 & 0.870 & 0.845 & 0.874 & 0.830\\
pol & 26 & 0.05, 0.2, 0.5 & 0.800 & 0.905 & 0.909 & 0.859 & 0.881 & 0.845\\
heloc & 22 & 0.05, 0.2, 0.5 & 0.687 & 0.662 & 0.681 & 0.663 & 0.689 & 0.658\\
eye\_movements & 20 & 0.05, 0.2, 0.5 & 0.521 & 0.528 & 0.526 & 0.524 & 0.528 & 0.519\\
\bottomrule
\end{tabular}
\end{table}

Over the 24 (dataset, ratio) cells, leaving out \textsc{eye\_movements}, which is at chance:
\begin{enumerate}
\item Subsampling hurts at a large learning rate in 21 of 24 cells (mean $-0.027$), as the shrinkage law predicts.
\item Lowering the learning rate helps more with subsampling than without, in 22 of 24 cells, with mean gains of $0.040$ against $0.018$. This is the signature of the noise mechanism.
\item At $\alpha=0.1$, subsampling has caught up with or overtaken no subsampling in 14 of 24 cells. In the others, notably \textsc{madelon} and \textsc{pol}, the signal sits on few features that column subsampling often drops. There $\alpha_c$ lies below $0.1$, as Appendix~\ref{app:conc} leads one to expect.
\item Rotation hurts XGBoost in 23 of 24 cells (mean $-0.041$; up to $-0.167$ on \textsc{madelon}). It hurts least on \textsc{isolet} and \textsc{Bioresponse}, whose features are dense, correlated measurements.
\end{enumerate}
For linear learners, every effect grows with $d/n$ (Section~\ref{sec:classical}). For XGBoost on real data it does not. The shrinkage gain grows from the smallest to the largest $d/n$ in only 3 of 7 datasets without subsampling, and in 2 of 7 with it. Section~\ref{sec:effdim} explains what replaces $d/n$. The same noise ratio $\nu$ also ranks the shrinkage gain without subsampling, which is the greedy channel of Appendix~\ref{app:greedyres} (rank correlation $0.85$ on the benchmark cells, with gains in $1/\mathrm{SNR}^2$ as in Section~\ref{sec:effdim}).

\subsection{Width in Practice}\label{app:widthpractice}
The comparison behind Table~\ref{tab:libs} uses nine configurations, all with depth-3 trees and the logistic loss.
\begin{center}\small
\begin{tabular}{@{}lccccccccc@{}}
\toprule
& A & B & C & D & E & F & G & H & I\\
\midrule
learning rate $\alpha$ & 1 & 0.3 & 0.03 & 1 & 0.3 & 0.3 & 0.03 & 0.3 & 1\\
rounds & 30 & 100 & 1000 & 30 & 100 & 100 & 1000 & 100 & 30\\
trees per round & 1 & 1 & 1 & 10 & 10 & 1 & 1 & 10 & 1\\
row and column subsampling & 0.5 & 0.5 & 0.5 & 0.5 & 0.5 & -- & -- & -- & --\\
\bottomrule
\end{tabular}
\end{center}
The rows of Table~\ref{tab:libs} are E$-$C, E$-$B, C$-$B, A$-$I and H$-$F. Every library is run in the same 24 settings with the same 5 splits. Tables~\ref{tab:xgbfull}--\ref{tab:catfull} give the mean test accuracy of every configuration in every setting.

Three further comparisons, in percentage points with 95\% intervals:
\begin{itemize}
\item \emph{A smaller learning rate without subsampling} (G$-$F) gains $0.24\pm0.14$, $0.23\pm0.17$ and $0.62\pm0.27$ for XGBoost, LightGBM and CatBoost. For the first two, this is about 20\% of the gain with subsampling (C$-$B): it is the greedy channel of Appendix~\ref{app:greedyres}. CatBoost gains more, because its trees are randomized early in training (Appendix~\ref{app:exp}).
\item \emph{Thirty wide rounds at $\alpha=1$} (D) lose $0.26$, $0.29$ and $0.29$ to 1000 rounds at $\alpha=0.03$ (C), as expected from a covariance $\alpha\Pi/M$ with $\alpha/M=0.1$ instead of $0.03$.
\item \emph{Subsampling at a small learning rate} (C$-$G) helps in 51 of the 72 (library, setting) pairs. It hurts mostly on \textsc{madelon}, \textsc{pol}, \textsc{electricity} and \textsc{california}, where the signal sits on few features that column subsampling often drops, so that the averaged learner is worse, against the assumption of Corollary~\ref{cor:shrink}. In 66 of the 72 pairs, it helps more at $\alpha=0.03$ than at $\alpha=1$ (C$-$G against A$-$I), as the threshold $\alpha_c$ predicts.
\end{itemize}

The benchmarks support a simple recipe.
\begin{enumerate}
\item Without subsampling, use a moderate learning rate. Going from $\alpha=0.3$ to $0.03$ with ten times more trees gains only about $0.2$ percentage point for XGBoost and LightGBM (G$-$F).
\item With subsampling, do not use a large learning rate with single trees (A$-$I).
\item To get the benefit of subsampling in few rounds, keep $\alpha t$ fixed and grow the width instead of shrinking $\alpha$ (E$\,\approx\,$C).
\end{enumerate}
Width saves rounds, not trees. It saves time when rounds are expensive (Appendix~\ref{app:compute}).

\begin{table}[h]\centering\small
\caption{XGBoost: mean test accuracy over 5 splits of every configuration in every setting.}
\label{tab:xgbfull}
\begin{tabular}{@{}lrrccccccccc@{}}
\toprule
dataset & $d$ & $n$ & A & B & C & D & E & F & G & H & I\\
\midrule
\textsc{madelon} & 500 & 500 & .561 & .575 & .614 & .613 & .630 & .638 & .639 & .638 & .634 \\
\textsc{isolet} & 617 & 617 & .864 & .912 & .931 & .931 & .930 & .922 & .932 & .922 & .902 \\
\textsc{Bioresponse} & 419 & 2095 & .714 & .761 & .774 & .771 & .774 & .765 & .776 & .765 & .747 \\
\textsc{Bioresponse} & 419 & 419 & .654 & .688 & .708 & .700 & .707 & .700 & .705 & .700 & .682 \\
\textsc{jannis} & 54 & 270 & .634 & .683 & .705 & .697 & .703 & .694 & .698 & .694 & .677 \\
\textsc{jannis} & 54 & 54 & .627 & .645 & .663 & .660 & .664 & .659 & .660 & .659 & .646 \\
\textsc{MiniBooNE} & 50 & 250 & .849 & .875 & .886 & .884 & .886 & .879 & .880 & .879 & .871 \\
\textsc{MiniBooNE} & 50 & 50 & .803 & .835 & .825 & .825 & .825 & .820 & .817 & .820 & .800 \\
\textsc{pol} & 26 & 2000 & .959 & .969 & .972 & .972 & .972 & .973 & .970 & .973 & .969 \\
\textsc{pol} & 26 & 500 & .923 & .942 & .943 & .942 & .943 & .950 & .952 & .950 & .949 \\
\textsc{heloc} & 22 & 2000 & .698 & .712 & .719 & .714 & .718 & .712 & .713 & .712 & .697 \\
\textsc{heloc} & 22 & 500 & .660 & .687 & .698 & .695 & .698 & .691 & .696 & .691 & .680 \\
\textsc{credit} & 10 & 2000 & .751 & .768 & .769 & .769 & .766 & .766 & .768 & .766 & .758 \\
\textsc{credit} & 10 & 500 & .728 & .752 & .761 & .762 & .761 & .757 & .759 & .757 & .745 \\
\textsc{electricity} & 7 & 2000 & .773 & .795 & .806 & .802 & .806 & .807 & .811 & .807 & .800 \\
\textsc{electricity} & 7 & 500 & .746 & .765 & .770 & .770 & .771 & .770 & .771 & .770 & .763 \\
\textsc{house\_16H} & 16 & 2000 & .845 & .864 & .873 & .871 & .874 & .868 & .869 & .868 & .852 \\
\textsc{house\_16H} & 16 & 500 & .817 & .847 & .855 & .851 & .855 & .847 & .851 & .847 & .836 \\
\textsc{california} & 8 & 2000 & .839 & .864 & .874 & .871 & .875 & .878 & .878 & .878 & .863 \\
\textsc{california} & 8 & 500 & .801 & .835 & .843 & .839 & .843 & .844 & .847 & .844 & .834 \\
\textsc{MagicTelescope} & 10 & 2000 & .801 & .826 & .840 & .834 & .840 & .837 & .837 & .837 & .819 \\
\textsc{MagicTelescope} & 10 & 500 & .779 & .801 & .811 & .807 & .812 & .805 & .808 & .805 & .790 \\
\textsc{bank-marketing} & 7 & 2000 & .771 & .792 & .798 & .797 & .800 & .797 & .797 & .797 & .786 \\
\textsc{bank-marketing} & 7 & 500 & .750 & .768 & .777 & .775 & .777 & .776 & .777 & .776 & .763 \\
\bottomrule
\end{tabular}
\end{table}

\begin{table}[h]\centering\small
\caption{LightGBM: mean test accuracy over 5 splits of every configuration in every setting.}
\label{tab:lgbfull}
\begin{tabular}{@{}lrrccccccccc@{}}
\toprule
dataset & $d$ & $n$ & A & B & C & D & E & F & G & H & I\\
\midrule
\textsc{madelon} & 500 & 500 & .550 & .554 & .616 & .608 & .613 & .631 & .649 & .631 & .619 \\
\textsc{isolet} & 617 & 617 & .857 & .913 & .932 & .929 & .933 & .930 & .930 & .930 & .911 \\
\textsc{Bioresponse} & 419 & 2095 & .703 & .759 & .775 & .771 & .777 & .768 & .771 & .768 & .742 \\
\textsc{Bioresponse} & 419 & 419 & .646 & .690 & .707 & .699 & .705 & .701 & .706 & .701 & .680 \\
\textsc{jannis} & 54 & 270 & .649 & .676 & .705 & .692 & .703 & .693 & .702 & .693 & .671 \\
\textsc{jannis} & 54 & 54 & .643 & .658 & .668 & .663 & .666 & .654 & .654 & .654 & .639 \\
\textsc{MiniBooNE} & 50 & 250 & .849 & .880 & .886 & .887 & .886 & .877 & .877 & .877 & .873 \\
\textsc{MiniBooNE} & 50 & 50 & .783 & .801 & .820 & .818 & .822 & .820 & .817 & .820 & .806 \\
\textsc{pol} & 26 & 2000 & .962 & .969 & .972 & .972 & .973 & .971 & .970 & .971 & .970 \\
\textsc{pol} & 26 & 500 & .924 & .937 & .943 & .942 & .943 & .951 & .951 & .951 & .946 \\
\textsc{heloc} & 22 & 2000 & .695 & .713 & .717 & .717 & .718 & .712 & .714 & .712 & .697 \\
\textsc{heloc} & 22 & 500 & .661 & .684 & .702 & .697 & .703 & .692 & .696 & .692 & .674 \\
\textsc{credit} & 10 & 2000 & .748 & .762 & .768 & .768 & .770 & .769 & .770 & .769 & .761 \\
\textsc{credit} & 10 & 500 & .722 & .753 & .762 & .759 & .763 & .758 & .759 & .758 & .748 \\
\textsc{electricity} & 7 & 2000 & .779 & .799 & .807 & .808 & .808 & .808 & .811 & .808 & .794 \\
\textsc{electricity} & 7 & 500 & .748 & .767 & .774 & .773 & .776 & .771 & .771 & .771 & .764 \\
\textsc{house\_16H} & 16 & 2000 & .840 & .865 & .874 & .870 & .873 & .868 & .871 & .868 & .851 \\
\textsc{house\_16H} & 16 & 500 & .816 & .843 & .854 & .850 & .855 & .849 & .850 & .849 & .836 \\
\textsc{california} & 8 & 2000 & .846 & .865 & .876 & .874 & .875 & .878 & .879 & .878 & .862 \\
\textsc{california} & 8 & 500 & .804 & .836 & .845 & .843 & .845 & .843 & .845 & .843 & .833 \\
\textsc{MagicTelescope} & 10 & 2000 & .807 & .827 & .838 & .835 & .838 & .838 & .840 & .838 & .819 \\
\textsc{MagicTelescope} & 10 & 500 & .774 & .805 & .809 & .809 & .810 & .807 & .808 & .807 & .792 \\
\textsc{bank-marketing} & 7 & 2000 & .781 & .793 & .799 & .797 & .797 & .798 & .798 & .798 & .790 \\
\textsc{bank-marketing} & 7 & 500 & .751 & .773 & .778 & .775 & .776 & .774 & .777 & .774 & .770 \\
\bottomrule
\end{tabular}
\end{table}

\begin{table}[h]\centering\small
\caption{CatBoost: mean test accuracy over 5 splits of every configuration in every setting.}
\label{tab:catfull}
\begin{tabular}{@{}lrrccccccccc@{}}
\toprule
dataset & $d$ & $n$ & A & B & C & D & E & F & G & H & I\\
\midrule
\textsc{madelon} & 500 & 500 & .577 & .591 & .609 & .594 & .609 & .610 & .634 & .647 & .575 \\
\textsc{isolet} & 617 & 617 & .843 & .919 & .935 & .930 & .938 & .930 & .934 & .937 & .864 \\
\textsc{Bioresponse} & 419 & 2095 & .723 & .747 & .771 & .764 & .769 & .750 & .767 & .764 & .721 \\
\textsc{Bioresponse} & 419 & 419 & .644 & .693 & .711 & .707 & .710 & .700 & .707 & .706 & .661 \\
\textsc{jannis} & 54 & 270 & .659 & .687 & .705 & .703 & .707 & .690 & .705 & .705 & .656 \\
\textsc{jannis} & 54 & 54 & .620 & .648 & .662 & .663 & .665 & .649 & .661 & .661 & .620 \\
\textsc{MiniBooNE} & 50 & 250 & .850 & .882 & .888 & .887 & .888 & .878 & .886 & .885 & .860 \\
\textsc{MiniBooNE} & 50 & 50 & .794 & .832 & .838 & .833 & .833 & .812 & .829 & .828 & .789 \\
\textsc{pol} & 26 & 2000 & .955 & .971 & .976 & .974 & .975 & .974 & .975 & .975 & .965 \\
\textsc{pol} & 26 & 500 & .931 & .947 & .952 & .955 & .955 & .955 & .956 & .956 & .940 \\
\textsc{heloc} & 22 & 2000 & .697 & .714 & .718 & .717 & .718 & .713 & .717 & .717 & .702 \\
\textsc{heloc} & 22 & 500 & .678 & .691 & .704 & .699 & .701 & .696 & .702 & .699 & .675 \\
\textsc{credit} & 10 & 2000 & .761 & .769 & .770 & .769 & .769 & .766 & .770 & .770 & .764 \\
\textsc{credit} & 10 & 500 & .748 & .763 & .764 & .763 & .764 & .763 & .763 & .764 & .752 \\
\textsc{electricity} & 7 & 2000 & .784 & .798 & .801 & .802 & .804 & .809 & .811 & .807 & .791 \\
\textsc{electricity} & 7 & 500 & .752 & .769 & .774 & .772 & .773 & .768 & .770 & .771 & .758 \\
\textsc{house\_16H} & 16 & 2000 & .853 & .871 & .874 & .873 & .874 & .869 & .872 & .872 & .856 \\
\textsc{house\_16H} & 16 & 500 & .834 & .852 & .859 & .856 & .857 & .853 & .855 & .855 & .838 \\
\textsc{california} & 8 & 2000 & .852 & .867 & .876 & .872 & .872 & .873 & .878 & .877 & .861 \\
\textsc{california} & 8 & 500 & .825 & .840 & .849 & .844 & .847 & .846 & .852 & .850 & .837 \\
\textsc{MagicTelescope} & 10 & 2000 & .813 & .835 & .843 & .837 & .838 & .837 & .839 & .839 & .823 \\
\textsc{MagicTelescope} & 10 & 500 & .796 & .811 & .817 & .815 & .817 & .810 & .813 & .812 & .798 \\
\textsc{bank-marketing} & 7 & 2000 & .791 & .798 & .800 & .798 & .801 & .798 & .799 & .800 & .787 \\
\textsc{bank-marketing} & 7 & 500 & .769 & .778 & .780 & .779 & .780 & .777 & .780 & .781 & .765 \\
\bottomrule
\end{tabular}
\end{table}

\section{Proofs}\label{app:proofs}
Throughout, $C_0$ denotes a constant that does not depend on $n$ and may change from line to line, and ``a.s.'' means almost surely, eventually in $n$. For a matrix $M$, $\|M\|$ is the operator norm, $\|M\|_F$ the Frobenius norm and $\|M\|_*$ the trace norm. We write $Q(z)=(\hat S-zI)^{-1}$ for the resolvent of the sample covariance and $R(z)=(W-zI)^{-1}$ for the resolvent of the noise matrix $W$ of Lemma~\ref{lem:rank1}.

\subsection{Tools}
\begin{enumerate}[label=(T\arabic*),leftmargin=*]
\item \textbf{Norm bounds}~\citep{baisilverstein2010}. $\limsup\|ZZ^\top/n\|\le(1+\sqrt c)^2$ a.s.\ for $Z\in\R^{d\times n}$ with i.i.d.\ standard Gaussian entries. Hence $\|\hat S\|\le\|W\|+\|\ba\|^2\le K$ a.s.\ for a deterministic $K$.
\item \textbf{Quadratic forms}~\citep[Lemma~B.26]{baisilverstein2010}. For $\bg\sim\mathcal N(0,I_d)$ independent of a matrix $A$ with $\|A\|\le C_0$, $\E|\bg^\top A\bg-\tr A|^4\le C_0d^2$ and $\E|\bu^\top A\bg|^4\le C_0\|\bu\|^4$. With Borel--Cantelli, $\frac1n(\bg^\top A\bg-\tr A)\to0$ and $\frac{1}{\sqrt n}\bu^\top A\bg\to0$ a.s.
\item \textbf{First-order deterministic equivalent}~\citep{rubio2011,couillet2022rmt}. For $z\in\C\setminus\R_+$ and deterministic $\Theta$ with $\|\Theta\|_*\le C_0$, $\tr\Theta\big(R(z)-\Rb(z)\big)\to0$ a.s., where $R=(W-z)^{-1}$ and $\Rb$, $\delta$ are as in Section~\ref{sec:theory}. Moreover $\|\E R(z)-\Rb(z)\|\le C_0n^{-1/2}$ for $z$ at fixed distance from $\R_+$~\citep[Ch.~2]{couillet2022rmt}.
\item \textbf{Second-order deterministic equivalent.} For $z_1,z_2\in\C\setminus\R_+$ and deterministic $A$, $\Theta$ with $\|A\|\le C_0$ and $\|\Theta\|_*\le C_0$,
\[
\tr\Theta\Big(R_1AR_2-\Rb_1A\Rb_2-\frac{\kappa_A}{1-T_{12}}\Rb_1C\Rb_2\Big)\to0\ \text{a.s.},\qquad \kappa_A=\frac{\frac1n\tr(C\Rb_1A\Rb_2)}{(1+\delta_1)(1+\delta_2)} .
\]
\emph{Proof.} Write $W=\frac1n\sum_i\bx_i\bx_i^\top$ with $\bx_i=C^{1/2}\bz_i$, and let $R_{j,-i}$ be the resolvent without $\bx_i$. Using $R_j\bx_i=R_{j,-i}\bx_i/(1+\frac1n\bx_i^\top R_{j,-i}\bx_i)$ and $R_1-\Rb_1=R_1(\frac{C}{1+\delta_1}-W)\Rb_1$,
\[
\E[R_1AR_2]=\Rb_1A\,\E R_2+\E\Big[R_1\tfrac{C}{1+\delta_1}\Rb_1AR_2\Big]-\frac1n\sum_i\E\Big[\frac{R_{1,-i}\bx_i\bx_i^\top\Rb_1AR_2}{1+\frac1n\bx_i^\top R_{1,-i}\bx_i}\Big].
\]
In the last term, expand $R_2=R_{2,-i}-\frac1nR_{2,-i}\bx_i\bx_i^\top R_{2,-i}/(1+\frac1n\bx_i^\top R_{2,-i}\bx_i)$, then replace $\frac1n\bx_i^\top R_{j,-i}\bx_i$ by $\delta_j$ and $\frac1n\bx_i^\top\Rb_1AR_{2,-i}\bx_i$ by $\frac1n\tr(C\Rb_1A\Rb_2)$. By (T2), (T3) and $\|R_j\|\le C_0$, the errors are $O(n^{-1/2})$ for bilinear forms. The first-order terms cancel and leave $\E[R_1AR_2]=\Rb_1A\Rb_2+\kappa_A\E[R_1CR_2]+o(1)$. With $A=C$ this gives $\E[R_1CR_2]=\Rb_1C\Rb_2/(1-T_{12})+o(1)$, since $\kappa_C=T_{12}$ and $|T_{12}|<1$ off $\R_+$. Substituting back gives the claim in expectation. Almost-sure convergence follows from the variance bound $\operatorname{Var}\tr\Theta R_1AR_2=O(n^{-2})$ (Poincar\'e--Nash) and Borel--Cantelli~\citep[Ch.~2]{couillet2022rmt}. \qed
\item \textbf{Gaussian concentration}~\citep{blm2013}. For $\bz\sim\mathcal N(0,I_N)$ and $f$ differentiable, $\operatorname{Var}f(\bz)\le\E\|\nabla f(\bz)\|^2$ (Poincar\'e). If $f$ is $L$-Lipschitz, $\mathbb P(|f(\bz)-\E f(\bz)|>s)\le2e^{-s^2/(2L^2)}$.
\item \textbf{Second-order Poincar\'e inequality}~\citep[Thm.~2.2]{chatterjee2009}. For $F=f(\bz)$ with $f\in C^2$ and $\operatorname{Var}F>0$,
$d_{\rm TV}\big(F,\mathcal N(\E F,\operatorname{Var}F)\big)\le\frac{2\sqrt5}{\operatorname{Var}F}\big(\E\|\nabla f\|^4\big)^{1/4}\big(\E\|\nabla^2f\|^4\big)^{1/4}$.
\item \textbf{Uniform Vitali lemma.} Let $D\subset\C$ be a domain, $I\subset D$ a set with an accumulation point in $D$, and $K'\subset D$ compact. Let $\mathcal F_n$ be families of analytic functions on $D$ with $\sup_{f\in\mathcal F_n}\sup_D|f|\le M$. If $\sup_{f\in\mathcal F_n}\sup_I|f|\to0$, then $\sup_{f\in\mathcal F_n}\sup_{K'}|f|\to0$. The same holds for functions on $D\times D$, with $I\times I$ and $K'\times K'$.

\emph{Proof.} Otherwise there are $\varepsilon>0$, $n_k\to\infty$, $f_k\in\mathcal F_{n_k}$ and $z_k\in K'$ with $|f_k(z_k)|\ge\varepsilon$. By Montel's theorem, a subsequence converges uniformly on compact subsets of $D$ to an analytic $f$, and $z_k\to z^\ast\in K'$ along a further subsequence, so $|f(z^\ast)|\ge\varepsilon$. But $f=0$ on $I$, hence on $D$ by the identity theorem. In two variables, $f(z_1,\cdot)$ vanishes on $D$ for every $z_1\in I$, so $f(\cdot,z_2)$ vanishes on $I$, hence on $D$, for every $z_2\in D$. \qed

Convergence in probability is handled by the usual device: $X_n\to0$ in probability if and only if every subsequence has a further subsequence along which $X_n\to0$ almost surely.
\end{enumerate}

\subsection{Proofs of Proposition~\ref{prop:filter} and Lemma~\ref{lem:rank1}}\label{app:filterproof}
\emph{Proposition~\ref{prop:filter}.} Since $X(\by-X^\top\bw_k)/n=\ba-\hat S\bw_k$, the update \eqref{eq:boost} reads $\bw_{k+1}=\bw_k+\alpha(\hat S+\lambda)^{-1}(\ba-\hat S\bw_k)$. If $\bw_k=g_k(\hat S)\ba$, then $\bw_{k+1}=g_{k+1}(\hat S)\ba$ with $1-sg_{k+1}(s)=(1-\frac{\alpha s}{s+\lambda})(1-sg_k(s))$, and $g_0=0$. Induction gives $h_t$. \qed

\emph{Lemma~\ref{lem:rank1}.} Write $X=\bmu\by^\top+C^{1/2}Z$ with $Z$ standard Gaussian, and complete $\bu=\by/\sqrt n$ to an orthogonal matrix $[\bu,U_\perp]$. By rotation invariance, $\bg=Z\bu$ and $Z_\perp=ZU_\perp$ are independent and standard Gaussian. Then $XX^\top=X\bu\bu^\top X^\top+XU_\perp U_\perp^\top X^\top$, with $X\bu=\sqrt n\,\ba$, and $XU_\perp=C^{1/2}Z_\perp$ because $\by^\top U_\perp=0$. Dividing by $n$ gives $\hat S=\ba\ba^\top+W$. The label balance is not used. \qed

\subsection{Proof of Theorem~\ref{thm:main}}\label{app:main}
\emph{Step 1: contour.} Let $K$ be as in (T1) and choose $\Gamma$ enclosing $[0,K]$ at distance at least $2\eta>0$ from it. Since $\hat S\succeq W\succeq0$, both spectra lie in $[0,K]$ a.s. Then $\|Q(z)\|,\|R(z)\|\le1/(2\eta)$ on $\Gamma$, and $h(\hat S)=-\frac{1}{2\pi i}\oint_\Gamma h(z)Q(z)\,dz$, so
\[
m=-\frac{1}{2\pi i}\oint_\Gamma h(z)\,\bmu^\top Q(z)\ba\,dz,\qquad v=\frac{1}{(2\pi i)^2}\oint_\Gamma\oint_\Gamma h(z_1)h(z_2)\,\ba^\top Q(z_1)CQ(z_2)\ba\,dz_1dz_2 .
\]
\emph{Step 2: rank one.} By Lemma~\ref{lem:rank1} and Sherman--Morrison, $Q\ba=R\ba/(1+\ba^\top R\ba)$, and $1/(1+\ba^\top R\ba)=1-\ba^\top Q\ba$ is bounded by $1+\|\ba\|^2/(2\eta)$. Hence
\[
\bmu^\top Q\ba=\bmu^\top R\ba\,(1-\ba^\top Q\ba),\qquad \ba^\top Q_1CQ_2\ba=\ba^\top R_1CR_2\ba\,(1-\ba^\top Q_1\ba)(1-\ba^\top Q_2\ba).
\]
\emph{Step 3: averaging over $\ba$.} Conditionally on $W$, $\ba=\bmu+C^{1/2}\bg/\sqrt n$ with $\bg$ independent of $W$. By (T2),
$\bmu^\top R\ba-\bmu^\top R\bmu\to0$, $\ba^\top R\ba-\bmu^\top R\bmu-\frac1n\tr CR\to0$ and $\ba^\top R_1CR_2\ba-\bmu^\top R_1CR_2\bmu-\frac1n\tr CR_1CR_2\to0$.

\emph{Step 4: deterministic equivalents.} By (T3) with $\Theta=\bmu\bmu^\top$ and $\Theta=C/n$, $\bmu^\top R\bmu\to q$ and $\frac1n\tr CR\to\delta$ for $z\notin\R_+$. Hence $1-\ba^\top Q\ba\to1/(1+q+\delta)$ and $\bmu^\top Q\ba\to\psi$. By (T4) with $A=C$, $\bmu^\top R_1CR_2\bmu+\frac1n\tr CR_1CR_2$ converges to $(\bmu^\top\Rb_1C\Rb_2\bmu+\frac1n\tr C\Rb_1C\Rb_2)/(1-T_{12})$, so $\ba^\top Q_1CQ_2\ba\to V(z_1,z_2)$.

\emph{Step 5: uniformity.} The random functions $z\mapsto\bmu^\top Q(z)\ba$ and $(z_1,z_2)\mapsto\ba^\top Q_1CQ_2\ba$ are analytic and uniformly bounded on the $\eta$-neighbourhood of $\Gamma$. On a probability-one event, Step 4 holds simultaneously on a countable set of points off $\R_+$ with an accumulation point, and (T7), with a single function per family, upgrades it to uniform convergence on $\Gamma$ and $\Gamma\times\Gamma$. Integrating gives $m-\bar m\to0$ and $v-\bar v\to0$ a.s.

\emph{Step 6: accuracy.} Given the training data, the score of a test point of class $\epsilon$ is exactly $\mathcal N(\epsilon m,v)$, so the accuracy is $\Phi(m/\sqrt v)$, which converges to $\Phi(\bar m/\sqrt{\bar v})$ when $\bar v$ is bounded away from $0$. \qed

\subsection{Proof of Corollary~\ref{cor:iso}}
With $C=I$, $\Rb=rI$ where $r(z)$ solves the Mar\v{c}enko--Pastur equation $r=(\frac{1}{1+cr}-z)^{-1}$, so $q=\|\bmu\|^2r$, $\delta=cr$ and, with $\kappa=\|\bmu\|^2+c$, $\psi=\frac{\|\bmu\|^2}{\kappa}\cdot\frac{\kappa r}{1+\kappa r}$. The function $\kappa r/(1+\kappa r)$ is the limit of $\ba^\top Q\ba$ (Steps 2--4 above), the Stieltjes transform of the spectral measure of $\hat S$ at $\ba$, whose limit is $F$. Hence $\bar m=\frac{\|\bmu\|^2}{\kappa}\int h\,dF$. For the variance, the resolvent identity $Q_1Q_2=(Q_1-Q_2)/(z_1-z_2)$ gives $\ba^\top Q_1Q_2\ba=(\ba^\top Q_1\ba-\ba^\top Q_2\ba)/(z_1-z_2)$ exactly, and one contour integral yields $\bar v=\int h^2\,dF$. The bound is Cauchy--Schwarz in $L^2(F)$, $\int h\,dF\le\sqrt{F(\R)}\|h\|_{L^2(F)}$, with $F(\R)=\kappa$ and equality if and only if $h$ is $F$-a.e.\ constant. \qed

\subsection{Proof of Theorem~\ref{thm:bayes}}\label{app:bayes}
\emph{Equivariance.} Let $Q$ be orthogonal. Data drawn with mean $Q\bmu$ have the law of $Q$ applied to data drawn with mean $\bmu$, because $Q\bz_i$ and $\bz_i$ have the same law. So an equivariant algorithm returns, in law, $Q\bw$ where $\bw$ is its output for $\bmu$. A test point for $Q\bmu$ has the law of $Q(\epsilon\bmu+\bz)$, and $(Q(\epsilon\bmu+\bz))^\top Q\bw=(\epsilon\bmu+\bz)^\top\bw$. The accuracy is therefore the same for $\bmu$ and $Q\bmu$, hence equal to its average when $\bmu$ is drawn uniformly on the sphere of radius $\|\bmu\|$.

\emph{Bayes rule for that prior.} The training likelihood is proportional to $\prod_i\exp(-\|\bx_i-y_i\bmu\|^2/2)\propto\exp(n\,\ba^\top\bmu)$ on the sphere, and a test point of label $\epsilon$ has likelihood proportional to $\exp(\epsilon\,\bx^\top\bmu)$. With $J(\rho)=\int\exp(\rho\,u_1)\,d\sigma(\bu)$, which increases with $\rho$,
\[
\frac{\mathbb P(\epsilon=1\mid\bx,\text{data})}{\mathbb P(\epsilon=-1\mid\bx,\text{data})}=\frac{J(\|n\ba+\bx\|)}{J(\|n\ba-\bx\|)},
\]
so the Bayes classifier predicts $\operatorname{sign}(\|n\ba+\bx\|-\|n\ba-\bx\|)=\operatorname{sign}(\bx^\top\ba)$.

\emph{Conclusion.} The mean-difference classifier is equivariant, so its accuracy is also constant on the sphere, and it equals the average accuracy of the Bayes rule. Any equivariant algorithm has an average accuracy at most that of the Bayes rule, and its accuracy at $\bmu$ equals its average. The same argument applies to $C=\sigma^2I$. \qed

\subsection{Proofs of Propositions~\ref{prop:cm} and~\ref{prop:sched}, and Momentum}\label{app:sched}
\emph{Proposition~\ref{prop:cm}.} For $\alpha\in(0,1]$, $s\mapsto(1-\alpha)+\alpha\lambda/(s+\lambda)$ is a nonnegative constant plus a completely monotone (CM) function, hence CM. Products of CM functions are CM, so $\varrho(s)=1-sh(s)$ is CM, and so is $-\varrho'$, which is therefore non-increasing. Then $h(s)=(1-\varrho(s))/s=\int_0^1(-\varrho')(us)\,du$ is an average of non-increasing functions. For gradient descent, $-\varrho'(s)=t\eta(1-\eta s)^{t-1}$ is non-increasing on $[0,1/\eta]$. \qed

\emph{Proposition~\ref{prop:sched}.} Put $q=1/(s+\lambda)$, so that $s=(1-\lambda q)/q$. One round multiplies the residual by $1-\alpha_k s/(s+\lambda)=1-\alpha_k+\alpha_k\lambda q$, so $\varrho=P(q)$ with $P(q)=\prod_k(1-\alpha_k+\alpha_k\lambda q)$, a polynomial of degree at most $t$ with $P(1/\lambda)=1$. Conversely, every such polynomial factors over $\C$ as $\prod_k(1-\alpha_k+\alpha_k\lambda q)$: a root $r_k\ne1/\lambda$ corresponds to $\alpha_k=1/(1-\lambda r_k)$, the normalization at $q=1/\lambda$ is automatic, and real polynomials have roots, hence steps, in conjugate pairs. Finally $h=(1-\varrho)/s=q\,(1-P(q))/(1-\lambda q)$. Since $1-P$ vanishes at $q=1/\lambda$, $h=q\tilde P(q)$ with $\tilde P$ an arbitrary polynomial of degree at most $t-1$, that is, $h\in\operatorname{span}\{q,\dots,q^t\}$. \qed

\emph{Momentum.} A pair of conjugate steps $\alpha=|\alpha|e^{i\varphi}$ and $\bar\alpha$ multiplies the error $\bw^\star-\bw$ (where $\hat S\bw^\star=\ba$) by $I-2\operatorname{Re}(\alpha)B+|\alpha|^2B^2$, with $B=(\hat S+\lambda)^{-1}\hat S$. Two real rounds of boosting with momentum, $\bw_1=\bw_0+\gamma\,\hat\bw(\bm r_0)$ and $\bw_2=\bw_1+\beta(\bw_1-\bw_0)+\gamma\,\hat\bw(\bm r_1)$, where $\bm r_j$ is the residual of $\bw_j$, multiply it by $(1+\beta)(I-\gamma B)-\beta I-\gamma B(I-\gamma B)=I-(2+\beta)\gamma B+\gamma^2B^2$. With $\gamma=|\alpha|$ and $\beta=2\cos\varphi-2$, the two factors coincide. Hence every scheduled filter of Proposition~\ref{prop:sched} is obtained with real rounds, some of which carry a (possibly negative) momentum term. The same construction applies to the gradient-descent filter.

\subsection{Proofs of Theorems~\ref{thm:shrink} and~\ref{thm:shrinkfull}, and Corollaries~\ref{cor:shrink} and~\ref{cor:width}}\label{app:shrink}
We prove Theorem~\ref{thm:shrinkfull}. Theorem~\ref{thm:shrink} is the same statement, with part (a) reduced to the mean recursion.

\emph{(a)} $G_k$ is independent of $\bw_k$, so taking expectations in \eqref{eq:sa} gives the mean recursion. Subtracting it, $\bm e_k=\bw_k-\bar\bw_k$ satisfies
\begin{equation}\label{eq:err}
\bm e_{k+1}=(I-\alpha\bar G\hat S)\bm e_k+\alpha(G_k-\bar G)\bg_k .
\end{equation}
The two terms are uncorrelated, and $\E[\bg_k\bg_k^\top]=\bar\bg_k\bar\bg_k^\top+\hat SP_k\hat S$, which gives the covariance recursion.

\emph{(b)} Write $A=I-\alpha\bar G\hat S$ and $N_k=\E[(G-\bar G)(\bar\bg_k\bar\bg_k^\top+\hat SP_k\hat S)(G-\bar G)^\top]$. Since $\|A^j\|\le e^{\alpha j\|\bar G\hat S\|}$, unrolling (a) gives $\|P_k\|\le C_0\alpha\tau$, so the $\hat SP_k\hat S$ part of $N_k$ is $O(\alpha)$. With $\Pi_k=P_k/\alpha$, (a) reads $\Pi_{k+1}-\Pi_k=\alpha\big(-\bar G\hat S\Pi_k-\Pi_k\hat S\bar G^\top+N_k\big)+O(\alpha^2)$, which is Euler's scheme with step $\alpha$ for the Lyapunov equation, whose source $\operatorname{Cov}(G\bar\bg(\tau))$ differs from $N_k$ by $O(\alpha)$ because $\bar\bg_k=\bar\bg(\alpha k)+O(\alpha)$. Euler's scheme has global error $O(\alpha)$ on $[0,\tau]$, so $P_k=\alpha\Pi(\tau)+O(\alpha^2)$.

\emph{(c)} $\E m=\bmu^\top\bar\bw_t$ and $\E v=\bar\bw_t^\top C\bar\bw_t+\tr(CP_t)=\bar\bw_t^\top C\bar\bw_t+\alpha\Xi(\tau)+O(\alpha^2)$. Given everything, the test score is exactly $\mathcal N(\epsilon m,v)$, so the accuracy is $\Phi(m/\sqrt v)$. Concentration and continuity of $\Phi$ conclude. \qed

\emph{Corollary~\ref{cor:shrink}.} By part (c), the squared signal-to-noise ratio of the randomized learner is $\bar m_r^2/(\bar v_r+\alpha\Xi)+O(\alpha^2)$, and that of the deterministic learner is $\bar m_d^2/\bar v_d$. The first is larger if and only if $\bar v_r+\alpha\Xi<\bar m_r^2\bar v_d/\bar m_d^2$, that is, $\alpha<\alpha_c$. The assumption $\bar m_r^2/\bar v_r>\bar m_d^2/\bar v_d$ makes $\alpha_c$ positive, and $\Phi$ is increasing. \qed

\emph{Corollary~\ref{cor:width}.} Averaging $M$ i.i.d.\ draws leaves $\bar G$ unchanged and divides $\operatorname{Cov}(G\bg)$ by $M$, hence $N_k$ by $M$. By (b), the covariance at time $\tau$ is $\frac\alpha M\Pi(\tau)+O(\alpha^2)$ with step $\alpha$, and also with step $\alpha/M$ and a single learner. For the expected accuracy without concentration, assume $\E\|G\|^4\le C_0$ and $\bar v$ bounded below. Write $\delta m=\bmu^\top\bm e_t$ and $\delta v=2\bar\bw_t^\top C\bm e_t+\bm e_t^\top C\bm e_t$. By \eqref{eq:err}, $\bm e_t$ is a martingale sum of $t$ increments of size $O(\alpha)$, so by Burkholder's inequality the third absolute moments of $\delta m$ and $\bar\bw_t^\top C\bm e_t$ are $O(\alpha^{3/2})$ and $\E(\bm e_t^\top C\bm e_t)^2=O(\alpha^2)$. A second-order Taylor expansion of $(m,v)\mapsto\Phi(m/\sqrt v)$ at the mean path then gives $\E[\text{accuracy}]=\Phi\big(\bmu^\top\bar\bw_t/\sqrt{\bar\bw_t^\top C\bar\bw_t}\big)+\mathcal L(P_t)+O(\alpha^{3/2})$, where $\mathcal L$ is a linear functional built from $\tr(CP_t)$, $\bmu^\top P_t\bmu$, $\bmu^\top P_tC\bar\bw_t$ and $\bar\bw_t^\top CP_tC\bar\bw_t$, with coefficients that depend only on the mean path. The two schemes have the same $P_t$ to first order, hence the same expected accuracy up to the mean path and $O(\alpha^{3/2})$. \qed

\subsection{Proof of Theorem~\ref{thm:smooth}}\label{app:smooth}
Write $\bm e_k=\bw_k-\bar\bw_k$ and $H_k=\nabla^2L(\bar\bw_k)$. A Taylor expansion of the gradient around the mean path gives
\[
\bm e_{k+1}=(I-\alpha\bar GH_k)\bm e_k-\alpha(G_k-\bar G)\nabla L(\bw_k)-\tfrac\alpha2\bar G\,\nabla^3L(\bar\bw_k)[\bm e_k,\bm e_k]+\alpha\,O(\|\bm e_k\|^3).
\]
The second term has conditional mean zero and conditional covariance $\frac{\alpha^2}{M}\operatorname{Cov}\big(G\nabla L(\bar\bw_k)\big)+O(\alpha^2\|\bm e_k\|)$. As in the proof of Theorem~\ref{thm:shrinkfull}(b), the covariance recursion is then Euler's scheme for the Lyapunov equation with $\hat S$ replaced by $H$, so $P_k=\frac\alpha M\Pi(\tau)+O(\alpha^2)$, and $\bm e_k$ is a martingale sum with moments of order $\alpha^{1/2}$ (Burkholder). Taking expectations, $\E\bm e_{k+1}=(I-\alpha\bar GH_k)\E\bm e_k-\frac\alpha2\bar G\nabla^3L(\bar\bw_k)[P_k]+O(\alpha^{5/2})$, which is Euler's scheme for $\dot{\bm\beta}$ with a source of size $\alpha/M$; hence $\E\bm e_k=\frac\alpha M\bm\beta(\tau)+O(\alpha^{3/2})$. The expected accuracy is $\E\,\Phi(m/\sqrt v)$ with $m=\bmu^\top\bw_k$ and $v=\bw_k^\top C\bw_k$. Expanding to second order in $(\delta m,\delta v)$ around the mean path, as in the proof of Corollary~\ref{cor:width}, the first-order terms are linear in $\bm\beta$ and $P_k$, both proportional to $\alpha/M$, and the remainder is $O(\alpha^{3/2})$. The derivatives of $\ell$ need only be bounded on the region visited by the path, which holds with high probability for small $\alpha$ for both the logistic and the exponential loss. \qed

\subsection{Proof of Proposition~\ref{prop:sketch}}
Let $A=\hat S\succ0$ (otherwise replace $A$ by $A+\epsilon I$ and let $\epsilon\downarrow0$). By the push-through identity, $G=P(P^\top AP+\lambda)^{-1}P^\top=A^{-1/2}\big(I-\lambda R_P\big)A^{-1/2}$, where $R_P=(W_P+\lambda)^{-1}$ and $W_P=A^{1/2}PP^\top A^{1/2}$ is a sample covariance matrix of $k$ Gaussian vectors with population covariance $A$. By (T3) with population $A$ and $k$ samples, $R_P\leftrightarrow\Rb_P=(A/(1+\delta_P)+\lambda)^{-1}$ with $\delta_P=\frac1k\tr A\Rb_P$. Setting $\mu=\lambda(1+\delta_P)$ gives $\Rb_P=(1+\delta_P)(A+\mu)^{-1}$, and the fixed point becomes $1+\delta_P=(1-\frac1k\tr A(A+\mu)^{-1})^{-1}$, which is the equation for $\mu$. Then $\E G\leftrightarrow A^{-1/2}(I-\lambda\Rb_P)A^{-1/2}=(A+\mu)^{-1}$. For the second moment, $G\bg=A^{-1/2}(I-\lambda R_P)\bm h$ with $\bm h=A^{-1/2}\bg$, so
\[
\operatorname{Cov}(G\bg)=\lambda^2A^{-1/2}\big(\E[R_P\bm h\bm h^\top R_P]-\E R_P\bm h\bm h^\top\E R_P\big)A^{-1/2}.
\]
(T4) at $z_1=z_2=-\lambda$, with $A$ in the role of $C$ and $\bm h\bm h^\top$ in the middle, gives $\E[R_P\bm h\bm h^\top R_P]-\Rb_P\bm h\bm h^\top\Rb_P\leftrightarrow\frac{\kappa}{1-T}\Rb_PA\Rb_P$ with $\kappa=\frac1k\bm h^\top\Rb_PA\Rb_P\bm h/(1+\delta_P)^2$ and $T=\frac1k\tr(A\Rb_PA\Rb_P)/(1+\delta_P)^2=T_\mu$. All functions of $A$ commute, so $A^{-1/2}\Rb_PA\Rb_PA^{-1/2}=\Rb_P^2$ and $\bm h^\top\Rb_PA\Rb_P\bm h=\bg^\top\Rb_P^2\bg$. Substituting $\Rb_P=(1+\delta_P)(A+\mu)^{-1}$ and $\lambda(1+\delta_P)=\mu$ gives the claim. By linearity in $\bm h\bm h^\top$, more generally $\E[(G-\bar G)B(G-\bar G)^\top]\leftrightarrow\frac{\mu^2\tr[B(A+\mu)^{-2}]}{k(1-T_\mu)}(A+\mu)^{-2}$ for symmetric $B$ of bounded trace norm. \qed

\subsection{Proof of Theorem~\ref{thm:closed}, and the Threshold}\label{app:closed}
Insert Proposition~\ref{prop:sketch} into Theorem~\ref{thm:shrinkfull}(a). The mean path uses $\bar G=(\hat S+\mu)^{-1}$. In the covariance recursion, $\E[(G-\bar G)(\bar\bg\bar\bg^\top+\hat SP\hat S)(G-\bar G)^\top]$ is, by the general form, a multiple of $(\hat S+\mu)^{-2}$ with coefficient $\frac{\mu^2}{k(1-T_\mu)}\big(\bar\bg^\top(\hat S+\mu)^{-2}\bar\bg+\tr[\hat SP\hat S(\hat S+\mu)^{-2}]\big)$. If $P_t=p_t(\hat S)$, then $P_{t+1}=p_{t+1}(\hat S)$ with the stated recursion, and induction from $P_0=0$ concludes. In the flow limit, solving the linear equation $\dot\Pi=-2\hat S(\hat S+\mu)^{-1}\Pi+\operatorname{Cov}(G\bar\bg(u))$ with $\bar\bg(u)=e^{-u\hat S(\hat S+\mu)^{-1}}\ba$ gives
\[
\Xi(\tau)=\frac{\mu^2}{k(1-T_\mu)}\int_0^\tau\ba^\top e^{-2u\hat S(\hat S+\mu)^{-1}}(\hat S+\mu)^{-2}\ba\cdot\tr\Big(Ce^{-2(\tau-u)\hat S(\hat S+\mu)^{-1}}(\hat S+\mu)^{-2}\Big)\,du .
\]
Sketched boosting beats deterministic ridge boosting with the nominal penalty $\lambda$ if and only if $\bar m^{(\mu)}(\tau)^2/(\bar v^{(\mu)}(\tau)+\alpha\Xi(\tau))>\mathrm{SNR}_\lambda^{\star2}$ for some $\tau$, where $\mathrm{SNR}_\lambda^\star=\max_\tau\bar m^{(\lambda)}(\tau)/\sqrt{\bar v^{(\lambda)}(\tau)}$. Hence
\[
\alpha_c=\max_\tau\frac{1}{\Xi(\tau)}\Big(\frac{\bar m^{(\mu)}(\tau)^2}{\mathrm{SNR}_\lambda^{\star2}}-\bar v^{(\mu)}(\tau)\Big).
\]
Each quantity is a contour integral of the kernels of Theorem~\ref{thm:main}: $\ba^\top f(\hat S)\ba\to-\frac{1}{2\pi i}\oint f\psi_2$ with $\psi_2=(q+\delta)/(1+q+\delta)$, $\bmu^\top f(\hat S)\ba\to-\frac{1}{2\pi i}\oint f\psi$, and $\tr(Cf(\hat S))\to-\frac{1}{2\pi i}\oint f\,n\delta$. For $(k,\lambda)=(90,0.05)$ in the anisotropic model, this predicts $\alpha_c\approx1.06$; the simulated crossover lies in $(0.5,1)$. The fully deterministic flow version has a uniform finite-size offset of about $0.003$, shared by the deterministic baseline. \qed

\subsection{Proof of Theorem~\ref{thm:conc}}
\emph{Contraction.} Since $\ba=X\by/n\in\operatorname{range}(\hat S)$, there is $\bb=\hat S^{+1/2}\ba$ with $\hat S^{1/2}\bb=\ba$ and $\|\bb\|^2=\ba^\top\hat S^+\ba=\frac1n\by^\top\Pi_{X^\top}\by\le1$. Put $\bu_k=\hat S^{1/2}\bw_k$ and $\bm e_k=\bb-\bu_k$. Then $\bg_k=\hat S^{1/2}\bm e_k$ and $\bm e_{k+1}=(I-\alpha M_k)\bm e_k$ with $M_k=B_k(B_k^\top B_k+\lambda)^{-1}B_k^\top$ and $B_k=\hat S^{1/2}P_k$. Since $0\preceq M_k\prec I$ and $\alpha\le1$, $\|\bm e_k\|\le1$ and $\|\bg_k\|\le\sqrt K$.

\emph{Size of the iterate.} With $N_k=(B_k^\top B_k+\lambda)^{-1}$, $G_k\hat S^{1/2}=P_kN_kB_k^\top$ and $\|N_k^{1/2}B_k^\top\|\le1$, so $\|G_k\hat S^{1/2}\|\le\|P_k\|\lambda^{-1/2}$ and $\|\bw_t\|\le\alpha\lambda^{-1/2}\sum_{k<t}\|P_k\|$.

\emph{Sensitivity.} Differentiate with respect to $P_j$ in a direction $E$ with $\|E\|_F=1$. Since $\dot B_j=\hat S^{1/2}E$, $\|\dot M_j\|\le4\sqrt K\lambda^{-1/2}$ and $\|\frac{d}{dE}(G_j\hat S^{1/2})\|\le C_0(1+\|P_j\|)$. For $k>j$, $\dot{\bm e}_{k+1}=(I-\alpha M_k)\dot{\bm e}_k$, so $\|\dot{\bm e}_k\|\le4\alpha\sqrt K\lambda^{-1/2}$. Moreover $\dot\bw_{j+1}=\alpha\frac{d}{dE}(G_j\hat S^{1/2})\bm e_j$ and $\dot\bw_{k+1}=\dot\bw_k+\alpha G_k\hat S^{1/2}\dot{\bm e}_k$. Therefore
\[
\|\partial_{P_j}\bw_t\|_{F\to2}\le\alpha\,C_0\Big(1+\|P_j\|+\alpha\sum_{k<t}\|P_k\|\Big)=:\alpha L_j .
\]
\emph{Poincar\'e.} The entries of $(P_1,\dots,P_t)$ are independent with variance $1/k$, so (T5) gives
\[
\operatorname{Var}f\le\frac1k\sum_{j<t}\E\|\nabla_{P_j}f\|_F^2 .
\] For $f=\bw_t^\top C\bw_t$, $\|\nabla_{P_j}f\|_F\le2\|C\|\|\bw_t\|\alpha L_j$; for $f=\bmu^\top\bw_t$, $\|\nabla_{P_j}f\|_F\le\|\bmu\|\alpha L_j$. All moments of $\|P_k\|$ are bounded uniformly in $d$ when $d/k$ is bounded, and $\alpha t\le\tau_0$, so $\E[\|\bw_t\|^2L_j^2]\le C_0$. Summing over $j<t$ gives $\operatorname{Var}f\le C_0t\alpha^2/k=C_0\alpha\tau/k$. \qed

\subsection{Proof of Theorem~\ref{thm:ge}}\label{app:ge}
We condition on $W$ throughout and work on the event $\mathcal E_W=\{\|W\|\le2(\sqrt d+\sqrt p)\}$, whose probability tends to one. Write $L_1=\|\sigma'\|_\infty$ and $L_2=\|\sigma''\|_\infty$; constants $C_0$ may depend on $L_1,L_2,\gamma,c,c_\pm,\|\bmu\|$ and the penalties below. To avoid a clash of notation, the noise matrix of Lemma~\ref{lem:rank1} is written $\mathcal W$ in this proof.

\paragraph{Step 1: symmetry.} Since $\sigma$ is odd and $y_i\in\{\pm1\}$, $y_i\phi(\bx_i)=\sigma\big(W(\bmu+y_iC^{1/2}\bz_i)/\sqrt d\big)$, and the vectors $y_i\bz_i$ are i.i.d.\ $\mathcal N(0,I_d)$. Hence the columns $\bu_i=y_i\phi(\bx_i)$ of $U=\Phi\operatorname{diag}(\by)$ are i.i.d.\ copies of
\[
\bu=F(\bz):=\sigma\big(W(\bmu+C^{1/2}\bz)/\sqrt d\big),\qquad\bz\sim\mathcal N(0,I_d),
\]
and $\hat S_\phi=UU^\top/n$, $\ba_\phi=U\bm1/n$. For a test point of class $\epsilon$, $\epsilon\phi(\bx)$ has the law of $\bu$, so the accuracy is $\mathbb P(\bw^\top\bu'>0)$ for an independent copy $\bu'$. Let $\bm m=\E\bu$, $\Sigma=\operatorname{Cov}\bu$ and $M_2=\Sigma+\bm m\bm m^\top$. Let $U^{\rm G}$ have i.i.d.\ $\mathcal N(\bm m,\Sigma)$ columns. It is the label-flipped form of the Gaussian mixture $\mathcal N(\pm\bm m,\Sigma)$, to which Theorem~\ref{thm:main} applies once $\Sigma$ has bounded spectrum bounded away from zero (Step 5); Lemma~\ref{lem:rank1} does not use balance, so all labels may equal $1$.

\paragraph{Step 2: concentration.} On $\mathcal E_W$, $F$ is $L$-Lipschitz with $L=L_1\|W\|\|C\|^{1/2}/\sqrt d\le C_0$. By (T5), for deterministic $\bb\in\R^p$ and $A\in\C^{p\times p}$:
\begin{enumerate}[label=(\roman*)]
\item $\E|\bb^\top(\bu-\bm m)|^k\le C_k(L\|\bb\|)^k$ for every $k$;
\item $\operatorname{Var}(\bu^\top A\bu/n)\le4L^2\|A\|^2\E\|\bu\|^2/n^2\le C_0\|A\|^2/n$, since $\E\|\bu\|^2=\tr M_2\le C_0p$;
\item $\|U\|\le C_0\sqrt n$ with probability at least $1-e^{-n}$, and $\E\|U\|^k\le C_kn^{k/2}$. Indeed, for unit $\bx,\bm y$, $\bx^\top(U-\bm m\bm1^\top)\bm y$ is $L$-Lipschitz in the Gaussian inputs; a net argument over the two spheres bounds $\|U-\bm m\bm1^\top\|$ by $C_0(\sqrt n+\sqrt p)$, and $\|\bm m\bm1^\top\|\le\|\bm m\|\sqrt n$.
\end{enumerate}
The same bounds hold for $U^{\rm G}$, whose columns are $\|\Sigma\|^{1/2}$-Lipschitz images of Gaussian vectors.

\paragraph{Step 3: Lindeberg swap at positive penalties.} Fix $\lambda,\lambda_1,\lambda_2>0$, $\bb$ with $\|\bb\|\le C_0$ and $A$ with $\|A\|\le C_0$, all deterministic given $W$. Let $Q_j(U)=(UU^\top/n+\lambda_j)^{-1}$, $\ba(U)=U\bm1/n$, and
\[
F_1(U)=\bb^\top Q(U)\ba(U),\qquad F_2(U)=\ba(U)^\top Q_1(U)\,A\,Q_2(U)\ba(U),
\]
with $Q=Q_0$ at penalty $\lambda$. \emph{Claim:} $|\E F_j(U)-\E F_j(U^{\rm G})|\le C_0n^{-1/2}$, uniformly in $\bb$ and $A$.

Let $U^{(i)}$ have its first $i$ columns from $U^{\rm G}$ and the others from $U$, all independent. Then $\E F(U)-\E F(U^{\rm G})=\sum_{i=1}^n[\E F(U^{(i-1)})-\E F(U^{(i)})]$, and the two matrices in the $i$-th term differ only in column $i$, which is $\bv=\bu_i$ or $\bv=\bu_i^{\rm G}$. Let $Q_{j,-i}$ and $\ba_{-i}=\sum_{l\neq i}\bu_l/n$ be computed without column $i$, and put
\[
\xi_j=\tfrac1n\bv^\top Q_{j,-i}\bv,\qquad \bm\gamma_j=Q_{j,-i}\ba_{-i},\qquad c_j(\bv)=\frac{1-\bm\gamma_j^\top\bv}{1+\xi_j},\qquad \eta=\tfrac1n\bv^\top Q_{1,-i}AQ_{2,-i}\bv .
\]
By Sherman--Morrison, $Q_j\bv=Q_{j,-i}\bv/(1+\xi_j)$ and $Q_j\ba=\bm\gamma_j+\frac1nc_j(\bv)\,Q_{j,-i}\bv$. Hence
\begin{align*}
F_1&=\bb^\top\bm\gamma+\tfrac1n\,c(\bv)\,\bb^\top Q_{-i}\bv,\\
F_2&=\bm\gamma_1^\top A\bm\gamma_2+\tfrac1n\big[c_1(\bv)\,\bv^\top Q_{1,-i}A\bm\gamma_2+c_2(\bv)\,\bm\gamma_1^\top AQ_{2,-i}\bv\big]+\tfrac1n\,c_1(\bv)c_2(\bv)\,\eta .
\end{align*}
The leading terms do not depend on $\bv$. In the others, replace $\xi_j$ and $\eta$ by their conditional means given the other columns,
$\bar\xi_j=\frac1n\tr(Q_{j,-i}M_2)$ and $\bar\eta=\frac1n\tr(Q_{1,-i}AQ_{2,-i}M_2)$,
which are the same for both laws of $\bv$ because both have second moment $M_2$. After this replacement the $\bv$-dependent part of $F_j$ is $\frac1n\mathcal P(\bv)$, with $\mathcal P$ a polynomial of degree at most two in $\bv$ whose coefficients depend only on the other columns. Its conditional expectation depends on the law of $\bv$ only through $\bm m$ and $M_2$, so it is the same for $\bv=\bu_i$ and $\bv=\bu_i^{\rm G}$.

It remains to bound the replacement error. Everything is real, $\xi_j,\bar\xi_j\ge0$, so $|\frac{1}{1+\xi_j}-\frac{1}{1+\bar\xi_j}|\le|\xi_j-\bar\xi_j|$; also $\|Q_{j,-i}\|\le1/\lambda_j$, $\|\bm\gamma_j\|\le\|\ba_{-i}\|/\lambda_j$ and $|\bar\eta|\le C_0$. The error in the $\bv$-dependent part is therefore at most $\frac1n\mathcal Q(\bv)\big(|\xi_1-\bar\xi_1|+|\xi_2-\bar\xi_2|+|\eta-\bar\eta|\big)$, where $\mathcal Q$ is a polynomial of bounded degree in linear forms of $\bv$ with coefficient vectors of norm at most $C_0(1+\|\ba_{-i}\|)$. By Step 2(i), its conditional moments are at most $C_0(1+\|\ba_{-i}\|)^{C_0}$. By Step 2(ii), applied conditionally on the other columns, $\E[|\xi_j-\bar\xi_j|^2]\le C_0/n$ and $\E[|\eta-\bar\eta|^2]\le C_0/n$. Cauchy--Schwarz and the moment bounds on $\|\ba_{-i}\|\le\|U\|/\sqrt n$ from Step 2(iii) give an error of at most $C_0n^{-3/2}$ per swap and per law. Summing over $i$ proves the claim.

\paragraph{Step 4: concentration of the statistics.} For $U$ and for $U^{\rm G}$, $\operatorname{Var}F_j\le C_0/n$. Indeed $dF_1=\bb^\top(dQ)\ba+\bb^\top Q\,d\ba$ with $dQ=-Q(dU\,U^\top+U\,dU^\top)Q/n$ and $d\ba=dU\,\bm1/n$, so $\|\nabla_UF_1\|_F\le C_0(\|U\|\|\ba\|/n+n^{-1/2})$, and the chain rule multiplies this by at most $L$. Since $\|\ba\|\le\|U\|/\sqrt n$, Step 2(iii) gives $\E\|\nabla F_1\|^2\le C_0/n$, and (T5) concludes. $F_2$ is handled identically.

\paragraph{Step 5: linearization of the moments.} \emph{Claim:} on an event whose probability tends to one, $\|\bm m-\bmu_\phi\|\to0$ and $\|\Sigma-C_\phi\|\to0$. In particular $\Sigma\succeq\frac12\mu_\star^2I$ eventually.

Let $\bm w_j$ be the rows of $W$, $t_j=\bm w_j^\top\bmu/\sqrt d$, $s_j^2=\bm w_j^\top C\bm w_j/d$ and $\rho_{jk}=\bm w_j^\top C\bm w_k/d$, so that $u_j=\sigma(t_j+s_j\xi_j)$ with $\xi_j$ standard Gaussian and $\operatorname{Cov}(s_j\xi_j,s_k\xi_k)=\rho_{jk}$. Gaussian concentration and a union bound give, with probability tending to one, $\max_j|t_j|$, $\max_j|s_j-\tau|$ and $\max_{j\ne k}|\rho_{jk}|$ all at most $\varepsilon_d=C_0\sqrt{\log p/d}$, and $\min_js_j\ge\tau/2$. Let $g(t,s)=\E\sigma(t+s\xi)$ and $\mu_1(t,s)=\E\sigma'(t+s\xi)$. As $\sigma$ is odd, $g(\cdot,s)$ is odd and $\mu_1(\cdot,s)$ is even. Both are smooth in $t$ (Gaussian convolution); integrating by parts, $|\partial_t^3g|=|\partial_t^2\mu_1|\le C_0L_1/s^2$.

\emph{Mean.} $m_j=g(t_j,s_j)=t_j\mu_1(0,s_j)+O(|t_j|^3)$, the even Taylor terms vanishing. Hence $\|\bm m-D\,W\bmu/\sqrt d\|^2\le C_0p\,\varepsilon_d^6\to0$ with $D=\operatorname{diag}(\mu_1(0,s_j))$. As $|\mu_1(0,s_j)-\mu_1|\le C_0|s_j-\tau|\le C_0\varepsilon_d$ and $\|W\bmu\|/\sqrt d\le C_0$, $\|\bm m-\bmu_\phi\|\to0$.

\emph{Diagonal.} $\Sigma_{jj}=\operatorname{Var}\sigma(t_j+s_j\xi)=\operatorname{Var}\sigma(\tau\xi)+O(\varepsilon_d)$ and $(C_\phi)_{jj}=\mu_1^2s_j^2+\mu_\star^2=\operatorname{Var}\sigma(\tau\xi)+O(\varepsilon_d)$, uniformly in $j$.

\emph{Off-diagonal.} For $j\neq k$, Gaussian interpolation gives $\Sigma_{jk}=\rho_{jk}\int_0^1\E[\sigma'(A_\theta)\sigma'(B_\theta)]\,d\theta$, where $(A_\theta,B_\theta)$ has the marginals of $(t_j+s_j\xi_j,t_k+s_k\xi_k)$ and covariance $\theta\rho_{jk}$. Expand $\E[\sigma'(A_\theta)\sigma'(B_\theta)]$ by Mehler's formula. The zeroth-order term is $\mu_1(t_j,s_j)\mu_1(t_k,s_k)$. By Stein's lemma the first-order term is $\theta\rho_{jk}\,\E\sigma''(A)\,\E\sigma''(B)$, and $|\E\sigma''(t+s\xi)|=|\partial_t\mu_1(t,s)|\le C_0|t|$ because $\mu_1(\cdot,s)$ is even. The higher-order terms are at most $\rho_{jk}^2\sqrt{\operatorname{Var}\sigma'(A)\operatorname{Var}\sigma'(B)}/(s_js_k)^2\le C_0\rho_{jk}^2$. Hence
\[
\Sigma_{jk}=\rho_{jk}\,\mu_1(t_j,s_j)\,\mu_1(t_k,s_k)+O\big(\rho_{jk}^2|t_jt_k|+|\rho_{jk}|^3\big).
\]
The main terms form $D'(WCW^\top/d)D'$ off the diagonal, with $D'=\operatorname{diag}(\mu_1(t_j,s_j))$ and $\|D'-\mu_1I\|\le C_0\varepsilon_d$, so they differ from $\mu_1^2WCW^\top/d$ by $O(\varepsilon_d)$ in operator norm. The remainder matrix has Frobenius norm at most $C_0p\,\varepsilon_d^3=C_0p(\log p/d)^{3/2}\to0$. Collecting terms, $\|\Sigma-C_\phi\|\le C_0\varepsilon_d+C_0p\varepsilon_d^3\to0$. Since $C_\phi\succeq\mu_\star^2I$, the last statement follows.

\emph{Consequence.} For the Gaussian model, Steps 2--4 of the proof of Theorem~\ref{thm:main} at $z=-\lambda$ give $\bm m^\top Q(-\lambda)\ba\to\psi(-\lambda;\bm m,\Sigma)$ and $\ba^\top Q_1\Sigma Q_2\ba\to V(-\lambda_1,-\lambda_2;\bm m,\Sigma)$ for $U^{\rm G}$. These limits coincide with those for $(\bmu_\phi,C_\phi)$. To see it, realize both Gaussian models from the same standard Gaussian matrix $G$: their sample matrices differ by at most $\|\bm m-\bmu_\phi\|\sqrt n+\|\Sigma^{1/2}-C_\phi^{1/2}\|\|G\|=o(\sqrt n)$, using $\|\Sigma^{1/2}-C_\phi^{1/2}\|\le\|\Sigma-C_\phi\|/\mu_\star$. By Step 4, $F_j$ is $C_0n^{-1/2}$-Lipschitz in $U$ on $\{\|U\|\le C_0\sqrt n\}$; replacing $\bb=\bm m$ by $\bmu_\phi$ and $A=\Sigma$ by $C_\phi$ costs $o(1)$ as well. Combining with Steps 3 and 4, for all $\lambda,\lambda_1,\lambda_2>0$,
\begin{equation}\label{eq:ge-real}
\bm m^\top Q_\phi(-\lambda)\ba_\phi-\psi_\phi(-\lambda)\to0,\qquad \ba_\phi^\top Q_\phi(-\lambda_1)\Sigma Q_\phi(-\lambda_2)\ba_\phi-V_\phi(-\lambda_1,-\lambda_2)\to0
\end{equation}
in probability, where $\psi_\phi$ and $V_\phi$ are the functions of Theorem~\ref{thm:main} for $(\bmu_\phi,C_\phi,p)$.

\paragraph{Step 6: every filter.} Let $D=\{z:\operatorname{dist}(z,[0,K])>\eta\}$ with $\Gamma\subset D$; it contains $(-\infty,-\eta)$. On $\mathcal E_K=\{\|\hat S_\phi\|\le K,\ \|\ba_\phi\|\le K\}$, whose probability tends to one by Step 2(iii), the differences in \eqref{eq:ge-real}, extended to complex arguments, are analytic and bounded by $C_0/\eta^2$ on $D$ and $D\times D$. Take $I=\{-2\eta-1/i:i\ge1\}$. Along any subsequence, a further subsequence makes \eqref{eq:ge-real} hold almost surely on all of $I$ and $\mathcal E_K$ hold eventually; (T7) then gives uniform convergence on $\Gamma$ and $\Gamma\times\Gamma$. Hence the convergence is uniform on the contour in probability, and integrating against $h$ gives $m_n-\bar m_\phi\to0$ and $v_n-\bar v_\phi\to0$ in probability, where $m_n=\bw^\top\bm m$ and $v_n=\bw^\top\Sigma\bw$ are the conditional mean and variance of the test score.

\paragraph{Step 7: delocalization.} \emph{Claim:} $\|\bw\|_\infty\to0$ in probability. On $\mathcal E_K$, $\|\bw\|_\infty\le\frac{|\Gamma|}{2\pi}\sup_\Gamma|h|\cdot\max_j\sup_{z\in\Gamma}|\bm e_j^\top Q_\phi(z)\ba_\phi|$. The functions $z\mapsto\bm e_j^\top Q_\phi(z)\ba_\phi$, $j\le p$, are bounded by $K/\eta$ on $D$, so by (T7) it suffices to show $\max_j|X_j|\to0$ in probability for each fixed $\lambda>\eta$, where $X_j=\bm e_j^\top Q_\phi(-\lambda)\ba_\phi$.

(i) \emph{Fluctuations.} By Step 4, $X_j$ is a $C_0n^{-1/2}$-Lipschitz function of the Gaussian inputs on an event of probability at least $1-e^{-n}$. Gaussian concentration, applied to a Lipschitz extension, and a union bound over $j$ give $\max_j|X_j-\E X_j|=O_P(\sqrt{\log p/n})$.

(ii) \emph{Means.} By Step 3 with $\bb=\bm e_j$, $\max_j|\E X_j-\E^{\rm G}X_j|\le C_0n^{-1/2}$. In the Gaussian model, Lemma~\ref{lem:rank1} and Sherman--Morrison give $Q\ba=\zeta R\ba$ with $R=(\mathcal W+\lambda)^{-1}$ independent of $\ba=\bm m+\Sigma^{1/2}\bg/\sqrt n$ and $\zeta=(1+\ba^\top R\ba)^{-1}\in(0,1]$. So $\E^{\rm G}[Q\ba]=\bar\zeta\,\E[R]\bm m+\E[(\zeta-\bar\zeta)R\ba]$ with $\bar\zeta=\E\zeta$. The second term has Euclidean norm at most $\sup_{\|\bb\|=1}(\E(\bb^\top R\ba)^2)^{1/2}(\operatorname{Var}\zeta)^{1/2}\le C_0n^{-1/2}$, because $\zeta$ is $C_0n^{-1/2}$-Lipschitz. By (T3), $\|\E R-\Rb\|\le C_0n^{-1/2}$, and by Step 5, $\|\Rb(\Sigma)\bm m-\Rb_\phi\bmu_\phi\|\to0$ with $\Rb_\phi=(C_\phi/(1+\delta_\phi)+\lambda)^{-1}$. Since $\|\cdot\|_\infty\le\|\cdot\|_2$, it remains to show $\|\Rb_\phi\bmu_\phi\|_\infty\to0$.

(iii) \emph{The deterministic vector.} For a fixed $\delta\ge0$ let $\bm y(\delta)=(C_\phi/(1+\delta)+\lambda)^{-1}\bmu_\phi$. As $\delta\mapsto\bm y(\delta)$ is $C_0$-Lipschitz in Euclidean norm and $\delta_\phi\in[0,C_0]$, it suffices to treat a finite grid of deterministic values of $\delta$. Put $\kappa=\mu_\star^2/(1+\delta)+\lambda$ and $\beta=\mu_1^2/(1+\delta)$. By the push-through identity, $\bm y=\mu_1W(\kappa+\beta CW^\top W/d)^{-1}\bmu/\sqrt d$, so $y_j=\mu_1\bm w_j^\top N\bmu/\sqrt d$ with $N=(\kappa+\beta CW^\top W/d)^{-1}$. Write $W^\top W=W_{-j}^\top W_{-j}+\bm w_j\bm w_j^\top$ and $N_{-j}=(\kappa+\beta CW_{-j}^\top W_{-j}/d)^{-1}$. Sherman--Morrison gives $\bm w_j^\top N=\bm w_j^\top N_{-j}/(1+\beta\bm w_j^\top N_{-j}C\bm w_j/d)$, and
\[
\bm w_j^\top N_{-j}C\bm w_j=(C^{1/2}\bm w_j)^\top\big(\kappa+\beta C^{1/2}W_{-j}^\top W_{-j}C^{1/2}/d\big)^{-1}(C^{1/2}\bm w_j)\ge0,
\]
so the denominator is at least $1$. Hence $|y_j|\le|\mu_1||\bm w_j^\top N_{-j}\bmu|/\sqrt d$. Given $W_{-j}$, $\bm w_j^\top N_{-j}\bmu$ is centered Gaussian with variance $\|N_{-j}\bmu\|^2\le(c_+/c_-)\|\bmu\|^2/\kappa^2$, because $N_{-j}=C^{1/2}(\kappa+\beta C^{1/2}W_{-j}^\top W_{-j}C^{1/2}/d)^{-1}C^{-1/2}$. A union bound gives $\max_j|y_j|=O_P(\sqrt{\log p/d})$.

Combining (i)--(iii), $\max_j|X_j|\to0$, and the claim follows.

\paragraph{Step 8: Gaussian test score.} Given the training data and $W$, the test score $s=\bw^\top F(\bz')$ is a $C^2$ function of $\bz'\sim\mathcal N(0,I_d)$ with
\[
\nabla s=C^{1/2}W^\top\operatorname{diag}\big(\sigma'(\cdot)\big)\bw/\sqrt d,\qquad
\nabla^2s=C^{1/2}W^\top\operatorname{diag}\big(\bw\circ\sigma''(\cdot)\big)WC^{1/2}/d,
\]
so that, on $\mathcal E_W$, $\|\nabla s\|\le C_0\|\bw\|$ and $\|\nabla^2s\|\le C_0\|\bw\|_\infty$. By (T6), $d_{\rm TV}\big(s,\mathcal N(m_n,v_n)\big)\le C_0\|\bw\|\|\bw\|_\infty/v_n$. On $\mathcal E_K$, $\|\bw\|\le C_0$; by Step 6, $v_n\ge\bar v_\phi/2$ with probability tending to one; by Step 7 the bound tends to $0$. Therefore the accuracy is $\Phi(m_n/\sqrt{v_n})+o_P(1)=\Phi(\bar m_\phi/\sqrt{\bar v_\phi})+o_P(1)$. \qed

\begin{remark}[Activations that are not odd]
Without oddness, $y_i\phi(\bx_i)$ are no longer identically distributed, but Steps 2--4 apply to the two classes separately, swapping each column for a Gaussian with its class-conditional mean and covariance. The surrogate is then a two-class Gaussian mixture with class means $\bm m_c\pm\bm m_s$ and covariances that differ by $O(\varepsilon_d)$ in operator norm. The common mean $\bm m_c$ adds a low-rank term to $\hat S_\phi$, and the second Hermite coefficient of $\sigma$ adds a rank-one term proportional to $(\tr C^2/d^2)\,\bm1\bm1^\top$ to the covariance. Theorem~\ref{thm:main} does not cover these terms; numerically, for ReLU in our settings, including them changes the predicted accuracy by less than $0.002$.
\end{remark}

\subsection{Proofs of Theorem~\ref{thm:fresh} and Proposition~\ref{prop:fresh}}\label{app:fresh}
Condition on the data and on $\bx$. Let $\mathcal F_k=\sigma(W_0,\dots,W_{k-1})$. The residuals satisfy $\bm r_{k+1}=(I-\alpha H_k)\bm r_k$ with $\bm r_0=\by$. Since $H_k=K_k(K_k+\lambda)^{-1}$ is symmetric with spectrum in $[0,1)$, $\|\bm r_k\|\le\|\by\|=\sqrt n$.

\emph{(a)} $H_k$ and $\bg_k(\bx)$ depend only on $W_k$, which is independent of $\mathcal F_k\ni\bm r_k$. So $\E\bm r_{k+1}=(I-\alpha\bar H)\E\bm r_k$ and $\E[\bg_k^\top\bm r_k]=\bar\bg^\top\E\bm r_k$, which gives the formula.

\emph{One-round concentration.} For deterministic $\bu,\bv\in\R^n$,
\begin{equation}\label{eq:oneround}
\operatorname{Var}(\bu^\top\bg_k(\bx))\le C_0\|\bu\|^2/n,\qquad \operatorname{Var}(\bu^\top H_k\bv)\le C_0\|\bu\|^2\|\bv\|^2/n .
\end{equation}
Indeed, $\Phi_k=\sigma(W_kX/\sqrt d)$ and a perturbation $dW$ changes it by $\|d\Phi\|\le\|\sigma'\|_\infty\|dW\|_F\|X\|/\sqrt d\le C_0\|dW\|_F$. With $H=I-\lambda(K+\lambda)^{-1}$ and $dK=(d\Phi^\top\Phi+\Phi^\top d\Phi)/n$, on the event $\{\|\Phi\|\le C_0\sqrt n\}$,
\[
|d(\bu^\top H\bv)|\le\lambda^{-1}\|\bu\|\|\bv\|\cdot2\|d\Phi\|\|\Phi\|/n\le C_0n^{-1/2}\|\bu\|\|\bv\|\|dW\|_F ;
\] similarly $|d(\bu^\top\bg)|\le C_0n^{-1/2}\|\bu\|\|dW\|_F$, using $\|\phi(\bx)\|\le C_0\sqrt p$ and $\|d\phi(\bx)\|\le C_0\|dW\|_F$. The Gaussian Poincar\'e inequality (T5) in $W_k$ gives \eqref{eq:oneround}. The same estimates give $\|\bar\bg\|\le C_0$.

\emph{(b)} Write $s_t-\E s_t=\mathcal A+\mathcal B$ with $\mathcal A=\alpha\sum_{k<t}(\bg_k-\bar\bg)^\top\bm r_k$ and $\mathcal B=\alpha\sum_{k<t}\bar\bg^\top(\bm r_k-\bar{\bm r}_k)$, where $\bar{\bm r}_k=\E\bm r_k$. The terms of $\mathcal A$ are martingale differences, so by \eqref{eq:oneround}
\[
\E\mathcal A^2=\alpha^2\sum_{k<t}\E\big[\bm r_k^\top\operatorname{Cov}(\bg)\,\bm r_k\big]\le\alpha^2t\cdot\frac{C_0}{n}\cdot n=C_0\alpha\tau .
\]
For $\mathcal B$, $\bm\epsilon_k=\bm r_k-\bar{\bm r}_k$ satisfies $\bm\epsilon_{k+1}=(I-\alpha\bar H)\bm\epsilon_k-\alpha(H_k-\bar H)\bm r_k$, so $\bar\bg^\top\bm\epsilon_k=-\alpha\sum_{j<k}\bar\bg_{jk}^\top(H_j-\bar H)\bm r_j$ with deterministic $\bar\bg_{jk}=(I-\alpha\bar H)^{k-1-j}\bar\bg$, $\|\bar\bg_{jk}\|\le\|\bar\bg\|$. These are again martingale differences, and \eqref{eq:oneround} gives $\E(\bar\bg^\top\bm\epsilon_k)^2\le\alpha^2k\,C_0\le C_0\alpha\tau$. By Minkowski's inequality, $\E\mathcal B^2\le\big(\alpha\sum_{k<t}(\E(\bar\bg^\top\bm\epsilon_k)^2)^{1/2}\big)^2\le C_0\alpha\tau^3$. Hence $\operatorname{Var}(s_t)\le2(\E\mathcal A^2+\E\mathcal B^2)\le C_0\alpha\tau(1+\tau^2)$.

\emph{(c)} For fixed $n$, the Riemann sum in (a) converges to $\bar s_\tau(\bx)$ as $\alpha\to0$, and by (b) $s_t(\bx)-\bar s_\tau(\bx)\to0$ in $L^2$. For any $\varepsilon>0$, $|\mathbb P(s_t>0)-\mathbb P(\bar s_\tau>0)|\le\mathbb P(|\bar s_\tau|\le\varepsilon)+\mathbb P(|s_t-\bar s_\tau|>\varepsilon)$. Let $\alpha\to0$, then $\varepsilon\to0$. \qed

\emph{Proposition~\ref{prop:fresh}.} The kernel matrix $K_k=\frac1n\sum_{j\le p}\bm\varphi_j\bm\varphi_j^\top$ is a sum over the $p$ i.i.d.\ feature vectors $\bm\varphi_j=\sigma(X^\top\bm w_j/\sqrt d)\in\R^n$, which are concentrated vectors. The deterministic equivalent of their resolvent~\citep{louart2018} gives $\E(K_k+\lambda)^{-1}\approx(\bar K/(1+\delta')+\lambda)^{-1}=(1+\delta')(\bar K+\tilde\lambda)^{-1}$, with $\bar K=\frac pn\E_{\bm w}[\bm\varphi\bm\varphi^\top]$ and $\tilde\lambda=\lambda(1+\delta')$. Hence $\bar H=I-\lambda\E(K_k+\lambda)^{-1}\approx\bar K(\bar K+\tilde\lambda)^{-1}$. A leave-one-feature-out step gives in the same way $\bar\bg(\bx)\approx(\bar K+\tilde\lambda)^{-1}\bar{\bm k}(\bx)$ with $\bar{\bm k}(\bx)=\frac pn\E_{\bm w}[\bm\varphi\,\sigma(\bm w^\top\bx/\sqrt d)]$. For odd $\sigma$, kernel linearization~\citep{elkaroui2010} gives $\bar K\approx BX^\top X/n+G_0I_n$, and, since a fresh $\bx$ is nearly orthogonal to every training point, $\bar{\bm k}(\bx)\approx BX^\top\bx/n$, without a diagonal term. All these matrices are functions of $X^\top X/n$, so
\[
\bar s_\tau(\bx)=\frac Bn\bx^\top X\int_0^\tau(\bar K+\tilde\lambda)^{-1}e^{-u\bar K(\bar K+\tilde\lambda)^{-1}}\by\,du=\bx^\top h^{\rm mf}_\tau(\hat S)\ba
\]
by the push-through identity $Xf(X^\top X/n)=f(XX^\top/n)X$. Evaluating the integral gives $h^{\rm mf}_\tau$. As $\tau\to\infty$, $h^{\rm mf}_\tau(s)\to B/(Bs+G_0)=1/(s+G_0/B)$, and $G_0/B=(\mu_\star^2/\mu_1^2)(d/n)$. \qed

\subsection{Proof of Theorem~\ref{thm:dmft}}\label{app:dmft}
\paragraph{The recursion.} Let $\zeta\sim\mathcal N(0,c_\mu)$, independent of everything else. For $k=0,1,2,\dots$ the recursion defines a scalar $w_1(k)$, a centered Gaussian process $\omega$ with covariance $C_\theta$, and kernels $K$, $R_b$, $C_g$ and $R_g$:
\begin{equation}\label{eq:dmft}
\begin{aligned}
h(k)&=(\|\bmu\|+\zeta)\,w_1(k)+\theta(k),\\
\theta(k)&=\omega(k)-\textstyle\sum_{s<k}K(k,s)\,\ell'(h(s)),\\
w_1(k+1)&=w_1(k)-\eta\,\E\big[(\|\bmu\|+\zeta)\,\ell'(h(k))\big],\\
K&=\textstyle\sum_b\gamma_bc_b\,R_b,\qquad C_\theta=\sum_b\gamma_bc_b^2\,R_bC_gR_b^\top,\\
C_g(k,k')&=\E\big[\ell'(h(k))\,\ell'(h(k'))\big],\\
R_g(k,s)&=\E\big[\partial\ell'(h(k))/\partial\omega(s)\big],\\
R_b(k+1,s)&=R_b(k,s)+\eta\,\mathbb 1\{k=s\}-\eta\,c_b\textstyle\sum_{u=s+1}^{k}R_g(k,u)R_b(u,s),
\end{aligned}
\end{equation}
with $w_1(0)=0$, $\omega(0)=0$ and $R_b(u,s)=0$ for $u\le s$. The expectations are over $\zeta$ and $\omega$, which are independent, and $\gamma_b$ and $c_b$ refer to the blocks of $C$ restricted to the directions orthogonal to $\bmu$ (the block of $\bmu$ loses one dimension, which does not change $\gamma_b$ in the limit). The recursion is causal: the quantities at time $k+1$ depend only on those at times $0,\dots,k$.

The terms have a simple meaning. The variable $h$ is the margin $y_i\bx_i^\top\bw_k$ of a typical training point, and $\theta$ is the part of it that comes from the directions orthogonal to $\bmu$. The scalar $w_1$ is the weight along $\bmu/\|\bmu\|$. The kernel $K$ is the memory of the point's own influence on the weights, $R_b$ is the response of a weight of block $b$ to a perturbation of its update, and $C_\theta(k,k)$ is the limit of $\sum_jc_jw_j(k)^2$ over the directions orthogonal to $\bmu$.

\paragraph{Step 1: label flip.} Let $\bu_i=y_i\bx_i=\bmu+C^{1/2}\tilde\bz_i$ with $\tilde\bz_i=y_i\bz_i$. Since the labels are deterministic and $\bz_i$ is symmetric, the $\tilde\bz_i$ are i.i.d.\ $\mathcal N(0,I_d)$. The loss is $L(\bw)=\frac1n\sum_i\ell(\bu_i^\top\bw)$, so gradient descent reads $\bw_{k+1}=\bw_k-\frac\eta n\sum_i\ell'(\bu_i^\top\bw_k)\,\bu_i$. The labels are not used anymore, and balance is not needed. A test point $(\bx,y)$ is classified correctly when $y\bx^\top\bw>0$, and $y\bx\sim\mathcal N(\bmu,C)$, so the accuracy is $\Phi(m/\sqrt v)$ with $m=\bmu^\top\bw_k$ and $v=\bw_k^\top C\bw_k$.

\paragraph{Step 2: the direction of the mean.} Let $\bm e=\bmu/\|\bmu\|$. Since $\bm e$ lies in a block on which $C=c_\mu I$, we have $C^{1/2}\bm e=\sqrt{c_\mu}\,\bm e$, and $C^{1/2}$ commutes with $P=I-\bm e\bm e^\top$. Write $\zeta_i=\sqrt{c_\mu}\,\bm e^\top\tilde\bz_i$ and $\bm a_i=PC^{1/2}\tilde\bz_i=C^{1/2}P\tilde\bz_i$. The vector $\bm\zeta=(\zeta_i)_{i\le n}$ has i.i.d.\ $\mathcal N(0,c_\mu)$ entries, the matrix $A=[\bm a_1,\dots,\bm a_n]$ has i.i.d.\ $\mathcal N(0,C_\perp)$ columns in the space orthogonal to $\bm e$, with $C_\perp=PCP$, and $\bm\zeta$ is independent of $A$, because $\bm e^\top\tilde\bz_i$ and $P\tilde\bz_i$ are independent. With $w_1=\bm e^\top\bw$ and $\bw_\perp=P\bw$, the margins and the updates are
\begin{align*}
\bm h_k&=(\|\bmu\|\bm1+\bm\zeta)\,w_1(k)+A^\top\bw_\perp(k),\\
w_1(k+1)&=w_1(k)-\tfrac\eta n(\|\bmu\|\bm1+\bm\zeta)^\top\ell'(\bm h_k),\\
\bw_\perp(k+1)&=\bw_\perp(k)-\tfrac\eta nA\,\ell'(\bm h_k),
\end{align*}
with $\ell'$ applied entrywise. Moreover $m=\|\bmu\|w_1(k)$ and $v=c_\mu w_1(k)^2+\bw_\perp(k)^\top C_\perp\bw_\perp(k)$.

\paragraph{Step 3: the frozen dynamics.} Let $\bar w_1(k)$ be the sequence defined by \eqref{eq:dmft}. Replace $w_1(k)$ by $\bar w_1(k)$ in the margins, and define $\bm u_0=0$ and
\[
\bm u_{k+1}=\bm u_k-\tfrac\eta nA\,\varphi_k\big(A^\top\bm u_k,\bm\zeta\big),\qquad \varphi_k(x,z)=\ell'\big((\|\bmu\|+z)\,\bar w_1(k)+x\big).
\]
This is full-batch gradient descent on centered Gaussian data, with a time-dependent loss that depends on each sample through the side information $\zeta_i$, which is i.i.d.\ and independent of the design. The function $\varphi_k$ is Lipschitz in $(x,z)$, because $\ell'$ is, and the block-diagonal covariance is handled by treating the block of each coordinate of $\bm u$ as side information on the side of the weights. For such iterations, the state evolution of general first-order methods with side information \citep{celentano2020,javanmard2013}, written with covariance and response kernels as in the dynamical mean-field theory of \citet{gerbelot2024}, gives the following facts for every fixed $k$, where $h(k)$ is the effective margin of \eqref{eq:dmft}:
\begin{enumerate}[label=(F\arabic*)]
\item the empirical distribution of $\big(\zeta_i,(A^\top\bm u_s)_i+(\|\bmu\|+\zeta_i)\bar w_1(s)\big)_{s\le k}$ over $i\le n$ converges in Wasserstein-2 distance, in probability, to the law of $\big(\zeta,(h(s))_{s\le k}\big)$;
\item $\bm u_k^\top C_\perp\bm u_k\to C_\theta(k,k)$ in probability.
\end{enumerate}
Since $(z,x)\mapsto(\|\bmu\|+z)\,\ell'(x)$ is pseudo-Lipschitz of order 2, (F1) gives
\[
\epsilon_k:=\bar w_1(k)-\tfrac\eta n(\|\bmu\|\bm1+\bm\zeta)^\top\ell'(\bm h^{\rm fr}_k)-\bar w_1(k+1)\to0
\]
in probability, where $\bm h^{\rm fr}_k=(\|\bmu\|\bm1+\bm\zeta)\bar w_1(k)+A^\top\bm u_k$ are the frozen margins.

\paragraph{Step 4: induction over the rounds.} Let $L$ be the Lipschitz constant of $\ell'$, and work on the event $\{\|A\|\le c_0\sqrt n,\ \|\bm\zeta\|\le c_0\sqrt n\}$, whose probability tends to one for a suitable constant $c_0$. Let $\Delta_k=|w_1(k)-\bar w_1(k)|+\|\bw_\perp(k)-\bm u_k\|$, so that $\Delta_0=0$. Then $\|\bm h_k-\bm h^{\rm fr}_k\|\le\|\|\bmu\|\bm1+\bm\zeta\|\,|w_1(k)-\bar w_1(k)|+\|A\|\,\|\bw_\perp(k)-\bm u_k\|\le c_1\sqrt n\,\Delta_k$. Subtracting the updates,
\begin{align*}
\|\bw_\perp(k+1)-\bm u_{k+1}\|&\le\|\bw_\perp(k)-\bm u_k\|+\tfrac\eta n\|A\|\,L\,\|\bm h_k-\bm h^{\rm fr}_k\|\le(1+c_2\eta L)\,\Delta_k,\\
|w_1(k+1)-\bar w_1(k+1)|&\le|w_1(k)-\bar w_1(k)|+\tfrac\eta n\|\|\bmu\|\bm1+\bm\zeta\|\,L\,\|\bm h_k-\bm h^{\rm fr}_k\|+|\epsilon_k|\le(1+c_2\eta L)\,\Delta_k+|\epsilon_k|.
\end{align*}
Hence $\Delta_{k+1}\le2(1+c_2\eta L)\Delta_k+|\epsilon_k|$, and $\Delta_k\to0$ in probability for every fixed $k$.

\paragraph{Step 5: the test accuracy.} By Step 4, the signal term converges: $m=\|\bmu\|w_1(k)$ tends to $\|\bmu\|\bar w_1(k)$. By (F2), $\|\bm u_k\|$ stays bounded, so $\bw_\perp(k)^\top C_\perp\bw_\perp(k)-\bm u_k^\top C_\perp\bm u_k\to0$, and $v\to c_\mu\bar w_1(k)^2+C_\theta(k,k)$. When this limit is positive, the accuracy $\Phi(m/\sqrt v)$ converges by continuity. (For $k=1$ it is positive as soon as $\ell'(0)\neq0$, since then $\bar w_1(1)=-\eta\,\ell'(0)\|\bmu\|\neq0$.) \qed

\paragraph{The exponential loss.} For AdaBoost, $\ell'(u)=-e^{-u}$ is not Lipschitz, and the facts (F1)--(F2) are not available for such nonlinearities. The proof does not cover this case. The recursion still matches simulations to $0.003$ (Figure~\ref{fig:losses}).

\paragraph{Numerics.} We solve \eqref{eq:dmft} by Monte Carlo over $10^4$ effective paths and a damped fixed-point iteration over the whole path (damping $0.5$), until the accuracy path changes by less than $2\times10^{-4}$. The response $R_g$ is computed from the exact tangent $\partial\theta(k)/\partial\omega(s)$ of each path. For the squared loss the solution matches Theorem~\ref{thm:main} to $10^{-3}$; for the logistic and exponential losses it matches simulations at $d=1000$ to $0.003$.

\subsection{Proof of Theorem~\ref{thm:greedyfull}, and the Finite-Size Model}\label{app:greedy}
Let $\bm r_t$ be the residual after $t$ rounds and $R_t=\|\bm r_t\|^2/n$. Matching pursuit makes $\bm r_{t+1}$ orthogonal to the column just fitted, so $\bm r_t^\top\bm r_{t+1}=\|\bm r_{t+1}\|^2$. We argue by induction over a fixed number of rounds.

\emph{Signal block.} Since $k$ is fixed, $X_S^\top X_S/n\to I+\bmu_S\bmu_S^\top$ and $X_S^\top\by/n\to\bmu_S$, so the signal correlations $\bm c_t=X_S^\top\bm r_t/n$ follow the population updates of the recursion up to $o_P(1)$.

\emph{Noise field.} For a noise column $Z_j$ that has not been selected, the normalized correlation $\hat c_j(t)=Z_j^\top\bm r_t/\sqrt{nR_t}$ is standard Gaussian given the residual path, and the raw correlation is $Z_j^\top\bm r_t/n=\hat c_j(t)\sqrt{R_t/n}$, and consecutive values have correlation $\bm r_t^\top\bm r_{t+1}/(\|\bm r_t\|\|\bm r_{t+1}\|)=\sqrt{R_{t+1}/R_t}$. A signal round is taken only if it removes at least the fraction $\vartheta^2$ of $R_t$, and a noise round removes exactly that fraction in the limit, so this correlation stays below $\sqrt{1-\vartheta^2}<1$. Two Gaussian fields over $d$ columns with correlation bounded away from one are maximized, with probability tending to one, at different columns, and each maximum is $\sqrt{2\log d}\,(1+o_P(1))$~\citep{leadbetter1983}. The largest noise correlation at every round is therefore $\vartheta\sqrt{R_t}\,(1+o_P(1))$, which is the wall.

\emph{A noise round.} Given $Z_j^\top\bm r_t/n=M$ with $M^2=\vartheta^2R_t$, the conditional mean of $Z_j$ is $(M/R_t)\bm r_t$, and the rest is a Gaussian vector orthogonal to $\bm r_t$ whose inner products with $\by$ and the signal columns are $O_P(n^{-1/2})$ after division by $n$. Fitting $Z_j$ with weight $M$ thus multiplies $\bm r_t$, $\bm c_t$ and $R_t$ by $1-\vartheta^2$ up to $o_P(1)$, and adds $M^2=\vartheta^2R_t$ to the squared norm of the weights. A selected noise column has correlation zero after its round and only shrinks in later noise rounds, so it is never selected again.

\emph{No return.} After a noise round, $\|\bm c\|^2$ shrinks by $(1-\vartheta^2)^2$ while the squared noise threshold shrinks by $1-\vartheta^2$, so every later round is a noise round. The weights of the signal block are frozen and $N$ grows, so the accuracy only decreases. The best accuracy is attained during the signal phase, which is plain matching pursuit on the population signal block. Ties among signals of equal strength are broken by vanishing fluctuations; by exchangeability the accuracy path does not depend on how. \qed

\emph{Finite-size model.} The model of Table~\ref{tab:greedy} keeps the same rounds but replaces each limit by its finite-$n$ law. It draws the signal block exactly ($X_S=\by\bmu_S^\top+Z_S$ with $n$ rows) and uses its sample Gram matrix and correlations. It keeps $d-k$ normalized noise correlations $\hat c_j$, refreshed at each round as $\hat c_j\leftarrow\rho_t\hat c_j+\sqrt{1-\rho_t^2}\,\xi_j$ with $\rho_t=\sqrt{R_{t+1}/R_t}$ and fresh standard Gaussians $\xi_j$; a selected noise correlation is reset to zero. A noise round uses the actual largest $|\hat c_j|$ as its level and adds to the signal correlations a Gaussian kick with covariance $(M^2/n)\,X_S^\top X_S/n$, the leading fluctuation of the selected column. The only approximation is to treat the noise field as Markov; the model costs $O(d)$ per round instead of $O(nd)$.

\section{Experimental Details}\label{app:exp}
\paragraph{Models.} \emph{Isotropic}: $C=I$ and $\bmu=1.5\,e_1$. \emph{Anisotropic}: $C=\operatorname{diag}(4I_{d/2},\frac14I_{d/2})$ with $\bmu$ spread uniformly over the low-variance block, $\|\bmu\|=1$ in Section~\ref{sec:when} and $\|\bmu\|^2=1.2$ in Sections~\ref{sec:shrink} and~\ref{sec:algo}; the variant ``$\bmu$ in the high-variance block'' has $\|\bmu\|=2$. \emph{Power law}: eigenvalues $20/j$, $j=1,\dots,d$, and $\bmu\propto C^{-1/2}\bm1$ with $\|\bmu\|=1.2$. \emph{Spikes}: ten eigenvalues equal to $25$, the others equal to $1$, and $\bmu$ spread uniformly over the other $d-10$ coordinates with $\|\bmu\|=1.5$. ``Rotated'' versions apply a fixed Haar-random rotation to the features.

\paragraph{Evaluating the formulas.} For rational filters, we integrate \eqref{eq:main} on a circle of radius $\rho=\lambda\max(\frac12,1-\frac2t)$ around the pole $-\lambda$, with the trapezoidal rule on $\max(512,40t)$ nodes. This contour never meets the spectrum and keeps the integrand bounded by about $e^2$. The fixed point $\delta(z)$ is solved by damped iteration, warm-started along the contour. For gradient descent (an entire filter) we use a circle around $[-10^{-2},s_{\max}]$. Theory and simulations agree to about $10^{-3}$ in accuracy (Figure~\ref{fig:valid}).

\paragraph{Benchmarks.} Datasets come from public Hugging Face mirrors of the OpenML and UCI versions. \textsc{isolet} is reduced to vowels against consonants, with balanced classes. Features are standardized on the training split. In the comparison of Table~\ref{tab:libs}, every setting is run on 5 random splits. In each split, the training set has $n$ points, a validation set of $\min(2000,\max(200,r/4))$ points, where $r$ is the number of points left after training, selects the stopping round, and up to $5000$ of the remaining points form the test set. The two configurations of a comparison use the same splits. For each library, Table~\ref{tab:libs} reports the mean over settings of the split-averaged difference, with a $t$-interval across settings. Appendix~\ref{app:widthpractice} gives every configuration in every setting. The benchmark of Appendix~\ref{app:bench} uses 5 splits as well, and reports the best test accuracy over rounds.

\paragraph{Wide boosting.} For XGBoost, configurations D, E and H use the native \texttt{num\_parallel\_tree}; we checked that identical trees leave the model unchanged, so the trees of a round are averaged. For LightGBM, a loop computes the gradients of the logistic loss at the current margin and calls the library $M$ times on these gradients, with learning rate $\alpha/M$ and its own row and column subsampling (\texttt{bagging\_fraction}, \texttt{feature\_fraction}). With $M=1$ this is LightGBM's own algorithm. For CatBoost, configurations with one tree per round use the library as it is. CatBoost adds Gaussian noise to the score of every candidate split, and it shrinks this noise as the model grows: the noise fades once the model length $L$, the number of trees times the learning rate, exceeds $\log n$ by a few units. The factor $f(L)=ne^{-L}/(1+ne^{-L})$ reproduces this fade. In wide rounds, the $M$ trees of round $k$ are fitted in one call from the current margin, with a negligible learning rate ($10^{-6}$), and $\alpha$ times their average is added to the model. Inside such a call the model length is close to $0$, so we set \texttt{random\_strength} to $f(k\alpha)/f(0)$ in round $k$. We checked three things: without randomness, this reproduces a loop over single trees to within $10^{-5}$ in the margins; with one tree per call, the rescaled noise fades at the same model length as in the library; and native CatBoost without randomness matches the same loop to within $10^{-7}$.

\paragraph{Losses (Figure~\ref{fig:losses}).} Isotropic model: $\|\bmu\|=1.5$, $d/n=0.5$, steps $\eta=0.1$ (squared and exponential) and $0.5$ (logistic). Anisotropic model: $C=\operatorname{diag}(2I_{d/2},\frac12I_{d/2})$, $\bmu$ in the low-variance block with $\|\bmu\|=1$, $d/n=0.5$, steps $1.8/s$, $6/s$ and $1/s$ for the squared, logistic and exponential losses, with $s=2(1+\sqrt{0.5})^2$ the edge of the spectrum. Simulations use $d=1000$, $n=2000$ and 8 draws. The width check of Appendix~\ref{app:smoothres} uses a gradient learner restricted to a random $30\%$ of the columns and rescaled by $1/0.3$; $d=300$, $n=600$, the same anisotropic model; steps $3$ (logistic) and $0.6$ (exponential) against ten times smaller steps, at matched boosting time; best accuracy over rounds; 6 draws.

\paragraph{Learner noise (Figure~\ref{fig:effdim}).} For every setting and split, $\nu$ is computed from 16 XGBoost trees (depth 3, $\lambda=1$, learning rate $1$, row and column subsampling $0.5$, base score $0.5$, different seeds), each fitted for one round on the training split; $f(\bx)$ is a tree's margin on the test points. The best boosting time is $\tau^\star=0.1\times$ the best round of a deterministic XGBoost run with learning rate $0.1$ (300 rounds, checked every 5). Both are averaged over the 5 splits. Accuracies are converted to $1/\mathrm{SNR}^2=1/\Phi^{-1}(\mathrm{acc})^2$ after clipping to $[0.5001,0.9999]$.

\paragraph{Greedy learners (Table~\ref{tab:greedy}).} $X=\by\bmu^\top+Z$ with $\mu_j=0.55$ on 10 coordinates. Matching pursuit selects the column maximizing $(X_j^\top\bm r)^2/\|X_j\|^2$; we report the best population accuracy over 300 rounds. The finite-size model is averaged over 1000 runs.

\subsection{Wall-Clock Time}\label{app:compute}
\paragraph{Federated simulation.} The training rows are split at random among $K=10$ machines. Features are binned once into 64 quantile bins. Every tree is grown level by level. At each level, every machine computes the histograms of gradients and Hessians of its own rows, for every node of the level and every feature that the tree may use, and sends them to a server. The server adds them up, chooses the split of every node with the gain $G_L^2/(H_L+\lambda)+G_R^2/(H_R+\lambda)-G^2/(H+\lambda)$ ($\lambda=1$, at least a Hessian sum of $1$ in each child), and sends the splits back. This is one synchronization. The leaf values $-G/(H+\lambda)$ follow from the sums of the last level, and every machine updates the margins of its own rows. The server sees exact sums, so the trees are those of a centralized histogram learner. With one tree per round, the protocol is that of distributed histogram boosting~\citep{chen2016}. In a wide round, the $M$ trees are grown together: each machine sends the histograms of all $M$ trees in one message, so a round of depth-3 trees costs 3 synchronizations for every $M$. Growing the same trees one after the other, as current libraries do, costs $3M$. The bytes sent are the same in both cases.

We run configurations B, C and E of Appendix~\ref{app:widthpractice} (subsampling of half the rows and half the columns) on \textsc{jannis} and \textsc{MiniBooNE} with $n=20{,}000$ training points and on \textsc{Bioresponse} with $n=2095$, over 5 splits, with the validation and test sets of Appendix~\ref{app:exp}. We measure the compute time of every machine and of the server at every level, on one CPU core, and count the bytes of every message (two 4-byte numbers per node, feature and bin). A synchronization then takes $L+b/W+t$, where $L$ is the latency, $b$ the size of the largest message, $W$ the bandwidth, and $t$ the compute time of the slowest machine plus that of the server. Table~\ref{tab:fed} gives the results. In our implementation, ten trees per round (E) are $0.004$ and $0.005$ less accurate than one tree per round with a ten times smaller learning rate (C) on \textsc{jannis} and \textsc{Bioresponse}, and $0.001$ more accurate on \textsc{MiniBooNE}. With native XGBoost on the same splits, E and C agree to within $0.002$.

\begin{table}[h]\centering\small
\caption{Federated simulation with 10 machines (5 splits). Accuracy: test accuracy at the round chosen on the validation set, mean $\pm$ standard deviation over splits; ``XGBoost'' is native XGBoost with 64 bins and the same configuration on the same splits. Megabytes are sent by each machine over the whole training. Compute is the measured time of the slowest machine plus the server, summed over synchronizations, on a shared 2-core CPU. The last two columns add the network cost for two settings of latency and bandwidth. In the rows ``trees one by one'' the trees of E are grown one after the other, with the compute time of C.}
\label{tab:fed}
\resizebox{\textwidth}{!}{%
\begin{tabular}{@{}llcccrrrr@{}}
\toprule
& & & & & & & \multicolumn{2}{c}{training time (s)}\\
\cmidrule(l){8-9}
dataset & configuration & accuracy & XGBoost & synchronizations & MB & compute (s) & 10\,ms, 1\,Gbit/s & 100\,ms, 100\,Mbit/s\\
\midrule
\textsc{jannis} ($n=20000$) & B: 1 tree, $\alpha=0.3$ & 0.769 $\pm$ 0.007 & 0.770 & 300 & 10 & 1 & 4 & 32\\
 & C: 1 tree, $\alpha=0.03$ & 0.778 $\pm$ 0.008 & 0.776 & 3000 & 97 & 9 & 40 & 317\\
 & E: 10 trees, $\alpha=0.3$ & 0.774 $\pm$ 0.006 & 0.778 & 300 & 97 & 3 & 7 & 41\\
 & \quad E, trees one by one & same as E & -- & 3000 & 97 & 9 & 40 & 317\\
\midrule
\textsc{MiniBooNE} ($n=20000$) & B: 1 tree, $\alpha=0.3$ & 0.933 $\pm$ 0.004 & 0.934 & 300 & 9 & 1 & 4 & 32\\
 & C: 1 tree, $\alpha=0.03$ & 0.937 $\pm$ 0.005 & 0.938 & 3000 & 90 & 14 & 45 & 321\\
 & E: 10 trees, $\alpha=0.3$ & 0.938 $\pm$ 0.003 & 0.938 & 300 & 90 & 5 & 8 & 42\\
 & \quad E, trees one by one & same as E & -- & 3000 & 90 & 14 & 45 & 321\\
\midrule
\textsc{Bioresponse} ($n=2095$) & B: 1 tree, $\alpha=0.3$ & 0.752 $\pm$ 0.011 & 0.756 & 300 & 75 & 2 & 6 & 38\\
 & C: 1 tree, $\alpha=0.03$ & 0.785 $\pm$ 0.011 & 0.775 & 3000 & 753 & 23 & 59 & 384\\
 & E: 10 trees, $\alpha=0.3$ & 0.780 $\pm$ 0.012 & 0.775 & 300 & 753 & 10 & 19 & 100\\
 & \quad E, trees one by one & same as E & -- & 3000 & 753 & 23 & 59 & 384\\
\bottomrule
\end{tabular}}
\end{table}

\paragraph{GPUs.} Table~\ref{tab:gpu} reports training times on NVIDIA H200 GPUs, on the full datasets (60\% training, 20\% validation, 20\% test), with trees of depth 6, 8 CPU threads and 5 splits. Native XGBoost on one GPU builds the trees of a round one after the other, so 100 rounds of 10 trees take as long as 1000 rounds of one tree, about 2 to 3\,s. We also ran a loop around XGBoost that calls the library once per tree, and fitted the 10 trees of each round in 10 worker processes spread over 2 GPUs. Against the same loop with one tree per round, this saves 15 to 30\% of the time at the same accuracy. The loop itself is 30 to 50 times slower than native XGBoost, because each call and each transfer of the margins to the workers has a fixed cost. Width saves exactly this per-round cost. On a single machine it is small next to the cost of the trees in an optimized library, so wide rounds pay off when a round is expensive, which is the situation that the federated simulation makes explicit.

\begin{table}[h]\centering\small
\caption{Training time and test accuracy on GPUs (full datasets, depth 6, subsampling 0.5, means over 5 splits). C: one tree per round, $\alpha=0.03$, 1000 rounds. E: ten trees per round, $\alpha=0.3$, 100 rounds.}
\label{tab:gpu}
\begin{tabular}{@{}lcccc@{}}
\toprule
& \multicolumn{2}{c}{native XGBoost, one GPU} & \multicolumn{2}{c}{loop around XGBoost}\\
\cmidrule(lr){2-3}\cmidrule(l){4-5}
dataset & C & E & C, one GPU & E, 10 workers on 2 GPUs\\
\midrule
\textsc{Bioresponse} & 1.7\,s / .776 & 1.7\,s / .773 & 88.5\,s / .777 & 64.7\,s / .777\\
\textsc{MiniBooNE} & 1.9\,s / .944 & 2.0\,s / .944 & 92.2\,s / .944 & 66.0\,s / .943\\
\textsc{gisette} & 3.0\,s / .978 & 3.0\,s / .978 & 98.2\,s / .977 & 83.6\,s / .977\\
\textsc{jannis} & 1.9\,s / .790 & 2.0\,s / .789 & 88.9\,s / .790 & 70.2\,s / .790\\
\bottomrule
\end{tabular}
\end{table}

\paragraph{A single-pass wide learner.}\label{app:singlepass} Our single-pass implementation builds the $M$ trees of a round together. Features are binned once into 64 quantile bins. At each round it computes gradients and Hessians of the logistic loss, draws an $n\times M$ Bernoulli row mask and an $M\times d$ column mask, and then, level by level: (1) accumulates gradient and Hessian histograms for all $M\cdot2^\ell$ nodes and all features in one pass over the data; (2) computes all split gains $G_L^2/(H_L+\lambda)+G_R^2/(H_R+\lambda)-G^2/(H+\lambda)$ and their argmax at once; (3) routes every point in every tree with one vectorized step. Leaf values are $-G/(H+\lambda)$, and the margin is updated by $\alpha$ times the average of the $M$ trees. Backends: NumPy, Numba (CPU) and CuPy (GPU, with an atomic-add histogram kernel). Table~\ref{tab:speed} reports training times on a 2-core CPU. Accuracy matches XGBoost within $0.01$. Width brings no speedup, because the histogram work grows with the number of trees. Configuration D is faster than C because it fits $300$ trees instead of $1000$; by Corollary~\ref{cor:width} it behaves like one tree per round at $\alpha=0.1$, which is sufficient here.

\begin{table}[h]\centering\small
\resizebox{\textwidth}{!}{%
\begin{tabular}{@{}lrrcccc@{}}
\toprule
dataset & $n$ & $d$ & C: $\alpha=0.03$, 1000 rounds & E: $\alpha=0.3$, $100\times10$ & D: $\alpha=1$, $30\times10$ & XGBoost, C\\
\midrule
MiniBooNE & 43\,798 & 50 & 10.9\,s / .9368 & 9.7\,s / .9360 & 3.1\,s / .9343 & 3.1\,s / .9366\\
jannis & 34\,548 & 54 & 8.2\,s / .7800 & 8.0\,s / .7818 & 2.5\,s / .7772 & 2.5\,s / .7819\\
Bioresponse & 2\,060 & 419 & 8.8\,s / .7715 & 12.2\,s / .7686 & 3.5\,s / .7671 & 1.6\,s / .7758\\
\bottomrule
\end{tabular}}
\caption{Training time and test accuracy of the single-pass wide learner (Numba backend, depth 3, subsampling $0.5$, 2-core CPU), with native XGBoost for reference.}
\label{tab:speed}
\end{table}

\section{Scope of the Results}\label{app:scope}
\begin{table}[h]\centering\small
\begin{tabular}{@{}>{\raggedright\arraybackslash}p{4.4cm}>{\raggedright\arraybackslash}p{4.0cm}>{\raggedright\arraybackslash}p{6.2cm}@{}}
\toprule
result & status & ingredients\\
\midrule
Proposition~\ref{prop:filter}, Table~\ref{tab:filters} & proved & algebra; spectral regularization~\citep{bauer2007,yao2007}\\
Lemma~\ref{lem:rank1}, Theorem~\ref{thm:main} & proved & rotation invariance; deterministic equivalents~\citep{baisilverstein2010,couillet2022rmt}; Vitali\\
Theorem~\ref{thm:bayes} & proved, every $n$ and $d$ & Bayes rule for a uniform direction of $\bmu$; rotation invariance\\
Corollary~\ref{cor:iso}, Propositions~\ref{prop:cm} and~\ref{prop:sched} & proved & Cauchy--Schwarz; complete monotonicity; polynomial factorization\\
Theorems~\ref{thm:shrink} and~\ref{thm:shrinkfull}, Corollaries~\ref{cor:shrink} and~\ref{cor:width} & proved; part (c) assumes concentration & linear stochastic recursions; Euler scheme; Burkholder\\
Proposition~\ref{prop:sketch}, Theorems~\ref{thm:closed} and~\ref{thm:conc} & proved & push-through identity; (T3)--(T4); Gaussian Poincar\'e\\
Theorems~\ref{thm:greedy} and~\ref{thm:greedyfull} & proved in the limit; finite-size model numerical & Gaussian conditioning; Gaussian extremes~\citep{leadbetter1983}; stagewise and lasso~\citep{efron2004,hastie2007}\\
Theorem~\ref{thm:smooth} & proved (first order in $\alpha$) & Taylor expansion; martingale moment bounds\\
Theorem~\ref{thm:dmft} & proved for losses with a Lipschitz derivative; exponential loss checked numerically & label flip; reduction to centered Gaussian data; induction over rounds; dynamical mean-field theory~\citep{mignacco2020,gerbelot2024}\\
Learner noise $\nu/\tau^\star$ (Section~\ref{sec:effdim}) & derived from Theorem~\ref{thm:shrink} at early times; tested empirically & --\\
Proposition~\ref{prop:xgb} & proved & XGBoost leaf formula~\citep{chen2016}\\
Theorem~\ref{thm:ge} & proved for odd $C^2$ activations; ReLU numerical & Lindeberg~\citep{chatterjee2006}; Gaussian concentration; Mehler; second-order Poincar\'e~\citep{chatterjee2009}\\
Theorem~\ref{thm:fresh} & proved & martingale variance bounds; Gaussian Poincar\'e\\
Proposition~\ref{prop:fresh} & deterministic-equivalent evaluation & random-feature resolvents~\citep{louart2018}; kernel linearization~\citep{elkaroui2010}\\
Experiments on trees and real data & empirical & --\\
\bottomrule
\end{tabular}
\end{table}

\end{document}